\documentclass[10pt]{article}

\usepackage[T1]{fontenc}
\ifdefined\NEXAISSubmissionMode
\usepackage[submission]{nexais}
\else
\usepackage[preprint]{nexais}
\fi
\usepackage{mathpazo}
\usepackage{tgpagella,tgheros}
\usepackage{mathtools,mathrsfs}
\usepackage[normalem]{ulem}
\usepackage[a4paper,top=24mm,bottom=25mm,left=31mm,right=31mm]{geometry}
\usepackage[protrusion=true,expansion=true]{microtype}
\usepackage[round,authoryear]{natbib}
\setcitestyle{authoryear,round,citesep={;},aysep={,},yysep={;}}
\usepackage[flushleft]{threeparttable}
\usepackage[font=small,labelfont=bf]{caption}
\usepackage[shortlabels]{enumitem}
\usepackage{flafter}
\usepackage{tikz}
\usetikzlibrary{fit,positioning,arrows.meta}
\usepackage[ruled,vlined]{algorithm2e}
\usepackage[breaklinks=true]{hyperref}
\nexaishypersetup
\usepackage[capitalize,nameinlink,noabbrev]{cleveref}

\setlist{topsep=3.5pt,itemsep=2.5pt,parsep=0pt,leftmargin=1.6em}
\makeatletter
\newcommand{\mstltitlefootnote}[1]{%
  \begingroup
  \def\@thefnmark{}%
  \renewcommand{\@makefntext}[1]{\noindent ##1}%
  \NoHyper\footnotetext{#1}\endNoHyper
  \endgroup
}
\makeatother

\newcommand{\iid}{\textrm{i.i.d.}}

\newcommand{\Rom}[1]{\text{\uppercase\expandafter{\romannumeral #1\relax}}}

\definecolor{messageaccent}{cmyk}{0,0.85,0.85,0.5}
\DeclareRobustCommand{\keymessage}[1]{\textcolor{messageaccent}{\emph{#1}}}

\newcommand{\revisioncolour}{black}

\newcommand{\revisionstyle}{\color{\revisioncolour}}

\newcommand{\rev}[1]{{\color{\revisioncolour}\everymath\expandafter{\the\everymath\color{black}}\everydisplay\expandafter{\the\everydisplay\color{black}}#1}}
\newcommand{\thub}{\widehat\theta_0^{\rm hub}}
\newcommand{\tbuf}{\widehat\theta_0^{\rm buf}}
\newcommand{\zbuf}{\widehat z^{\rm buf}}

\begin{document}

\title[Multi-Source Transfer Learning via Selective Latent Graph Fusion]{Multi-Source Transfer Learning via Selective Latent Graph Fusion}
\runningtitle{Multi-Source Transfer Learning via Selective Latent Graph Fusion}

\author[1]{Xin Chen}
\author[1]{Jason Klusowski}
\author[2,4]{Mladen Kolar}
\author[3,4,\ensuremath{\dagger}]{Qiang Sun}
\affiliation[1]{Princeton University}
\affiliation[2]{University of Southern California\\}
\affiliation[3]{University of Toronto}
\affiliation[4]{MBZUAI}

\paperabstract{

  Multi-source transfer can improve estimation from a small target sample, provided one selects informative sources and limits harmful influence. We develop \emph{\uline{selective latent graph fusion}}, which jointly fits task parameters and a latent buffer while selecting which source fusion edges to retain. Whereas direct target-hub fusion allows harmful-source effects to accumulate at the target, routing sources through a data-free latent buffer protects the target via a single edge that bounds displacement from the target-only fit. To further select contributing sources, we introduce a dropout objective that charges a cost for each deleted source edge and constrains the buffer to a {neighborhood of the target-only estimate}. Compatible sources share the buffer without paying dropout costs, so source agreement guides selection. Under good-source alignment and bad-source separation, every global minimizer recovers the informative sources and returns their pooled fit with the target. A constructed example shows why agreement matters: dropout attains the informative pooling rate, whereas specified target-centered distance screens followed by pooling remain limited by target noise. Synthetic experiments and two real-data studies demonstrate how our method improves target estimation over other competing methods.

}

\date{\today}

\maketitle
\mstltitlefootnote{%
  E-mails: \texttt{xc5557@princeton.edu}, \texttt{jason.klusowski@princeton.edu}, \texttt{mkolar@usc.edu}, \texttt{qsunstats@gmail.com}.\\
  \textsuperscript{$\dagger$}Corresponding author. Authors are listed in alphabetical order.%
}
\enlargethispage{8pt}
\vspace{-2.5ex}
\tableofcontents

\section{Introduction}\label{sec:intro}

Multi-source transfer learning seeks to improve estimation on a target dataset by borrowing information from auxiliary datasets. When the target sample is small, informative sources can provide much greater precision than target data alone. This opportunity arises in multi-site studies, historical-control analyses, and distributed prediction \citep{viele2014historical,brisimi2018federated,pan2010survey}. The difficulty is that the available sources need not all describe the target population. {Some sources can move the estimate away from the target parameter and cause negative transfer \citep{zhang2023negative}.} {We therefore seek to use informative source data while protecting the target estimate from excessive shifts caused by harmful sources.}

\begin{figure}[t]
  \centering
  \begin{tikzpicture}[
      >=Latex,
      every node/.style={font=\small},
      var/.style={draw, circle, minimum size=7.5mm, inner sep=0pt},
      hub/.style={draw, circle, minimum size=8.5mm, inner sep=0pt, fill=black!4},
      drop/.style={draw, circle, minimum size=7.5mm, inner sep=0pt, dashed},
      panel/.style={align=center, text width=4.0cm}
    ]
    \begin{scope}[xshift=0cm]
      \node[hub] (t0) at (0,0) {$\theta_0$};
      \node[var] (s1) at (-1.65,1.4) {$\theta_1$};
      \node[var] (s2) at (0,2.0) {$\theta_2$};
      \node[var] (s3) at (1.65,1.4) {$\theta_3$};
      \draw (t0) -- (s1);
      \draw (t0) -- (s2);
      \draw (t0) -- (s3);
      \node[panel] at (0,-2.10) {\textbf{(a) Target-hub graph}};
    \end{scope}
    \begin{scope}[xshift=4.95cm]
      \node[hub] (z) at (0,0.8) {$z$};
      \node[var] (t0b) at (0,-1.1) {$\theta_0$};
      \node[var] (u1) at (-1.65,2.0) {$\theta_1$};
      \node[var] (u2) at (0,2.55) {$\theta_2$};
      \node[var] (u3) at (1.65,2.0) {$\theta_3$};
      \draw (z) -- (t0b);
      \draw (z) -- (u1);
      \draw (z) -- (u2);
      \draw (z) -- (u3);
      \node[panel] at (0,-2.10) {\textbf{(b) One-buffer graph}};
    \end{scope}
    \begin{scope}[xshift=9.9cm]
      \node[hub] (zc) at (0,0.8) {$z$};
      \node[var] (t0c) at (0,-1.1) {$\theta_0$};
      \node[var] (v1) at (-1.65,2.0) {$\theta_1$};
      \node[drop] (v2) at (0,2.55) {$\theta_2$};
      \node[var] (v3) at (1.65,2.0) {$\theta_3$};
      \draw (zc) -- (t0c);
      \draw (zc) -- (v1);
      \draw[dashed] (zc) -- (v2);
      \draw (zc) -- (v3);
      \node[panel] at (0,-2.10) {\textbf{(c) One-buffer + dropout}};
    \end{scope}
  \end{tikzpicture}
  \caption{Fusion graphs. Direct fusion uses the target as the hub; buffered fusion uses a latent buffer as the hub; dropout selects which source fusion edges to retain.}
  \label{fig:roadmap}
\end{figure}
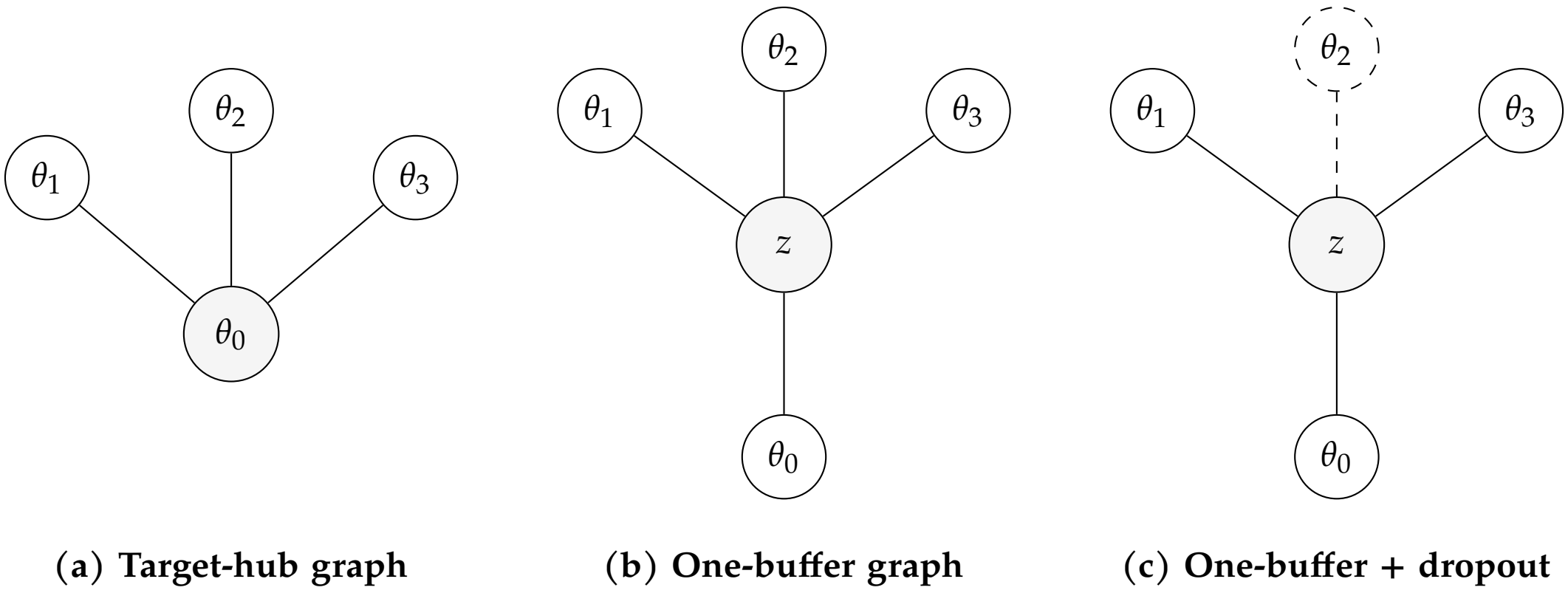

{Existing work adapts borrowing to source relevance through source weighting and transferable source detection \citep{mansour2008multiple,li2022transfer,tian2023glm}.} Beyond choosing which sources to use, a method must also determine how their information influences the target estimate. We study this question through \emph{fusion}, which encourages fitted parameters to be similar by penalizing their differences \citep{hocking2011clusterpath,hallac2015network}. {{In the resulting fusion graph, nodes represent fitted parameters and edges represent fusion penalties (Figure~\ref{fig:roadmap}).}} {In direct target-hub fusion, every source connects to the target, so several harmful sources can exert a combined pull on its estimate.} This raises the structural question studied here: \keymessage{how should source information be routed to a target and selected when negative transfer is possible?}

\paragraph{Our contributions.} {We develop \emph{\uline{selective latent graph fusion}}, which routes source information through a shared fitted parameter, the latent buffer. The task parameters, buffer, and retained source edges are optimized jointly.}
\begin{enumerate}[leftmargin=*]
  \item {We begin with direct target-hub fusion, which connects every source to the target. This enables borrowing from informative sources but also allows harmful-source effects to accumulate at the target. To protect the designated target, we route source information through a \emph{latent buffer}, a shared fitted parameter with no data of its own. At a fixed fusion level, its single edge to the target limits target displacement independently of the number or magnitude of harmful sources.
    {{Our error bounds show when informative pooling reduces target estimation error and how the buffer limits harmful-source influence on the target.}}}

  \item {Protection alone still leaves harmful sources in the shared fit, so the next step is to select good sources. {We implement this joint edge selection with a \emph{dropout estimator} that pays a dropout cost for each deleted source edge and restricts the buffer to a region determined by the target data.} Retaining sources that fit well together saves dropout costs, so their agreement helps determine which sources enter the pool. Under the stated alignment, separation, and tuning conditions, every global minimizer recovers the informative sources and equals their pooled fit with the target. Selection thus yields the fit available if the informative sources were known in advance.}

  \item Source agreement can be crucial when a small target sample gives a misleading reference: a harmful source can appear closer to the target sample mean than informative sources that agree with one another. We prove a risk separation in a constructed example with imperfect alignment, more informative than harmful sources, and much larger source samples. Dropout attains the rate of informative pooling, while the specified target-centered distance screens followed by pooling \citep{chakraborty2026statisticalcost} remain limited by target noise. Source agreement therefore supplies information for choosing the pool that distance to a noisy target can miss.
\end{enumerate}

\subsection{Related Work}\label{subsec:related-work}

\paragraph{Statistical transfer and source detection.}
Statistical transfer methods use informative auxiliary samples to improve estimation in sparse linear regression \citep{li2022transfer}, generalized linear models \citep{tian2023glm}, quantile regression \citep{qiao2024transfer}, and regression under covariate shift \citep{he2024transfusion}. Learning which sources are informative creates an additional adaptation problem, studied in classification by \citet{hanneke2022nfl} and in parametric estimation by \citet{chakraborty2026statisticalcost}. These works motivate explicit conditions for successful borrowing. We give such conditions for a constrained dropout objective, with the retention of an informative group determined by its joint fit. Proposition~\ref{prop:screening-separation} isolates the benefit of source agreement relative to the specified class of target-centered distance screens followed by sample-size-weighted pooling.
\citet{liTruncatedTransfer} use truncated source--target fusion for joint estimation and source selection in high dimensions, establishing the existence of an oracle local minimum. We protect the target by routing source information through a latent buffer that limits how far bad sources can pull the estimate away from the target-only fit. For the dropout objective, our finite-sample conditions ensure that every global minimizer selects exactly the informative sources and returns their pooled fit with the target.

\paragraph{Multi-task structure and robustness.}
Shared features and learned task groups allow related tasks to borrow information without requiring every task to be alike \citep{argyriou2008convex,jacob2008clustered}. Robust feature learning and theory for task contamination further address the presence of outlier tasks \citep{gong2012robust,tian2026contaminated}. {\citet{duan2023adaptive} study simultaneous estimation across tasks and establish taskwise robustness guarantees for shared-center regularization. {With normalized losses and matched sample-size weights, our design for target protection yields a one-buffer objective that coincides with their vanilla formulation.} {Their main-text statistical analysis uses equal task sample sizes, and their weighted extension allows unequal sizes under a weighted sample-size balance condition between informative and outlying tasks \citep[Section~4.1 and Theorems~A.2 and~D.2]{duan2023adaptive}.} {We seek to protect one designated target while borrowing as if the informative sources were known.} {Our general target bound remains valid even when this balance condition fails, while retaining target protection.} {Under the stated conditions, every global minimizer of our joint selection objective identifies the informative sources and returns their pooled fit with the target, free of bad-source effect.}}

\paragraph{Multiple-source adaptation.} Source weighting and predictor aggregation provide ways to use several source domains for target prediction \citep{mansour2008multiple,hoffman2018msa}. This line of work also covers abundant labeled source data with limited labeled target data \citep{mansour2021limited}. These results describe how source distributions and predictor combinations affect transfer. Our focus is parameter estimation: we study how fusion between fitted parameters protects a designated target and supports source selection.

\paragraph{Robust aggregation and selective borrowing.}
The fitted buffer is a sample-size-weighted Huber M-estimate of the task means
\citep{huber1964robust}. Dropout caps each source's contribution at the dropout cost, which gives a
hard-rejection redescending M-estimate \citep{hampel1986robust} restricted to a target interval.
Equivalently, paid deletion replaces each source fusion edge by a clipped penalty, as in grouping
pursuit and truncated-$\ell_1$ selection \citep{shen2010grouping,shen2012likelihood};
see also concave pairwise fusion \citep{ma2017concave}. Selective borrowing for a designated target
is also studied for historical controls, through test-then-pool rules, power priors and hierarchical
models \citep{viele2014historical}, robust mixture priors \citep{schmidli2014robust}, and
exchangeability models that average over which sources are exchangeable with the target
\citep{neuenschwander2016robust,kaizer2018bayesian}. In high dimensions,
\citet{blanchard2024multiplemeans} pool neighboring means selected by tests of closeness.

\paragraph{Graph fusion and computation.} Convex clustering and network lasso use fusion penalties to share information and learn groups of fitted parameters \citep{hocking2011clusterpath,hallac2015network,sun2025resistant}. {Our analysis asks how the choice of fusion edges affects one target.} Adding paid deletion gives source costs capped by the dropout cost, linking dropout computation to breakpoint methods for truncated convex functions \citep{liu2019minimizing} and mixed-integer formulations for clipped convex objectives \citep{barratt2019clipped}. These connections yield an exact $O(m\log m)$ scalar solver, where $m$ is the number of sources, and an exact mixed-integer conic formulation for regression.

\subsection{Organization and Notation}
\paragraph{Roadmap.}
Section~\ref{sec:setup} introduces the mean model and oracle pooling benchmark, and Section~\ref{sec:star_main} analyzes direct fusion. Section~\ref{sec:topology} develops buffered fusion, dropout, and the role of source agreement. Section~\ref{sec:regression_extension_main} gives the regression extension. Section~\ref{sec:experiments} presents numerical studies, and Section~\ref{sec:discussion} discusses the findings and future directions.

\paragraph{Notation.}
We index the target by $0$ and sources by $[m]:=\{1,\ldots,m\}$. Write $|\cdot|$ for absolute value and $\|\cdot\|_2$ for the Euclidean norm. For symmetric matrices, $A\preceq B$ means that $B-A$ is positive semidefinite. We write $\cG$ for the unknown good-source set and $G\subseteq[m]$ for a candidate retained set. We also call good sources informative, and ``harmful'' refers to bad sources. An oracle knows the informative source set.

\section{The Target-Specific Transfer Model}\label{sec:setup}

{We begin with a mean model that isolates how source information affects one target.
  Knowing which sources are informative would allow us to pool their samples with the
  target. This oracle benchmark makes the challenge precise: can a procedure borrow
  that information without letting harmful sources dominate? Direct target-hub fusion
provides a natural starting point for answering this question.}

\subsection{Model and Benchmark}\label{sec:benchmark}
For a fixed target task $t=0$ and sources $t=1,\ldots,m$, let
\[
  x_{t,i}=\theta_t^* + \varepsilon_{t,i},\qquad i=1,\ldots,n_t,
\]
where the noises are \iid{} with mean zero. Let $\bar x_t := \sum_{i=1}^{n_t}x_{t,i}/{n_t}$ be the empirical mean from task $t$. The quantity of interest is the target parameter $\theta_0^*$. Throughout the paper, $\cG\subseteq[m]$ denotes the good source set, formally defined in Assumption~\ref{ass:canonical_alignment}.  Let
\[
  \cS:=\{0\}\cup\cG,
  \quad
  \cB:=[m]\setminus\cG,
  \quad
  g:=|\cG|,
  \quad
  b:=|\cB|,
\]
\[
  N_{\cS}:=\sum_{t\in\cS}n_t,
  \quad
  \theta_{\cS}^*:=\frac{\sum_{t\in\cS} n_t\theta_t^*}{N_{\cS}},
  \quad
  S_{\rm out}:=\sum_{t\in\cB}\sqrt{n_t}.
\]
Thus $g$ and $b$ are the numbers of good and bad sources, respectively, $N_{\cS}$ is the oracle pooled sample size, and $S_{\rm out}$ is the total bad-source mass. These quantities recur throughout the paper.

\begin{assumption}[Sub-Gaussian noise]\label{ass:canonical_concentration}
  The noises {\color{black}$\varepsilon_{t,i}$} are independent and identically distributed with mean zero {and sub-Gaussian variance proxy $1$:
  $\EE\varepsilon_{t,i}=0$ and $\EE\exp(s\varepsilon_{t,i})\le\exp(s^2/2)$, $s\in\RR$.}
\end{assumption}

All estimation and recovery upper bounds in Sections~\ref{sec:setup}--\ref{sec:topology} use only this standard sub-Gaussian tail condition, which can always be arranged by rescaling. In contrast, the screening risk lower bound in Proposition~\ref{prop:screening-separation} additionally assumes \(\EE\varepsilon_{t,i}^2=1\) matching the variance proxy, a strict sub-Gaussian condition satisfied, for example, by standard Gaussian or Rademacher noise, which implies \(\EE\varepsilon_{t,i}^3=0\) and \(\EE\varepsilon_{t,i}^4\le3\) and ensures a positive lower bound on the probability that small-sample target noise favors the bad-source group.

{The target-only estimator is {\color{black}$\bar x_0$}, whose error is of order {\color{black}$n_0^{-1/2}$} under Assumption~\ref{ass:canonical_concentration}.} If one knew $\cG$ in advance, the natural oracle estimator would be
\[
  \widehat\theta_0^{\rm oracle}:=\bar x_{\cS} := \frac{n_0\bar x_0+\sum_{t\in\cG}n_t\bar x_t}{N_{\cS}}.
\]
The next proposition records the benchmark that every (adaptive) procedure should aspire to.

\begin{proposition}[Oracle pooling benchmark]
  \label{prop:main-oracle-pooling}
  Fix any set $\cG\subseteq[m]$ with $\cS =\{0\}\cup\cG$ and define $\widehat\theta_0^{\rm oracle}$ as above. {Suppose Assumption~\ref{ass:canonical_concentration} holds.} Then, for every $\delta\in(0,1)$,
  \[
    \PP\!\left(
      \big|\widehat\theta_0^{\rm oracle}-\theta_0^*\big|
      \le
      |\theta_0^*-\theta_{\cS}^*|
      + \sqrt{\frac{2\log(2/\delta)}{N_{\cS}}}
    \right)
    \ge 1-\delta.
  \]
\end{proposition}

Proposition~\ref{prop:main-oracle-pooling} sets the benchmark for the whole paper: the statistical challenge is to approach the oracle pooled-good behavior without knowing in advance which sources are good and which are bad. {We next formalize source alignment and study how the fusion graph governs pooling and target protection.}

\subsection{Direct Target-Hub Fusion}\label{sec:star_main}

{We first formalize when source information can help the target. The informative tasks form an aligned group around their population pooled mean. The remaining sources may have arbitrary population means.}

\begin{assumption}[Good source alignment]\label{ass:canonical_alignment}
  Fix \(\delta_{\rm in}\ge0\). There exists a set \(\cG\subseteq\{1,\ldots,m\}\) such that, with \(\cS=\{0\}\cup\cG\),
  \begin{equation}\label{eq:inlier-alignment}
    \sqrt{n_t}|\theta_t^*-\theta_{\cS}^*|\le\delta_{\rm in},\qquad t\in\cS.
  \end{equation}
  Any such \(\cG\) is called a \(\delta_{\rm in}\)-good source set, and the tasks in \(\cS\) are called inliers.\footnote{Such a set need not be unique and is typically unknown. Throughout, \(\cG\) is a fixed population benchmark satisfying the alignment assumption.}
\end{assumption}

Under perfect alignment, all informative population means equal the target mean and \(\delta_{\rm in}=0\).
When \(\delta_{\rm in}>0\), recovering \(\cG\) attains the oracle pooled benchmark but need not improve risk over target-only estimation. For example, under unit-variance noise with \(n_0=n_1=n\), \(\theta_0^*=0\), and \(\theta_1^*=2/\sqrt n\), the pooled population mean \(\theta_{\cS}^*=1/\sqrt n\) satisfies \eqref{eq:inlier-alignment} with \(\delta_{\rm in}=1\), yet the oracle pooled estimate has variance \(1/(2n)\) and squared bias \(1/n\), giving mean squared error \(3/(2n)\) versus \(1/n\) for target-only estimation; controlling how far an estimate moves from \(\bar x_0\) likewise does not rule out an increase in risk. Our error bounds reflect this trade-off explicitly through the pooling bias \(|\theta_0^*-\theta_{\cS}^*|\). Unlike multi-task bounds that pay the worst-case inlier discrepancy \(\delta_{\rm in}/\sqrt{n_0}\) across tasks \citep[e.g.,][]{duan2023adaptive}, our target-specific pooled branch depends on the sample-size-weighted average bias \(|\theta_0^*-\theta_{\cS}^*|\le\delta_{\rm in}/\sqrt{n_0}\): opposing informative-source shifts around \(\theta_0^*\) can cancel (for instance, \(\theta_{\cS}^*=\theta_0^*\) with \(\delta_{\rm in}>0\)), eliminating the pooling bias and yielding strict improvement over target-only estimation.

\begin{definition}[{Concentration event and error radii}]\label{def:mean-concentration}
  {For a confidence level \(\delta\in(0,1)\), define the sampling-error radius \(\xi=\sqrt{2\log\{2(m+2)/\delta\}}\) and the concentration event}
  \begin{equation}\label{eq:mean-concentration-event}
    \mathcal E(\xi):=\left\{
      \sqrt{N_{\cS}}\,|\bar x_{\cS}-\theta_{\cS}^*|\le\xi,\quad
      \max_{0\le t\le m}\sqrt{n_t}\,|\bar x_t-\theta_t^*|\le\xi
    \right\}.
  \end{equation}
  {Write \(\Delta:=2\xi+\delta_{\rm in}\) for the combined sampling and alignment radius.}
\end{definition}

{The event \(\mathcal E(\xi)\) bounds the sampling errors of both the informative pooled mean and every task mean, in their standard-error units. Under Assumption~\ref{ass:canonical_concentration}, it has probability at least \(1-\delta\); see Appendix~\ref{app:concentration} for the proof.}

To transfer information from the sources to the target, a natural first approach is to apply a fusion penalty between each source and the target, forming a target-hub graph. Using the unsquared fusion penalty yields the target-hub estimator:
\begin{equation}\label{eq:main-star}
  (\widehat\theta_0^{\rm hub},\ldots,\widehat\theta_m^{\rm hub})\in
  \argmin_{\theta_0,\ldots,\theta_m\in\mathbb R}
  \left\{\sum_{t=0}^m\frac{n_t}{2}(\bar x_t-\theta_t)^2
  +\lambda\sum_{t=1}^m\sqrt{n_t}|\theta_t-\theta_0|\right\},
\end{equation}
where \(\lambda>0\) controls the strength of fusion toward the target. The weight \(\sqrt{n_t}\) puts each edge on the scale of its task's standard error, so \(\lambda\) is measured in standard-error units. This estimator corresponds to Figure~\ref{fig:roadmap}(a). {The sources share information through their direct edges to the target. Those same edges also allow harmful sources to act on the target directly.}

To quantify each source's influence on the target, fix \(\theta_0\) and minimize over \(\theta_t\). This step, called profiling, gives the source cost
\begin{equation}\label{eq:main-Huber-envelope}
  \Phi_t(\theta_0):=\min_{\theta_t\in\mathbb R}
  \left\{\frac{n_t}{2}(\bar x_t-\theta_t)^2+\lambda\sqrt{n_t}|\theta_t-\theta_0|\right\},\qquad
  h_t:=\frac{\lambda}{\sqrt{n_t}},\quad t\ge1.
\end{equation}
Profiling gives a convex Huber cost: it is quadratic when \(|\bar x_t-\theta_0|\le h_t\) and linear beyond this threshold. Its derivative is bounded in absolute value by \(\lambda\sqrt{n_t}\), which limits each source's influence on the target. These standard identities follow from \citet[Lemma~2.1]{duan2023adaptive}; Appendix~\ref{app:scalar-profile} records the full statement and proof for {completeness}.
{We next quantify how adding bad sources changes the fit based on the target and good sources.}

\begin{definition}[{Bad-source effect radius}]\label{def:bad-source-effect-radius}
  {For \(\lambda\ge\Delta\), define the radius \(r_\Delta\ge0\) by}
  \begin{equation}\label{eq:response-radius}
    L_\Delta(r_\Delta):=n_0r_\Delta+\sum_{t\in\cG}\min\{n_tr_\Delta,(\lambda-\Delta)\sqrt{n_t}\}
    =\lambda S_{\rm out}.
  \end{equation}
\end{definition}

{The function \(L_\Delta\) is continuous and strictly increasing from zero to infinity, so the equation defines a unique \(r_\Delta\). The quantity \(\lambda S_{\rm out}\) bounds the combined influence of bad sources. The following lemma shows that \(r_\Delta\) bounds the displacement they can cause from the informative pooled mean.}

\begin{lemma}[Bad-source effect]\label{lem:hub-bad-source-displacement}
  {Suppose Assumption~\ref{ass:canonical_alignment} holds, \(\lambda\ge\Delta\), and condition on the concentration event \(\mathcal E(\xi)\) in \eqref{eq:mean-concentration-event}. Using only the target and good sources gives the unique fitted target \(\bar x_{\cS}\). After bad sources are included, the target-hub fit satisfies}
  \begin{equation}\label{eq:hub-center-response-bound}
    |\thub-\bar x_{\cS}|\le r_\Delta.
  \end{equation}
\end{lemma}

Thus \(r_\Delta\) bounds the extra displacement caused by bad sources; Appendix~\ref{app:hub} gives the proof.  {This displacement bound, together with the sampling error of the informative pooled mean and its population pooling bias, gives the following error bound for the target-hub estimator.}

\begin{theorem}[Target-hub error bound]\label{thm:main-star-bound}
  {Suppose Assumptions~\ref{ass:canonical_concentration} and~\ref{ass:canonical_alignment} hold. Fix \(\delta\in(0,1)\), use \(\xi\) from {Definition~\ref{def:mean-concentration}}, and choose \(\lambda\ge\Delta\). With probability at least \(1-\delta\), the target-hub estimator satisfies}
  \begin{equation}\label{eq:hub-response-bound}
    |\thub-\theta_0^*|\le\underbrace{\frac{\xi}{\sqrt{N_{\cS}}}}_{\text{pooled rate}}+\underbrace{|\theta_0^*-\theta_{\cS}^*|}_{\text{bias}}+\underbrace{r_\Delta}_{\text{bad-source effect}}.
  \end{equation}
\end{theorem}

{Equation~\eqref{eq:response-radius} gives \(r_\Delta\le\lambda S_{\rm out}/n_0\) as a loose upper bound. The theorem therefore also gives the simpler bound}
\begin{equation}\label{eq:main_star_bound_display}
  |\thub-\theta_0^*|\le
  {\frac{\xi}{\sqrt{N_{\cS}}}}
  +{\frac{\lambda S_{\rm out}}{n_0}}
  +{|\theta_0^*-\theta_{\cS}^*|}.
\end{equation}
Pooling informative data reduces sampling error. However, the bad-source effect could still be large because bad sources act directly on the target. The next section introduces a latent buffer to limit their influence.

\section{Protected Pooling and Paid Source Selection}\label{sec:topology}
\subsection{One-Buffer Latent Graph Fusion}\label{sec:buffer_main}

To prevent bad sources from acting directly on the target, we insert a single latent buffer \(z\), as in Figure~\ref{fig:roadmap}(b). A fusion edge joins each source to \(z\), and a single fusion edge joins the target coordinate \(\theta_0\) to \(z\). This yields the one-buffer latent graph fusion estimator, or the \emph{one-buffer estimator} for short:
\begin{equation}\label{eq:main-buffer}
  (\widehat\theta^{\rm buf},\zbuf)\in
  \argmin_{\theta_0,\ldots,\theta_m,z\in\mathbb R}
  \left\{\sum_{t=0}^m\frac{n_t}{2}(\bar x_t-\theta_t)^2
  +\lambda\sum_{t=0}^m\sqrt{n_t}|\theta_t-z|\right\},
\end{equation}
where \(\widehat\theta^{\rm buf}=(\widehat\theta_0^{\rm buf},\ldots,\widehat\theta_m^{\rm buf})\).
{The graph remains star-shaped, but the hub is now the latent buffer. Source information must pass through \(z\) before it can affect the target. At fixed \(z\), the profiling calculation in \eqref{eq:main-Huber-envelope} applies to each task coordinate, including the target. We use \(\Phi_t(z)\) for these minimized task costs, for \(t=0,\ldots,m\).}

{The one-buffer estimator limits the target estimate's shift from its own sample mean. Define the target interval and the projection onto any interval by}
\begin{equation}\label{eq:target-interval}
  I_0:=\left[\bar x_0-\frac{\lambda}{\sqrt{n_0}},\bar x_0+\frac{\lambda}{\sqrt{n_0}}\right],\qquad
  \Pi_{[a,b]}(v):=\min\{b,\max\{a,v\}\}.
\end{equation}
{The next theorem quantifies this protection and describes how informative pooling changes as harmful-source influence increases. }

\begin{theorem}[One-buffer target protection and pooling]\label{thm:main-buffer-bound}
  {Consider \eqref{eq:main-buffer} with \(\lambda>0\), and use the same \(\lambda\) in \eqref{eq:main-star}.} Then we have the following two properties.

  \smallskip\textbf{(i) Exact clipping and target protection.}
  {For arbitrary observed means, the one-buffer target estimate is unique and satisfies}
  \begin{equation}\label{eq:buffer-clipping-identity}
    \tbuf=\Pi_{I_0}(\thub),\qquad
    |\tbuf-\bar x_0|\le\frac{\lambda}{\sqrt{n_0}}.
  \end{equation}
  {On the event \(\sqrt{n_0}|\bar x_0-\theta_0^*|\le\xi\), its target error is at most \((\lambda+\xi)/\sqrt{n_0}\). If also \(\lambda\ge\xi\), then}
  \[
    |\tbuf-\theta_0^*|\le|\thub-\theta_0^*|.
  \]

  \smallskip\textbf{(ii) Pooling with target protection.}
  {Under the conditions of Theorem~\ref{thm:main-star-bound}, let \(r_\Delta\) be defined by \eqref{eq:response-radius}. With probability at least \(1-\delta\), the one-buffer estimator satisfies}
  \begin{equation}\label{eq:buffer-response-bound}
    |\tbuf-\theta_0^*|\le\min\left\{
      \frac{\xi}{\sqrt{N_{\cS}}}+|\theta_0^*-\theta_{\cS}^*|+r_\Delta,\;
    \frac{\lambda+\xi}{\sqrt{n_0}}\right\}.
  \end{equation}
\end{theorem}

{Part (i) compares the two methods' target estimators. They agree when the target-hub estimator belongs to \(I_0\). Outside this interval, the one-buffer estimator clips the target-hub estimator to the nearest endpoint. This strictly reduces target error when \(I_0\) contains the true target mean. The latent buffer itself need not belong to \(I_0\).}

{Part (ii) gives two bounds for the same fitted target. The first combines pooled sampling error, population pooling bias, and the bad-source displacement bound from Lemma~\ref{lem:hub-bad-source-displacement}. The second limits target error through the target sample size and fusion level alone. The estimator can therefore retain the gain from informative pooling while keeping the target safeguard when the combined influence of bad sources grows.}

\paragraph{{From pooling to target protection.}}
{We next examine how the target-hub and one-buffer estimates change as the number of bad sources grows. Consider equally sized tasks, with good sources sharing the target mean and bad sources sharing a sufficiently distant mean.} {The next proposition gives the exact target estimates without sampling noise.
}

\begin{proposition}[The pooling-to-protection transition]\label{prop:balance-overload}
  {Let \(g,b\ge1\), \(m=g+b\), and \(n_t=n\). The target and \(g\) good sources have population mean zero, and the other \(b\) sources have population mean \(\mu\). Use the same fixed \(\lambda>0\) in both estimators and suppose}
  \begin{equation}\label{eq:transition-separation}
    \mu>\{1+\max(1,b-g)\}\frac{\lambda}{\sqrt n}.
  \end{equation}
  {For noiseless observed means, the target estimates are}
  \begin{equation}\label{eq:balance-overload-targets}
    \thub=\frac{\lambda}{\sqrt n}
    \begin{cases}
      b/(g+1),&b\le g+1,\\
      b-g,&b>g+1,
    \end{cases}
    \qquad
    \tbuf=\frac{\lambda}{\sqrt n}\min\left\{\frac b{g+1},1\right\}.
  \end{equation}
\end{proposition}

\begin{figure}[t!]
  \centering
  \includegraphics[width=0.99\linewidth]{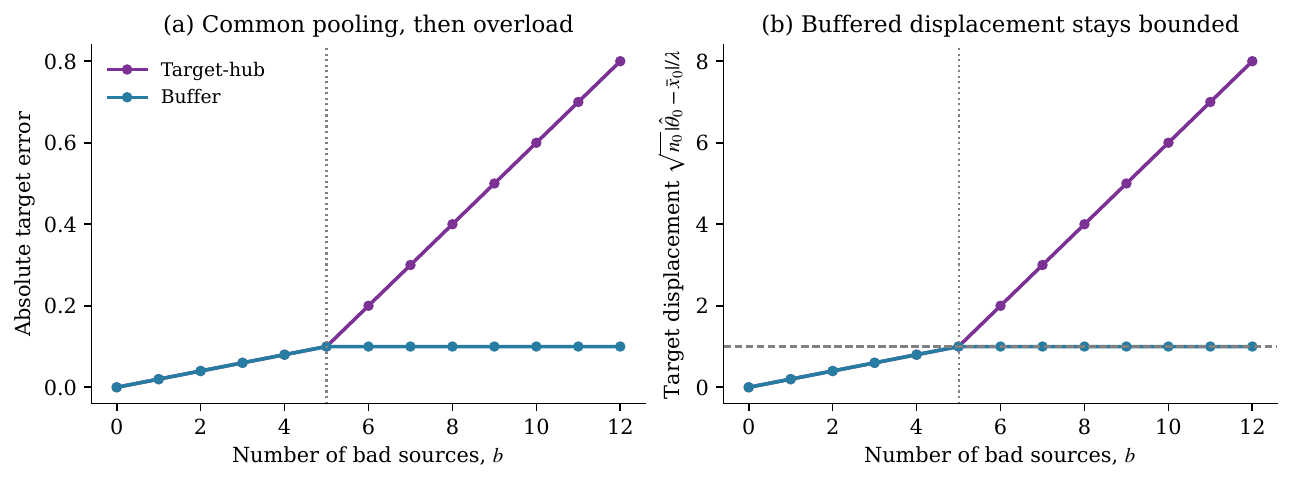}
  \caption{Target error of the target-hub and one-buffer estimates in the noiseless example of Proposition~\ref{prop:balance-overload}, with \(g=4\), \(n_t=100\), \(\lambda=1\), and \(\mu=2\). The two target estimates coincide up to \(b=g+1=5\). Beyond that point the target-hub error grows, while the one-buffer target estimate remains within \(\lambda/\sqrt{n_0}=0.1\) of its target data. The right panel checks the normalized displacement bound. These curves are deterministic, with no sampling error bars.}
  \label{fig:revision-hub-buffer}
\end{figure}

{In the noiseless case, the target-hub and one-buffer estimators agree until \(b=g+1\). Once the bad sources outnumber the target and good sources together, the target-hub error continues to grow, while the one-buffer target error remains at \(\lambda/\sqrt n\). The latent buffer may continue to move toward the bad-source cluster while the target estimate remains protected.}
{Figure~\ref{fig:revision-hub-buffer} illustrates the noiseless mechanism}, while {Corollary~\ref{cor:transition-noisy} in Appendix~\ref{app:transition} extends the results to allow sampling noise.}

\paragraph{{Pooling under a sample-size balance condition.}}
{The following sample-size balance condition reduces the bad-source displacement bound to \(\lambda S_{\rm out}/N_{\cS}\).}
\begin{corollary}[Pooling under a sample-size balance condition]\label{cor:buffer-pooled}
  {Under the conditions of Theorem~\ref{thm:main-buffer-bound}(ii), suppose the following sample-size balance condition holds:}
  \begin{equation}\label{eq:main_buffer_eta_lambda_condition}
    \eta:=\frac{S_{\rm out}\sqrt{\max_{t\in\cS}n_t}}{N_{\cS}}<1,\qquad
    \lambda(1-\eta)\ge\Delta.
  \end{equation}
  {Then \(r_\Delta=\lambda S_{\rm out}/N_{\cS}\), and thus, with probability at least \(1-\delta\), }
  \begin{equation}\label{eq:main_buffer_bound_display}
    |\tbuf-\theta_0^*|\le\min\left\{
      \frac{\xi}{\sqrt{N_{\cS}}}+\frac{\lambda S_{\rm out}}{N_{\cS}}+|\theta_0^*-\theta_{\cS}^*|,
    \frac{\lambda+\xi}{\sqrt{n_0}}\right\}.
  \end{equation}
\end{corollary}

{The corollary  states that,  under the sample size balance condition, additional informative data reduce both sampling error and the influence of retained bad sources. {This bound recovers the pooled rate established for {the scalar vanilla formulation} by \citet[Theorem~A.2]{duan2023adaptive}. However, we emphasize that our general Theorem~\ref{thm:main-buffer-bound} remains valid even when this balance condition fails, using \(r_\Delta\) to bound bad-source influence while retaining target protection. It imposes no comparability condition on task sample sizes and therefore covers transfer from much larger source datasets to a small target sample, a common setting in transfer learning \citep{bastani2021predicting,li2022transfer,he2024transfusion}.}}

\paragraph{An explicit alternative.}
{The general bound uses \(r_\Delta\), which is implicitly defined by an equation. To obtain a bound that can be evaluated directly from the sample sizes, \(\lambda\), and \(\Delta\), define the effective sample size}
\begin{equation}\label{eq:effective-sample-size}
  \alpha:=\frac{\lambda-\Delta}{\lambda+\Delta},\qquad
  N_{\rm eff}:=n_0+\sum_{t\in\cG}\min\{n_t,\alpha\sqrt{n_0n_t}\}.
\end{equation}

\begin{corollary}[An explicit one-buffer error bound]\label{cor:buffer-explicit}
  {Under the conditions of Theorem~\ref{thm:main-buffer-bound}(ii), with probability at least \(1-\delta\),}
  \begin{equation}\label{eq:buffer-effective-bound}
    |\tbuf-\theta_0^*|\le\min\left\{
      \frac{\xi}{\sqrt{N_{\cS}}}+|\theta_0^*-\theta_{\cS}^*|+\frac{\lambda S_{\rm out}}{N_{\rm eff}},
    \frac{\lambda+\xi}{\sqrt{n_0}}\right\}.
  \end{equation}
  {If \(n_t\le n_0\) for every \(t\in\cG\) and \(\lambda\ge3\Delta\), then \(N_{\rm eff}\ge N_{\cS}/2\).}
\end{corollary}

\subsection{One-Buffer Latent Graph Fusion with Dropout}\label{sec:edge_main}

The buffer limits target displacement, but retained bad sources can still affect the fit. We therefore propose to select a source set \(G\subseteq[m]\): sources in \(G\) retain their fusion edges, and each deleted edge incurs a dropout cost \(\tau>0\), as in Figure~\ref{fig:roadmap}(c). To keep selection centered on the target, constrain the buffer to the interval
\(I_0=[\bar x_0-\lambda/\sqrt{n_0},\,\bar x_0+\lambda/\sqrt{n_0}]\), determined by the target data and \(\lambda\). This gives the \emph{\uline{dropout estimator}}, $(\widehat\theta^{\rm dropout},\widehat z^{\rm dropout},\widehat G)$, which optimizes the one-buffer objective with a dropout penalty:
\begin{equation}\label{eq:main-edge-select}
  \begin{aligned}
    \argmin_{\substack{\theta\in\RR^{m+1},\,z\in I_0\\G\subseteq[m]}}
    \Bigg\{\frac12\sum_{t=0}^m n_t(\bar x_t-\theta_t)^2
    +\lambda\sum_{t\in G\cup\{0\}}\sqrt{n_t}|\theta_t-z|+\tau(m-|G|)\Bigg\},
  \end{aligned}
\end{equation}
where \(\widehat\theta^{\rm dropout}=(\widehat\theta_0^{\rm dropout},\ldots,\widehat\theta_m^{\rm dropout})\), the target edge is always retained, and only deleted source edges incur the dropout cost. A global minimizer of the scalar dropout objective can be computed in \(O(m\log m)\) time; Appendix~\ref{sec:scalar-sweep-sketch} gives the exact algorithm.

Fix \(z\in I_0\) and optimize each  task coordinate $t$ to get $\Phi_t(z)$ as in \eqref{eq:main-Huber-envelope}. The target fit equals \(z\), a retained source contributes \(\Phi_t(z)\), and a deleted source contributes only \(\tau\). Minimizing over the retained set therefore gives
\begin{equation}\label{eq:main-edge-profiled}
  \begin{aligned}
    F_\tau(z)
    &=\frac{n_0}{2}(z-\bar x_0)^2+
    \min_{G\subseteq[m]}\left\{\sum_{t\in G}\Phi_t(z)+\tau(m-|G|)\right\}\\
    &=\frac{n_0}{2}(z-\bar x_0)^2+\sum_{t=1}^m\min\{\Phi_t(z),\tau\}.
  \end{aligned}
\end{equation}
Thus \(\widehat\theta_0^{\rm dropout}=\widehat z^{\rm dropout}\in\argmin_{z\in I_0}F_\tau(z)\). Each source contributes the smaller of \(\Phi_t(z)\) and \(\tau\). Lemma~\ref{lem:main-edge-profile} gives the full profiling equivalence.

This identity reveals a direct equivalence with capped target-hub fusion. Because any \(z\in I_0\) forces the unique target minimizer \(\theta_0=z\) and makes the target--buffer edge penalty vanish, minimizing \eqref{eq:main-edge-select} over \(G\subseteq[m]\) gives each source the capped penalty \(\min\{\lambda\sqrt{n_t}|\theta_t-\theta_0|,\tau\}\) and yields the equivalent problem
\begin{equation}\label{eq:scalar-capped-direct-equiv}
  \argmin_{\theta_0\in I_0,\;\theta_1,\ldots,\theta_m\in\RR}
  \left\{\frac12\sum_{t=0}^m n_t(\bar x_t-\theta_t)^2
  +\sum_{t=1}^m\min\bigl\{\lambda\sqrt{n_t}|\theta_t-\theta_0|,\;\tau\bigr\}\right\},
\end{equation}
with identical optimal task estimates \(\widehat\theta^{\rm dropout}\). Under the buffer constraint \(z\in I_0\), introducing the buffer therefore does not itself change the dropout estimator relative to target-constrained capped direct fusion; rather, it keeps the graph formulation unified with Section~\ref{sec:buffer_main} and motivates the target region \(I_0\). What distinguishes \eqref{eq:scalar-capped-direct-equiv} from unconstrained truncated fusion \citep[as in][]{liTruncatedTransfer} is the target constraint \(\theta_0\in I_0\) together with our global recovery analysis below: constraining \(\theta_0\in I_0\) preserves the target-only displacement bound \(|\widehat\theta_0^{\rm dropout}-\bar x_0|\le\lambda/\sqrt{n_0}\) and rules out distant outlying clusters as competing global optima, while Theorem~\ref{thm:main-edge-oracle} establishes exact informative-source recovery and oracle pooling at \emph{every} global minimizer.

The dropout cost interpolates between two estimators: with $\tau=0$, deletion is free and dropout returns $\bar x_0$; for $\tau\ge\max_{t\in[m]}\max_{z\in I_0}\Phi_t(z)$, no source is worth deleting, and dropout gives the one-buffer target estimator.
{For the recovery analysis, we need a deletion gain and a distance threshold.}

\begin{definition}[{Informative fitting cost and deletion gain}]\label{def:dropout_deletion_gain}
  {For \(T\subseteq\cS\) containing the target, define}
  \begin{equation}\label{eq:scalar_deletion_budget}
    V_T^{I_0}:=\min_{z\in I_0}\sum_{t\in T}\Phi_t(z),\qquad
    V:=V_{\cS}^{I_0},\qquad
    \Delta_{I_0} := \max_{\varnothing\ne D\subseteq\cG}
    \frac{V-V_{\cS\setminus D}^{I_0}}{|D|},
  \end{equation}
  {where \(\Phi_0(z)=n_0(z-\bar x_0)^2/2\) on \(I_0\). Set \(\Delta_{I_0}=0\) if \(g=0\).}
\end{definition}

The value \(V\) is the informative pool's smallest fitting cost, excluding dropout costs. The deletion gain \(\Delta_{I_0}\) is the largest average saving per deleted good source, allowing the remaining tasks to be refitted.

\begin{definition}[{Retention threshold and localization count}]\label{def:dropout_localization_quantities}
  {For \(\lambda,\tau>0\), define}
  \begin{equation}\label{eq:dropout_cap_radius}
    c_{\lambda,\tau} :=
    \begin{cases}
      \sqrt{2\tau},&\tau\le\lambda^2/2,\\
      \tau/\lambda+\lambda/2,&\tau\ge\lambda^2/2,
    \end{cases}
    \qquad k:=b+1+\lfloor V/\tau\rfloor,
  \end{equation}
  {where the count \(k\) is the smallest integer satisfying \(k\tau>V+b\tau\).}
  {Order the good-source sample sizes as \(n_{(1)}\ge\cdots\ge n_{(g)}\), and set \(n_{(j)}=0\) for \(j>g\).}
\end{definition}

{A source costs more to retain than to drop exactly when \(|z-\bar x_t|>c_{\lambda,\tau}/\sqrt{n_t}\). {Keeping the informative pool and dropping all bad sources costs \(V+b\tau\).} The next lemma uses this comparison for the \(k\) largest good-source samples to bound the buffer's location.}

\begin{lemma}[Buffer localization]\label{lem:dropout_buffer_localization}
  {Suppose Assumption~\ref{ass:canonical_alignment} holds and \(\lambda,\tau>0\). On \(\mathcal E(\xi)\), every global minimizer of \eqref{eq:main-edge-select} satisfies}
  \[
    |\widehat z^{\rm dropout}-\theta_{\cS}^*|
    \le\min\left\{\frac{\xi+\delta_{\rm in}+\lambda}{\sqrt{n_0}},~~
    \frac{\xi+\delta_{\rm in}+c_{\lambda,\tau}}{\sqrt{n_{(k)}}}\right\}.
  \]
\end{lemma}

The first bound comes from \(I_0\), and the second uses the \(k\) good sources with the largest samples, whose sample means are close to the informative center. Moving the buffer beyond this bound makes all \(k\) sources more expensive to retain than to drop, so even the cheaper choices cost \(k\tau>V+b\tau\). Keeping the informative pool and dropping all bad sources costs only \(V+b\tau\), ruling out such a buffer. See Appendix~\ref{sec:dropout_radius_construction} for detailed calculations. If \(k>g\), only the target bound is used. The following separation condition makes each bad source cheaper to drop throughout the resulting region.

\begin{assumption}[Bad-source separation]\label{ass:dropout_separability}
  At the chosen \(\xi,\lambda,\tau\), every bad source satisfies
  \begin{equation}\label{eq:dropout_agreement_separation}
    |\theta_t^*-\theta_{\cS}^*|>
    \min\left\{\frac{\xi+\delta_{\rm in}+\lambda}{\sqrt{n_0}},
    \frac{\xi+\delta_{\rm in}+c_{\lambda,\tau}}{\sqrt{n_{(k)}}}\right\}
    +\frac{\xi+c_{\lambda,\tau}}{\sqrt{n_t}},\qquad t\in\cB.
  \end{equation}
\end{assumption}

The final term in the right hand side of  \eqref{eq:dropout_agreement_separation} covers the bad source's sampling error and the gap needed to make deletion cheaper. The buffer bound in Lemma~\ref{lem:dropout_buffer_localization}, together with the separation condition, makes every bad source cheaper to drop at a global minimizer. With those bad sources removed, deleting any nonempty \(D\subseteq\cG\) can save at most \(|D|\Delta_{I_0}\) in fitting cost after refitting, less than the dropout cost \(|D|\tau\) when \(\tau>\Delta_{I_0}\). Thus every good source is retained, including those not used to bound the buffer's location. This is formalized in the following theorem, which shows that the dropout estimator can recover exactly the informative source set and achieve oracle pooled error.

\begin{theorem}[Dropout recovery]\label{thm:main-edge-oracle}\label{thm:scalar_target_constrained_recovery}
  Suppose Assumptions~\ref{ass:canonical_concentration} and~\ref{ass:canonical_alignment} hold. Fix \(\delta\in(0,1)\) and use \(\xi\) from {Definition~\ref{def:mean-concentration}}. On the event \(\mathcal E(\xi)\) in \eqref{eq:mean-concentration-event}, {which holds with probability at least \(1-\delta\),} choose
  \begin{equation}\label{eq:dropout_unified_tuning}
    \lambda\ge2\xi+\delta_{\rm in},\qquad
    \tau>\Delta_{I_0}.
  \end{equation}
  If Assumption~\ref{ass:dropout_separability} holds, every global minimizer of \eqref{eq:main-edge-select} satisfies $\widehat G=\cG$ and %
  \begin{equation}\label{eq:main_edge_min_form}
    \widehat\theta_0^{\rm dropout}=\bar x_{\cS},~~~\text{and}~~~
    |\widehat\theta_0^{\rm dropout}-\theta_0^*|
    \le\min\left\{\frac{\xi}{\sqrt{N_{\cS}}}+|\theta_{\cS}^*-\theta_0^*|,~~
    \frac{\lambda+\xi}{\sqrt{n_0}}\right\}.
  \end{equation}
\end{theorem}

{The theorem above implies that the selected target fit is exactly the mean obtained by pooling the target with its informative sources. Its error has the two oracle terms: sampling error over \(N_{\cS}\) observations and population pooling bias, but without the bad-source effect term. The target constraint also retains the target-only safeguard.} {To be precise about the probability statement, \(1-\delta\) applies to the concentration event \(\mathcal E(\xi)\), whereas \(\tau>\Delta_{I_0}\) and \(k=b+1+\lfloor V/\tau\rfloor\) in Assumption~\ref{ass:dropout_separability} depend on the observed data and the unknown good-source set \(\cG\). Thus Theorem~\ref{thm:main-edge-oracle} establishes recovery on \(\mathcal E(\xi)\) whenever those realized-profile conditions hold, and does not by itself guarantee recovery with probability \(1-\delta\) for tuning parameters selected by cross-validation. Corollary~\ref{cor:dropout_target_region} below gives explicit sufficient conditions that hold uniformly over \(\mathcal E(\xi)\).}

{
  Theorem~\ref{thm:main-edge-oracle} permits imperfect alignment and arbitrary informative sample-size ratios. Its dropout cost condition accounts for the savings in fitting cost after deleting good sources and refitting. The following corollary gives explicit sufficient tuning and separation conditions, without requiring evaluation of the informative fitting costs.
}

\begin{corollary}[{{Explicit conditions for source recovery}}]\label{cor:dropout_target_region}\label{lem:dropout_original_range}
  Suppose Assumptions~\ref{ass:canonical_concentration} and~\ref{ass:canonical_alignment} hold. Fix \(\delta\in(0,1)\), use \(\xi\) from {Definition~\ref{def:mean-concentration}}, and choose
  \begin{equation}\label{eq:scalar_inlier_overlap}
    \lambda\ge(\xi+\delta_{\rm in})\left(1+\sqrt{\frac{\max_{t\in\cS}n_t}{\min_{t\in\cS}n_t}}\right),\qquad
    \tau\ge\lambda^2/2.
  \end{equation}
  If every bad source satisfies
  \begin{equation}\label{eq:scalar_target_constrained_separation}
    |\theta_t^*-\theta_{\cS}^*|>
    \frac{\xi+\delta_{\rm in}+\lambda}{\sqrt{n_0}}
    +\frac{\xi}{\sqrt{n_t}}+\frac{\tau+\lambda^2/2}{\lambda\sqrt{n_t}},\qquad t\in\cB,
  \end{equation}
  then, with probability at least \(1-\delta\), \eqref{eq:main_edge_min_form} holds.
\end{corollary}

The sample-size balance condition in \eqref{eq:scalar_inlier_overlap} keeps every informative sample mean inside the quadratic region of every informative profile; see Appendix~\ref{sec:dropout_corollary_proof} for the proof. The gap in \eqref{eq:scalar_target_constrained_separation} makes every bad source more expensive to retain than to drop throughout \(I_0\). Together, these conditions imply the dropout cost and separation conditions of Theorem~\ref{thm:main-edge-oracle}.

{Although Corollary~\ref{cor:dropout_target_region} gives explicit recovery conditions, the general argument of Theorem~\ref{thm:main-edge-oracle} applies more broadly, as illustrated by Proposition~\ref{prop:screening-separation}. There, bad-source sample means can lie inside \(I_0\), so retaining a source at its own mean costs zero.  However, agreement among good sources still allows dropout to recover the oracle good-source pool.}

\subsection{Comparison with Target-Centered Distance Screening}\label{subsec:screening-comparison}

Distance screening compares each source estimate with the target estimate, then pools the retained sources with the target \citep{chakraborty2026statisticalcost,tian2023glm}. For positive scales \(s_t\) determined by the sample sizes, define
\begin{equation}\label{eq:calibrated-screening-rule}
  \begin{aligned}
    \widehat G^{\rm screen}(c)&=\{t\in[m]:|\bar x_t-\bar x_0|/s_t\le c\},\qquad
    \widehat\theta_0^{\rm screen}(c)=
    \frac{n_0\bar x_0+\sum_{t\in\widehat G^{\rm screen}(c)}n_t\bar x_t}
    {n_0+\sum_{t\in\widehat G^{\rm screen}(c)}n_t},
  \end{aligned}
\end{equation}
where \(c\ge0\) is one common threshold. We consider both calibrations
\begin{equation}\label{eq:screening-calibrations}
  s_t^{\rm sum}=\frac1{\sqrt{n_0}}+\frac1{\sqrt{n_t}},\quad
  s_t^{\log}=\sqrt{\frac{\log(n_0\vee n_t)}{n_0\wedge n_t}},
\end{equation}
where \(u\vee v=\max\{u,v\}\) and \(u\wedge v=\min\{u,v\}\). For the logarithmic calibration, assume \(n_0\vee n_t\ge2\) for every source. The sum calibration is defined for all positive sample sizes. The logarithmic calibration is the scalar scale in \citet[Section 4.3]{chakraborty2026statisticalcost}, with its noise and confidence factors absorbed into \(c\).
{The following proposition compares dropout with screening under either calibration.}

\begin{proposition}[Dropout vs screening]\label{prop:screening-separation}
  Suppose Assumptions~\ref{ass:canonical_concentration} and~\ref{ass:canonical_alignment} hold {with \(\EE\varepsilon_{t,i}^2=1\) and} fixed \(\delta_{\rm in}\ge0\). {Fix \(g>b\ge1\), let \(n=\min_{t\in[m]}n_t\), and suppose \(n/n_0\to\infty\) and \(n_t\le\kappa n\) for every source, {for some fixed \(\kappa\ge1\)}.} Consider
  \begin{equation}\label{eq:screening-subgaussian-model}
    \theta_0^*=\theta_{\cS}^*=0,\qquad
    \sqrt{n_t}|\theta_t^*|\le\delta_{\rm in}\ (t\in\cG),\qquad
    \theta_t^*=1/\sqrt{n_0}\ (t\in\cB).
  \end{equation}
  {Set \(R=(\sum_{t=0}^m n_t)/n_0\), take \(\delta=R^{-4}\) in {Definition~\ref{def:mean-concentration}}, and choose \(\lambda=2\xi+\delta_{\rm in}\) and \(\tau=\lambda^2/2\).}
  For all sufficiently large \(n/n_0\), with probability at least \(1-R^{-4}\), {every global minimizer of \eqref{eq:main-edge-select} selects \(\cG\) and has target estimate \(\bar x_{\cS}\).} %
  {For either calibration in \eqref{eq:screening-calibrations}, let \(\widehat c\) range over all nonnegative common thresholds that can depend on the full data. Then}
  {
    \begin{equation}\label{eq:screening-separation-errors}
      \EE|\widehat\theta_0^{\rm dropout}-\theta_0^*|^2\le\frac{2}{N_{\cS}},\qquad
      \inf_{\widehat c}\EE|\widehat\theta_0^{\rm screen}(\widehat c)-\theta_0^*|^2
      \ge\frac{\pi_{\cB}^2}{32n_0},
  \end{equation}}
  where \(\pi_{\cB}:=\sum_{t\in\cB}n_t/\sum_{t=1}^m n_t\).
\end{proposition}

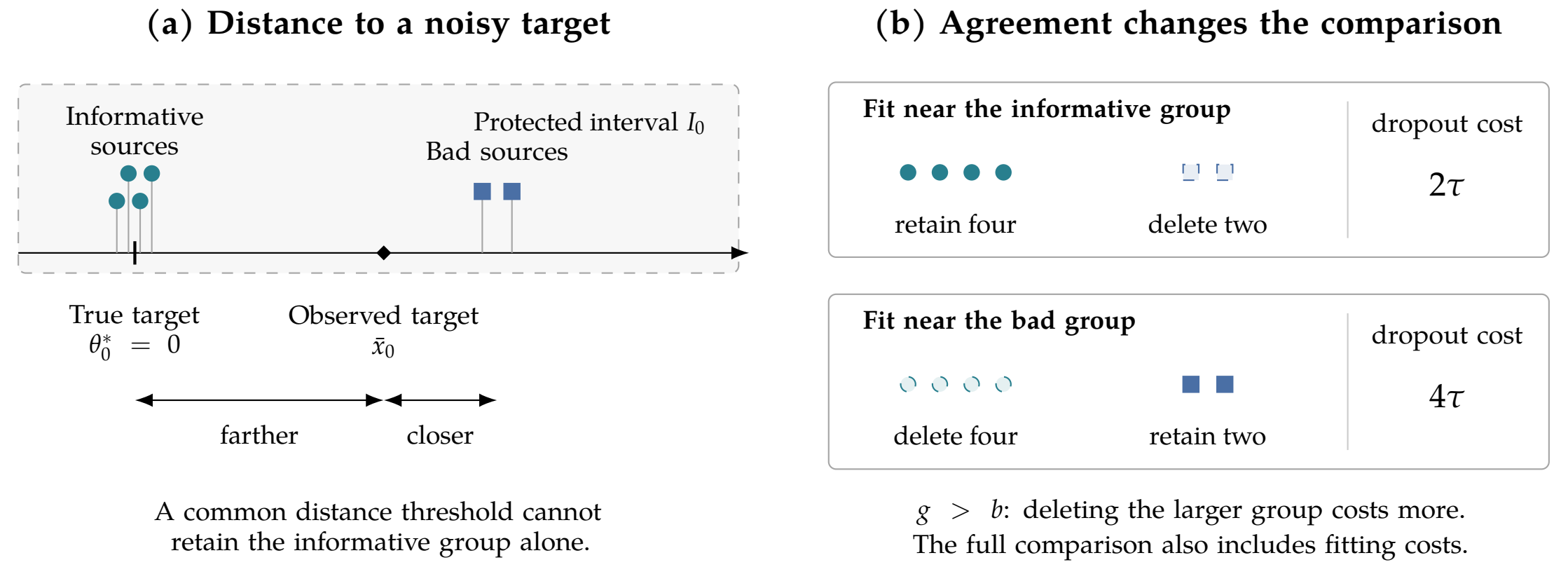
\begin{figure}[t]
  \centering
  \begingroup
  \color{black}
  \definecolor{agreementgood}{HTML}{287F8E}
  \definecolor{agreementbad}{HTML}{4A6FA5}
  \begin{tikzpicture}[
      >=Latex,
      x=1cm,y=1cm,
      every node/.style={font=\small,text=black},
      good/.style={circle,draw=agreementgood,fill=agreementgood,
      minimum size=4.0pt,inner sep=0pt},
      bad/.style={rectangle,draw=agreementbad,fill=agreementbad,
      minimum size=4.2pt,inner sep=0pt},
      deletedgood/.style={circle,draw=agreementgood,dashed,
      fill=agreementgood!12,minimum size=4.0pt,inner sep=0pt},
      deletedbad/.style={rectangle,draw=agreementbad,dashed,
      fill=agreementbad!12,minimum size=4.2pt,inner sep=0pt},
      note/.style={font=\scriptsize,align=center},
      paneltitle/.style={font=\small\bfseries,align=center,text width=6.9cm},
      rowlabel/.style={font=\scriptsize\bfseries,anchor=west,text width=4.55cm}
    ]
    \begin{scope}
      \node[paneltitle] at (3.50,4.08)
      {(a) Distance to a noisy target};
      \draw[rounded corners=2pt,draw=black!35,dashed,fill=black!3]
      (0.10,1.75) rectangle (6.90,3.53);
      \node[note,anchor=north east] at (6.72,3.40)
      {Protected interval $I_0$};
      \node[note,text width=2.10cm] at (1.20,3.10)
      {Informative sources};
      \node[note,text width=1.70cm] at (4.62,2.91)
      {Bad sources};

      \draw[->,black] (0.10,1.94) -- (7.00,1.94);
      \foreach \x/\y in {1.03/2.43,1.14/2.69,1.25/2.43,1.36/2.69} {
        \draw[black!35] (\x,1.94) -- (\x,\y);
        \node[good] at (\x,\y) {};
      }
      \foreach \x in {4.48,4.76} {
        \draw[black!35] (\x,1.94) -- (\x,2.52);
        \node[bad] at (\x,2.52) {};
      }
      \draw[black,thick] (1.20,1.83) -- (1.20,2.05);
      \fill[black] (3.55,2.01) -- (3.62,1.94) --
      (3.55,1.87) -- (3.48,1.94) -- cycle;
      \node[note,text width=2.05cm,anchor=north] at (1.20,1.57)
      {True target\\$\theta_0^*=0$};
      \node[note,text width=2.20cm,anchor=north] at (3.55,1.57)
      {Observed target\\$\bar x_0$};
      \draw[<->,black] (1.20,0.55) -- (3.55,0.55);
      \draw[<->,black] (3.55,0.55) -- (4.62,0.55);
      \node[note,anchor=north] at (2.375,0.44) {farther};
      \node[note,anchor=north] at (4.085,0.44) {closer};
      \node[note,text width=6.75cm] at (3.50,-0.67)
      {A common distance threshold cannot\\retain the informative group alone.};
    \end{scope}

    \begin{scope}[xshift=7.65cm]
      \node[paneltitle] at (3.50,4.08)
      {(b) Agreement changes the comparison};

      \draw[rounded corners=2pt,black!35]
      (0.10,1.90) rectangle (6.90,3.55);
      \node[rowlabel] at (0.30,3.28)
      {Fit near the informative group};
      \draw[black!20] (5.00,2.08) -- (5.00,3.37);
      \foreach \x in {0.85,1.15,1.45,1.75}
      \node[good] at (\x,2.70) {};
      \foreach \x in {3.52,3.84}
      \node[deletedbad] at (\x,2.70) {};
      \node[note] at (1.30,2.22) {retain four};
      \node[note] at (3.68,2.22) {delete two};
      \node[note,text width=1.60cm] at (5.94,3.14) {dropout cost};
      \node at (5.94,2.59) {$2\tau$};

      \draw[rounded corners=2pt,black!35]
      (0.10,-0.10) rectangle (6.90,1.55);
      \node[rowlabel] at (0.30,1.28)
      {Fit near the bad group};
      \draw[black!20] (5.00,0.08) -- (5.00,1.37);
      \foreach \x in {0.85,1.15,1.45,1.75}
      \node[deletedgood] at (\x,0.70) {};
      \foreach \x in {3.52,3.84}
      \node[bad] at (\x,0.70) {};
      \node[note] at (1.30,0.22) {delete four};
      \node[note] at (3.68,0.22) {retain two};
      \node[note,text width=1.60cm] at (5.94,1.14) {dropout cost};
      \node at (5.94,0.59) {$4\tau$};

      \node[note,text width=6.75cm] at (3.50,-0.67)
      {$g>b$: deleting the larger group costs more.\\[1.5pt]
      The full comparison also includes fitting costs.};
    \end{scope}
  \end{tikzpicture}
  \endgroup
  \caption{
    Source agreement with a noisy target and equally sized source samples. (a) Bad-source estimates are closer to the observed target than the informative-source estimates, although both groups lie inside \(I_0\). A common distance threshold cannot retain the informative group alone. (b) Both candidate pools include the target. Deleting two bad sources costs \(2\tau\), whereas deleting four informative sources costs \(4\tau\).  Proposition~\ref{prop:screening-separation} establishes recovery of the informative pool with high probability. %
  }
  \label{fig:source-agreement-mechanism}
\end{figure}

{In Proposition~\ref{prop:screening-separation}, the target sample is much smaller than each source sample, a common setting in transfer learning \citep{bastani2021predicting,he2024transfusion}. Borrowing from prior informative sources can therefore be especially valuable.
Screening, however, uses the often noisy target sample mean \(\bar x_0\) to decide which sources to borrow from \citep{chakraborty2026statisticalcost,tian2023glm}. Target noise can make every bad source have a smaller screening distance than every informative source (Figure~\ref{fig:source-agreement-mechanism}, panel~a), and thus a common threshold that retains an informative source must also retain every bad source.} {In contrast, dropout estimates a latent center jointly from the target and retained sources, so source agreement can guide selection. The informative sources can fit together at low cost, and dropping the smaller bad-source group costs less than abandoning the larger informative group (Figure~\ref{fig:source-agreement-mechanism}, panel~b).}
{Section~\ref{subsec:source-agreement-experiment} illustrates this difference numerically as source sample sizes grow.} {The unit-variance requirement \(\EE\varepsilon_{t,i}^2=1\) in Proposition~\ref{prop:screening-separation} enters only the screening lower bound: together with unit variance proxy in Assumption~\ref{ass:canonical_concentration}, it yields \(\EE\varepsilon_{t,i}^3=0\) and \(\EE\varepsilon_{t,i}^4\le3\) (Lemma~\ref{lem:screening-positive-noise}), preventing strongly skewed small-\(n_0\) target noise from never falling closer to the bad-source center (for example, at \(n_0=1\) with noise taking values \(1/3\) with probability \(0.9\) and \(-3\) with probability \(0.1\), both target realizations lie closer to \(0\) than to \(1\)).}
{\keymessage{In summary, source agreement enables dropout to recover the informative pool even when distance to a noisy target favors bad sources.}}

\section{Graph Fusion for Regression Transfer}\label{sec:regression_extension_main}

{The mean model separates target protection from informative pooling. We now extend both roles to regression, where the design matrices determine how coefficient changes affect fitting loss.}

\subsection{Regression Model and Protected Pooling}\label{subsec:regression-protected-pooling}

{For each task \(t\in\{0,\ldots,m\}\), observe}
\[
  y_t=X_t\beta_t^*+\varepsilon_t,\qquad
  X_t\in\mathbb R^{n_t\times p},\quad y_t\in\mathbb R^{n_t},
\]
{where task \(0\) is the target. Write \(H_t:=X_t^\top X_t\) {and} \(\beta=(\beta_0,\ldots,\beta_m)\). The one-buffer regression estimator is}
\begin{equation}\label{eq:reg-buffer}
  (\widehat\beta^{\rm buf},\widehat z^{\rm buf})\in
  \argmin_{\beta\in(\mathbb R^p)^{m+1},\ z\in\mathbb R^p}
  \left\{{\frac12\sum_{t=0}^m\|y_t-X_t\beta_t\|_2^2}
  +\lambda\sum_{t=0}^m\sqrt{n_t}\|\beta_t-z\|_2\right\},\qquad \lambda>0.
\end{equation}
{We retain \(\cG,\cS,\cB,N_{\cS}\), and \(S_{\rm out}\) from the mean model, and the population pooled coefficient is defined by}
\begin{equation}\label{eq:regression_pooled_oracle}
  \beta_{\cS}^*:=\left(\sum_{t\in\cS}H_t\right)^{-1}
  \sum_{t\in\cS}H_t\beta_t^*.
\end{equation}
{The following assumption ensures that this inverse exists and specifies the design, alignment, and noise radius used in the bounds.} With an overload of notation, we use \(\xi\) again to denote the regression score radius supplied by the assumption.

\begin{assumption}[Regression regularity and concentration]\label{ass:regression_port}
  {There exist \(0<\rho\le L<\infty\), \(\delta_{\rm in}\ge0\), and \(\xi\ge0\) such that:}
  \begin{enumerate}[leftmargin=1.6em]
    \item {For every informative task \(t\in\cS\),}
      $
      \rho I_p\preceq n_t^{-1}H_t\preceq L I_p.
      $
    \item {The informative coefficients satisfy}
      $\sqrt{n_t}\|\beta_t^*-\beta_{\cS}^*\|_2\le\delta_{\rm in}$, $t\in\cS.$
    \item {The pooled informative score and taskwise scores satisfy}
      $\left\|\sum_{t\in\cS}X_t^\top\varepsilon_t\right\|_2\le\xi\sqrt{N_{\cS}}$, $\|X_t^\top\varepsilon_t\|_2\le\xi\sqrt{n_t}$, $0\le t\le m$.
  \end{enumerate}
\end{assumption}

{The first condition makes the least-squares fit for each informative task unique and limits its sensitivity to noise. We write \(\kappa:=L/\rho\). The second keeps each informative coefficient within \(\delta_{\rm in}/\sqrt{n_t}\) of the pooled coefficient. The third bounds the noise terms in the individual and pooled least-squares equations. The results below hold on this noise event. Bad-source design matrices may be singular.}

\begin{definition}[{Protected region and pooled fit}]\label{def:regression-benchmarks}
  {Let \(\widehat\beta_0:=H_0^{-1}X_0^\top y_0\) be the target-only least-squares fit. Define the protected target region and the informative pooled fit by}
  \begin{equation}\label{eq:reg_target_region}
    K_0:=\{v\in\mathbb R^p:\|H_0(v-\widehat\beta_0)\|_2\le\lambda\sqrt{n_0}\},\qquad
    \widehat\beta_{\cS}:=\left(\sum_{t\in\cS}H_t\right)^{-1}\sum_{t\in\cS}X_t^\top y_t.
  \end{equation}
  {For a positive definite matrix \(H\) and a nonempty closed convex set \(K\), write \(\|v\|_H=(v^\top Hv)^{1/2}\) and \(\Pi_K^H(z):=\argmin_{v\in K}\|v-z\|_H^2\).}
\end{definition}

{The pooled fit is the regression analogue of \(\bar x_{\cS}\). If \(H_0=n_0I_p\), then \(K_0\) is a ball of radius \(\lambda/\sqrt{n_0}\) around \(\widehat\beta_0\); in general, it permits less movement in directions measured more strongly by the target design. The theorem below shows that the fitted target is the \(H_0\)-metric projection of the buffer onto \(K_0\).}

\begin{definition}[{Regression bad-source effect radius}]\label{def:regression-bad-source-radius}
  {{Set \(D_{\rm reg}:=2\kappa\xi+L\delta_{\rm in}\), \(C_\kappa:=(\kappa+1)/(2\sqrt\kappa)\), and \(q_{\rm reg}:=(\lambda+D_{\rm reg})/(\rho\sqrt{n_0})\). For \(\lambda\ge D_{\rm reg}\) and \(r\ge0\), define}}
  \begin{equation}\label{eq:regression_response_radius}
    \!\mathcal L_{\rm reg}(r):=\frac1{C_\kappa}\sum_{t\in\cS}\min\{\rho n_tr,(\lambda-D_{\rm reg})\sqrt{n_t}\},\;
    r_{\rm reg}:=\max\{r\le q_{\rm reg}:\mathcal L_{\rm reg}(r)\le\lambda S_{\rm out}\}.
  \end{equation}
\end{definition}

{Here \(D_{\rm reg}\) plays the role of \(\Delta\) in the mean case, while \(C_\kappa\) accounts for the design geometry. Like \(r_\Delta\), \(r_{\rm reg}\) bounds the target's displacement from the informative pooled fit caused by bad sources.}

\begin{theorem}[One-buffer regression protection and pooling]\label{thm:regression_buffer}
  {Consider \eqref{eq:reg-buffer} with \(\lambda>0\).} Then the following hold.

  \smallskip\textbf{(i) Target projection and protection.}
  {If the target Gram and score bounds in Assumption~\ref{ass:regression_port} hold, then for arbitrary source data the fitted target coefficient is unique, and every minimizing buffer satisfies}
  \begin{equation}\label{eq:regression_target_projection}
    \widehat\beta_0^{\rm buf}=\Pi_{K_0}^{H_0}(\widehat z^{\rm buf}),\qquad
    \|\widehat\beta_0^{\rm buf}-\beta_0^*\|_2
    \le\frac{\lambda+\xi}{\rho\sqrt{n_0}}.
  \end{equation}

  \smallskip\textbf{(ii) {General displacement and error bounds.}}
  {Suppose Assumption~\ref{ass:regression_port} holds and \(\lambda\ge D_{\rm reg}\).}
  {Every global minimizer satisfies \(\|\widehat\beta_0^{\rm buf}-\widehat\beta_{\cS}\|_2\le r_{\rm reg}\), and hence}
  \begin{equation}\label{eq:regression_buffer_response_bound}
    \begin{split}
      \|\widehat\beta_0^{\rm buf}-\beta_0^*\|_2\le
      \min\Bigg\{&\frac{\xi}{\rho\sqrt{N_{\cS}}}
        +\|\beta_0^*-\beta_{\cS}^*\|_2+r_{\rm reg},\;\;
      \frac{\lambda+\xi}{\rho\sqrt{n_0}}\Bigg\}.
    \end{split}
  \end{equation}
\end{theorem}

\paragraph{An explicit alternative.}
{As in Corollary~\ref{cor:buffer-explicit}, an effective sample size gives an explicit bound on bad-source displacement. For \(\lambda>D_{\rm reg}\), define}
\begin{equation}\label{eq:regression_effective_sample_size}
  \alpha_{\rm reg}:=\frac{\lambda-D_{\rm reg}}{\lambda+D_{\rm reg}},\qquad
  N_{\rm eff}^{\rm reg}:=\sum_{t\in\cS}
  \min\{n_t,\alpha_{\rm reg}\sqrt{n_0n_t}\}.
\end{equation}
\begin{corollary}[An explicit one-buffer regression bound]\label{cor:regression_explicit}
  {Under the conditions of Theorem~\ref{thm:regression_buffer}(ii), with \(\lambda>D_{\rm reg}\),}
  {we have \(r_{\rm reg}\le C_\kappa\lambda S_{\rm out}/(\rho N_{\rm eff}^{\rm reg})\), and therefore}
  \begin{equation}\label{eq:regression_buffer_effective_bound}
    \begin{split}
      \|\widehat\beta_0^{\rm buf}-\beta_0^*\|_2\le
      \min\Bigg\{&\frac{\xi}{\rho\sqrt{N_{\cS}}}
        +\|\beta_0^*-\beta_{\cS}^*\|_2
        +\frac{C_\kappa\lambda S_{\rm out}}{\rho N_{\rm eff}^{\rm reg}},\;
      \frac{\lambda+\xi}{\rho\sqrt{n_0}}\Bigg\}.
    \end{split}
  \end{equation}
\end{corollary}

\paragraph{Pooling under a sample-size balance condition.}
{As in Corollary~\ref{cor:buffer-pooled}, a balance condition gives a bad-source bound with denominator \(N_{\cS}\). The regression version also accounts for design imbalance through \(\kappa\):}
\begin{equation}\label{eq:regression_pooled_condition}
  \eta:=\frac{S_{\rm out}\sqrt{\max_{t\in\cS}n_t}}{N_{\cS}},\qquad
  \kappa\eta<1,\qquad
  \lambda(1-\kappa\eta)\ge D_{\rm reg}.
\end{equation}

\begin{corollary}[Fully pooled regression bound]\label{cor:regression_pooled}
  {Suppose Assumption~\ref{ass:regression_port} and \eqref{eq:regression_pooled_condition} hold, with \(\lambda>0\). Every global minimizer has \(\widehat\beta_t^{\rm buf}=\widehat z^{\rm buf}\) for \(t\in\cS\), the buffer is unique, and}
  \begin{equation}\label{eq:regression_buffer_bound_main}
    \begin{split}
      \|\widehat\beta_0^{\rm buf}-\beta_0^*\|_2\le
      \min\Bigg\{&\frac{\xi}{\rho\sqrt{N_{\cS}}}
        +\|\beta_0^*-\beta_{\cS}^*\|_2
        +\frac{\lambda S_{\rm out}}{\rho N_{\cS}},\;
      \frac{\lambda+\xi}{\rho\sqrt{n_0}}\Bigg\}.
    \end{split}
  \end{equation}
\end{corollary}

{For \(p=1\) and \(H_t=n_t\) on informative tasks, this corollary recovers the scalar pooled specialization \eqref{eq:main_buffer_bound_display}. This pooled regression conclusion under the balance condition is also consistent with {the guarantees for the vanilla formulation of} \citet[Theorem~A.2]{duan2023adaptive}. However, our general Theorem \ref{thm:regression_buffer} is beyond their scope, because it allows bad-source sample sizes to be much larger than the good-source sample sizes.}

\subsection{{Regression Dropout}}\label{subsec:regression-source-selection}

{Suppose \(H_t\succ0\) for all tasks and write \(\widehat\beta_t:=H_t^{-1}X_t^\top y_t\). For \(\lambda,\tau>0\), let $(\widehat\beta^{\rm dropout},\widehat z^{\rm dropout},\widehat G)$ optimize the regression dropout objective:}
\begin{equation}\label{eq:reg-edge}
  \begin{aligned}
    \argmin_{\substack{\beta\in(\RR^p)^{m+1},\,z\in K_0\\G\subseteq[m]}}
    \Bigg\{{\frac12\sum_{t=0}^m\|y_t-X_t\beta_t\|_2^2}
    +\lambda\sum_{t\in G\cup\{0\}}\sqrt{n_t}\|\beta_t-z\|_2+\tau(m-|G|)\Bigg\}.
  \end{aligned}
\end{equation}
{As in the mean case, restricting the buffer to \(K_0\) gives \(\widehat\beta_0^{\rm dropout}=\widehat z^{\rm dropout}\), by Theorem~\ref{thm:regression_buffer}(i).}
{We collect the quantities needed for recovery  below.}

\begin{definition}[{Regression dropout quantities}]\label{def:regression_dropout_quantities}
  {At a fixed buffer \(z\), define the task costs and, for \(0\in T\subseteq\cS\), the recovery quantities by}
  \begin{equation}\label{eq:reg_dropout_centered_profile_main}
    \begin{aligned}
      \Psi_t(z)&:=\min_{v\in\RR^p}
      \left\{\frac12(v-\widehat\beta_t)^\top H_t(v-\widehat\beta_t)
      +\lambda\sqrt{n_t}\|v-z\|_2\right\},\\
      V_T^{\rm reg}&:=\min_{z\in K_0}\sum_{t\in T}\Psi_t(z),\qquad
      V^{\rm reg}:=V_{\cS}^{\rm reg},\\
      \Delta_{K_0}^{\rm reg}&:=\max_{\varnothing\ne D\subseteq\cG}
      \frac{V^{\rm reg}-V_{\cS\setminus D}^{\rm reg}}{|D|},\qquad
      k:=b+1+\lfloor V^{\rm reg}/\tau\rfloor.
    \end{aligned}
  \end{equation}
  {Set \(\Delta_{K_0}^{\rm reg}=0\) if \(g=0\). We reuse \(k\) with an overload of notation, and use \(c_{\lambda,\tau}\) and the ordering from Definition~\ref{def:dropout_localization_quantities}, with \(n_{(k)}^{-1/2}=+\infty\) if \(k>g\).}
\end{definition}

\begin{assumption}[Regression dropout separability]\label{ass:regression_dropout_separability}
  {Assume the Gram bounds in Assumption~\ref{ass:regression_port} also hold for every bad source, and}
  \begin{equation}\label{eq:regression_dropout_agreement_separation}
    \|\beta_t^*-\beta_{\cS}^*\|_2
    >\min\left\{
      \frac{\xi+\rho\delta_{\rm in}+\lambda}{\rho\sqrt{n_0}},\;
      \frac{\xi+\rho\delta_{\rm in}+c_{\lambda,\rho\tau}}{\rho\sqrt{n_{(k)}}}
    \right\}+\frac{\xi+c_{\lambda,\rho\tau}}{\rho\sqrt{n_t}},
    \qquad t\in\cB.
  \end{equation}
\end{assumption}

{The following result is the regression counterpart of Theorem~\ref{thm:main-edge-oracle}.}

\begin{theorem}[Regression dropout recovery]\label{thm:regression_edge_oracle}\label{thm:reg_target_constrained_recovery}
  {Suppose Assumption~\ref{ass:regression_port} holds and choose}
  \begin{equation}\label{eq:reg_edge_lambda_condition}
    \lambda\ge D_{\rm reg},\qquad
    \tau>\Delta_{K_0}^{\rm reg}.
  \end{equation}
  {If Assumption~\ref{ass:regression_dropout_separability} holds, every global minimizer of \eqref{eq:reg-edge} satisfies \(\widehat G=\cG\) and}
  \begin{equation}\label{eq:regression_edge_oracle_bound}
    \widehat\beta_0^{\rm dropout}=\widehat\beta_{\cS},\quad\text{and}\quad
    \|\widehat\beta_0^{\rm dropout}-\beta_0^*\|_2
    \le\min\left\{
      \frac{\xi}{\rho\sqrt{N_{\cS}}}+\|\beta_0^*-\beta_{\cS}^*\|_2,\;
    \frac{\lambda+\xi}{\rho\sqrt{n_0}}\right\}.
  \end{equation}
\end{theorem}

{As in Theorem~\ref{thm:main-edge-oracle}, the recovery implication holds deterministically on the score event whenever the realized-profile conditions \(\tau>\Delta_{K_0}^{\rm reg}\) and \eqref{eq:regression_dropout_agreement_separation} are met.} {Appendix~\ref{app:regression-dropout-proof} gives the proof and explicit sufficient conditions analogous to Corollary~\ref{cor:dropout_target_region}.}

\section{Numerical Studies}\label{sec:experiments}

{We assess target protection and source selection through controlled simulations and two real-data studies. {The simulations vary the numbers of good and bad sources and examine source agreement as source sample sizes grow.} We then study body-mass mean estimation across Penguins groups and prediction across Parkinson's patients, using target cross-validation to tune the methods.}

\subsection{Synthetic Ablation Studies}\label{subsec:synthetic}

{To ablate the roles of buffering and source selection,} we run two sweeps in both the mean and regression models: fixing $g=5$ while varying $b\in\{0,\ldots,10\}$, and fixing $b=5$ while varying $g\in\{0,\ldots,10\}$. Each grid point uses 50 repetitions (1,100 runs per model) with independent unit-variance Gaussian noise. The mean model uses $n_t=20$, target and good-source means $0$, and bad-source means $5$, while the regression model uses $n_t=50$, $p=5$, a common correlated Gram matrix $Q$ with eigenvalues in $[1,2]$, target and good-source coefficients $0$, and bad-source coefficients $12e_1$. At each grid point, with $m=g+b$, we choose $\xi$ so that the joint noise bounds hold with probability at least $0.95$ and set $\tau=\lambda^2/2$, where
\$
\text{Mean:}\quad &\xi=\sqrt{2\log\{2(m+2)/0.05\}},\qquad \lambda=2\xi,\\
\text{Regression:}\quad &\xi=\sqrt2\left[\sqrt5+\sqrt{2\log\{(m+2)/0.05\}}\right],\qquad \lambda=4\xi.
\$
Details on the matrix $Q$, the alternating regression solver, and global-optimality certificates appear in Appendix~\ref{subsec:synthetic-details}.

\begin{figure}[t!]
  \centering
  \includegraphics[width=0.92\linewidth]{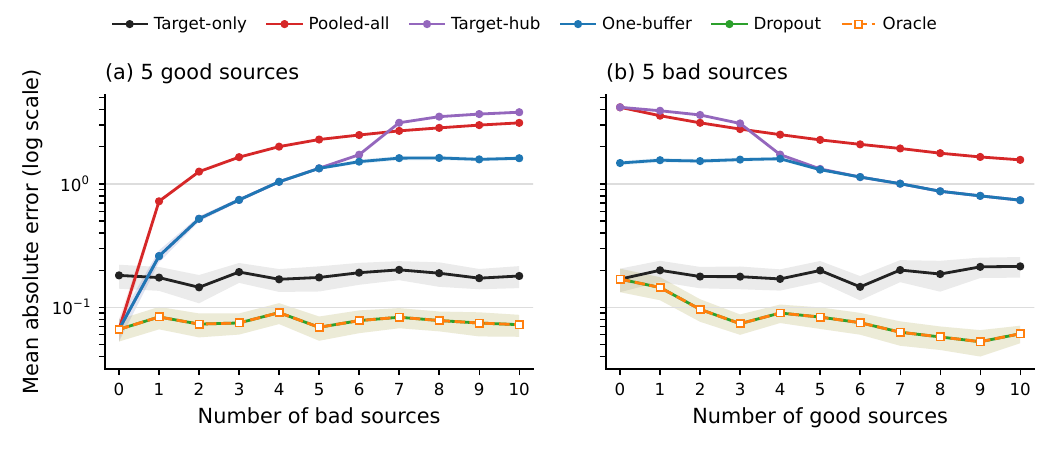}
  \caption{{Gaussian mean experiments. Curves show mean absolute target error on a logarithmic vertical scale, with pointwise 95\% Monte Carlo confidence bands. {\texttt{Dropout} and \texttt{Oracle}} overlap.}}
  \label{fig:synthetic-summary}
\end{figure}

\begin{figure}[t!]
  \centering
  \includegraphics[width=0.92\linewidth]{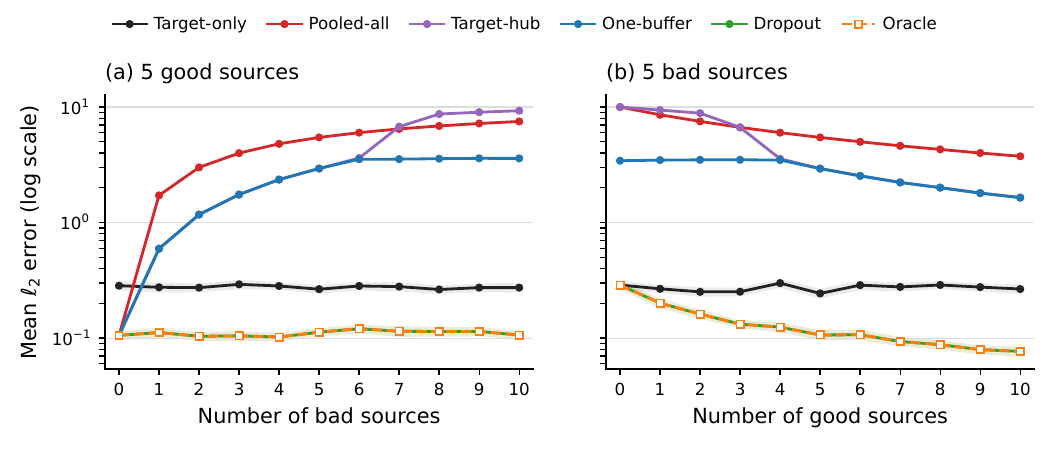}
  \caption{{Correlated-design regression experiments. Curves show mean Euclidean target error on a logarithmic vertical scale, with pointwise 95\% Monte Carlo confidence bands. {\texttt{Dropout} and \texttt{Oracle}} overlap.}}
  \label{fig:regression-summary}
\end{figure}

Figures~\ref{fig:synthetic-summary} and~\ref{fig:regression-summary} {show similar patterns} in both models. When bad sources dominate, \texttt{One-buffer} achieves much smaller target error than \texttt{Target-hub} because its single target edge bounds displacement from \texttt{Target-only}. Adding source selection completes the gain: \texttt{Dropout} recovers the exact informative pool in all 1,100 runs of each model, with certified global optimality in regression, and closely tracks \texttt{Oracle}.

\subsection{Source Agreement with a Noisy Target}\label{subsec:source-agreement-experiment}

{We illustrate Proposition~\ref{prop:screening-separation} as the source-to-target ratio $r=n/n_0$ grows from $10^4$ to $10^6$, with $g=4$ good sources and $b=2$ bad sources under independent unit-variance Gaussian noise. In the mean model, we take $n_0=20$, target mean $\theta_0^*=0$, good-source means within $1/(2\sqrt n)$ of zero (averaging to zero), and bad-source means $1/\sqrt{n_0}$. {In the analogous correlated-design regression model, we take $p=5$, $n_0=50$, the common Gram matrix $Q$ from Section~\ref{subsec:synthetic}, $\beta_0^*=\beta_t^*=0$ for $t\in\cG$, and $\beta_t^*=e_1/\sqrt{n_0}$ for $t\in\cB$.}}

{We compare \texttt{Dropout} with \texttt{Target-only}, \texttt{Oracle}, and {three external baselines: target-centered distance screening followed by pooling (\texttt{Screening}; \citealp{chakraborty2026statisticalcost}), clustered ARMUL (\texttt{ARMUL}; \citealp{duan2023adaptive}) with the true cluster count $K=2$, and a sample-split convex Q-aggregation analogue of Trans-Lasso (\texttt{Q-Agg}; \citealp{li2022transfer}). Implementation details and threshold formulas appear in Appendices~\ref{subsec:external-baselines} and~\ref{subsec:source-agreement-details}.}}

\begin{figure}[t]
  \centering
  \includegraphics[width=0.92\linewidth]{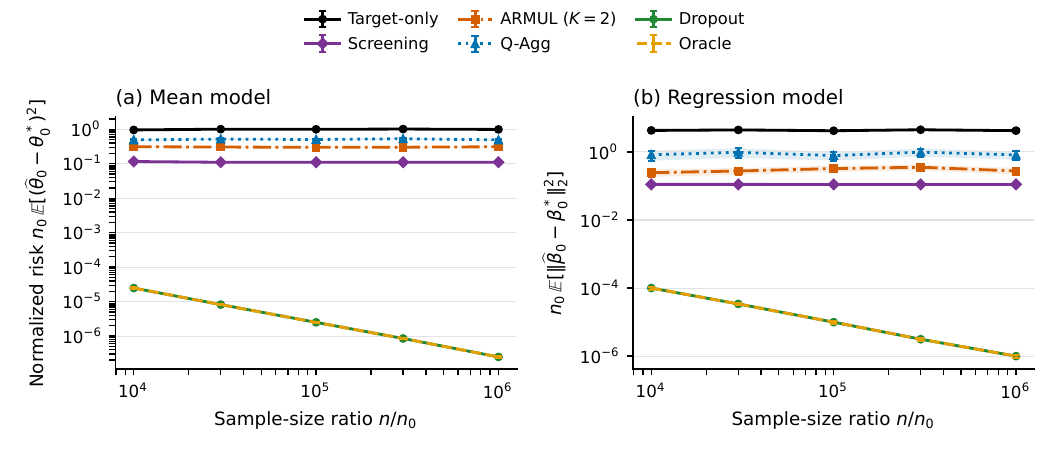}
  \caption{{Source agreement with a noisy target {in the (a) mean and (b) regression models. \texttt{Dropout} follows \texttt{Oracle} as source samples grow, whereas \texttt{Screening}, \texttt{ARMUL} ($K=2$), and \texttt{Q-Agg} plateau on the target-noise scale. Curves average 5,000 repetitions per ratio in (a) and 200 in (b), while error bars and bands are pointwise {\color{black}$95\%$} Monte Carlo confidence intervals.}}}
  \label{fig:source-agreement-experiment}
\end{figure}

Figure~\ref{fig:source-agreement-experiment} shows a sharp separation in both the mean and regression models as the source-to-target ratio $r=n/n_0$ grows. \texttt{Dropout} is the only method that tracks \texttt{Oracle}: it recovers all four informative sources and drops both bad sources in every run, so its normalized risk decreases at the $1/(1+4r)$ oracle rate. By contrast, all three external baselines plateau on the target-noise scale and fail to benefit from larger source samples.

Each baseline fails for a distinct reason. \texttt{Screening} retains all sources in nearly every draw and stays near the pooled-all limit. This is not a tuning artifact of its logarithmic threshold, as even choosing the best common threshold in \eqref{eq:calibrated-screening-rule} using the true target parameter still leaves the error on the target-noise scale (Proposition~\ref{prop:screening-separation}; Appendix~\ref{subsec:source-agreement-details}). \texttt{ARMUL}, even with the true $K=2$, separates the good and bad sources into two clusters but still assigns the target to whichever center is closer to its noisy sample estimate. \texttt{Q-Agg} similarly plateaus because target noise and sample splitting prevent reliable aggregation weights. Exploiting agreement among the increasingly precise informative sources enables \texttt{Dropout} to recover \texttt{Oracle} despite target noise.

\subsection{Palmer Penguins Body Mass}\label{subsec:penguins}

The simulations specify which sources are informative. This section uses the Palmer Penguins dataset \citep{horst2020palmerpenguins} to check whether target protection and source selection can improve mean estimation across heterogeneous real groups. We estimate mean body mass in 15 domains defined by species, island, and year, each with at least 10 observations. Domains sharing a species can have compatible means, whereas body mass differs substantially across species.

Each domain serves in turn as the target, with the other 14 domains as sources. {In each of 25 repetitions per domain, we draw $8$ target instances without replacement. Both 3-fold cross-validation (CV) and leave-one-out CV split these same $8$ instances into training and validation folds. Each source contributes its full-domain empirical mean and sample size.} CV selects the fusion parameter  and, for \texttt{Dropout}, the dropout cost. Each fusion method minimizes CV mean squared error and then refits on all $8$ instances. {\texttt{Dropout}} selects sources again during refitting. {\texttt{Target-only}} is the mean of these same $8$ instances. Neither {\texttt{Target-only}} nor {\texttt{Pooled-all}} requires tuning.

{We evaluate each final estimator against the empirical mean of the entire target domain, including the $8$ sampled instances.  The full-domain mean serves as a finite-population reference and is not used for parameter selection or refitting.} {For method $M$, let $\widehat\mu_{M,d,r}$ be its final estimate in domain $d$ and repetition $r$, and let $\bar x_d^{\rm full}$ be the full-domain empirical mean used as the reference. With $T$ denoting \texttt{Target-only}, we compute the root mean squared error (RMSE) and relative RMSE separately for each CV procedure as}
\[
  \operatorname{RMSE}_{M,d}:=\sqrt{\frac1{25}\sum_{r=1}^{25}(\widehat\mu_{M,d,r}-\bar x_d^{\rm full})^2},
  \qquad
  \operatorname{RelRMSE}_{M}:=\frac{1/{15}\cdot\sum_{d=1}^{15}\operatorname{RMSE}_{M,d}}{1/{15}\cdot\sum_{d=1}^{15}\operatorname{RMSE}_{T,d}}.
\]
{A relative RMSE below one indicates smaller mean RMSE than {\texttt{Target-only}}.} Appendix~\ref{subsec:penguins-domain} provides preprocessing, tuning details, and domain-level results.

\begin{table}[t!]
  \centering
  \color{black}
  {
    \caption{{Palmer Penguins mean estimation after cross-validation and refitting on all eight target instances. {Relative RMSE} is the overall mean RMSE across 15 domains divided by the {mean {\texttt{Target-only}} RMSE across those domains}. Each domain's RMSE is computed over the same {25 repetitions}. Smaller is better.}
    Shading marks the lowest mean error under each CV procedure.}
    \label{tab:penguins-main}
    \footnotesize
    \setlength{\tabcolsep}{3.5pt}
    \begin{tabular}{lccccc|ccc}
      \toprule
      & & & & & & \multicolumn{3}{c}{{External baselines}} \\
      \cmidrule(lr){7-9}
      CV procedure & Target-only & Pooled-all & Target-hub & One-buffer & \cellcolor{gray!12}Dropout & {Screening} & {ARMUL} & {Q-Agg} \\
      \midrule
      3-fold & $1.000$ & $4.975$ & $2.736$ & $1.586$ & \cellcolor{gray!12} {$0.757$} & {$0.872$} & {$0.771$} & {$0.856$} \\
      Leave-one-out & $1.000$ & $4.975$ & $2.737$ & $1.586$ & \cellcolor{gray!12}$0.754$ & {$0.860$} & {$0.757$} & {$0.866$} \\
      \bottomrule
    \end{tabular}
  }
\end{table}

{Table~\ref{tab:penguins-main} collects the results. {\texttt{Dropout}} achieves relative RMSEs of $0.757$ under 3-fold CV and $0.754$ under leave-one-out CV, improving on {\texttt{Target-only}} in 11 of the 15 domains under each procedure. {\texttt{Pooled-all}}, {\texttt{Target-hub}}, and {\texttt{One-buffer}} have overall relative RMSE above $1$.} {\texttt{Dropout} also attains the lowest overall relative RMSE, outperforming all three external baselines: \texttt{Screening} ($0.872$ / $0.860$), \texttt{Q-Agg} ($0.856$ / $0.866$), and \texttt{ARMUL} ($0.771$ / $0.757$; $K$ tuned by CV over $\{2,3,4\}$). \texttt{ARMUL} is the closest competitor on mean error and improves on \texttt{Target-only} in $12/15$ and $13/15$ domains, respectively, while \texttt{Dropout} achieves lower overall error without specifying or tuning a cluster count $K$.}
{The selected sources help explain this gain. Same-species sources are retained more often than sources differing in species, island, and year: the fractions retained within these groups are $0.736$ versus $0.296$ under 3-fold CV and $0.771$ versus $0.309$ under leave-one-out CV, calculated across domains and repetitions (Table~\ref{tab:penguins-selection-appendix}). This pattern favors biologically plausible source relationships.}

\subsection{Parkinson's Disease Telemonitoring Regression}\label{subsec:parkinsons}

{We next ask whether selective transfer improves prediction when source differences affect regression coefficients using the Parkinson's Telemonitoring dataset \citep{tsanas2009accurate}. The dataset contains 5,875 voice recordings from 42 individuals with early-stage Parkinson's disease \citep{tsanas2009accurate}. Each patient serves as the target, with the other 41 patients as sources. We predict total Unified Parkinson's Disease Rating Scale (total UPDRS) scores from 16 continuous voice features and an intercept, giving $p=17$ coefficients. Clinical assessments were less frequent than recordings, and the dataset authors assigned intermediate scores by linearly interpolating successive clinical ratings.}

{For each patient, we generate $10$ random splits into a non-test target pool and a test set. The pool contains 55, 58, or 60 instances, depending on the patient. Both CV procedures select parameters within the same pool, followed by refitting on the entire pool and evaluation on the same test set. The CV criterion is mean squared prediction error on the original total-UPDRS scale. {All} methods use fixed ridge regularization with $\gamma=10^{-5}$ and an unpenalized intercept because some unregularized local fits are singular. {For \texttt{Dropout}, each final refit is solved globally at the selected parameters.} Appendix~\ref{subsec:parkinsons-domain} gives the fitting-pool construction, tuning, and computational details.}

\begin{table}[t!]
  \centering
  \color{black}
  \caption{{Parkinson's prediction after cross-validation and refitting on all 55, 58, or 60 non-test target instances. Every method uses $\gamma=10^{-5}$. Relative RMSE is {the mean test RMSE over ten repetitions and 42 patients, divided by the corresponding mean test RMSE of the {\texttt{Target-only}} regression estimator}. Smaller is better.} Shading marks the lowest mean error under each CV procedure.}
  \label{tab:parkinsons-regression-main}
  \footnotesize
  \setlength{\tabcolsep}{3.5pt}
  \begin{tabular}{lccccc|ccc}
    \toprule
    & & & & & & \multicolumn{3}{c}{{External baselines}} \\
    \cmidrule(lr){7-9}
    CV procedure & Target-only & Pooled-all & Target-hub & One-buffer & \cellcolor{gray!12}Dropout & {Screening} & {ARMUL} & {Q-Agg} \\
    \midrule
    3-fold & $1.000$ & $2.588$ & $2.236$ & $1.211$ & \cellcolor{gray!12}$0.794$ & {$0.936$} & {$0.894$} & {$0.908$} \\
    Leave-one-out & $1.000$ & $2.588$ & $2.230$ & $1.210$ & \cellcolor{gray!12}$0.802$ & {$0.899$} & {$0.850$} & {$0.881$} \\
    \bottomrule
  \end{tabular}
\end{table}

{For each patient, we average test-set prediction RMSE over the ten splits and then across the 42 patients. As in Section~\ref{subsec:penguins}, relative RMSE divides this mean by that of {\texttt{Target-only}} regression (Table~\ref{tab:parkinsons-regression-main}). {\texttt{Dropout}} lowers mean test RMSE by $20.6\%$ under 3-fold CV and $19.8\%$ under leave-one-out CV, whereas {\texttt{Pooled-all}}, {\texttt{Target-hub}}, and {\texttt{One-buffer}} remain above one (with {\texttt{One-buffer}} still improving substantially on {\texttt{Target-hub}}).} {This gain reflects a key practical benefit of \texttt{Dropout}. By pooling information from good source patients, retaining roughly six sources on average across about $90\%$ of target fits, \texttt{Dropout} strongly stabilizes ill-conditioned targets, reducing Patient~14's RMSE from $40.80$ to about $7.06$ and cutting the cross-patient RMSE standard deviation more than fourfold from $6.08$ to $1.46$  (Appendix~\ref{subsec:parkinsons-domain}).}

{\texttt{Dropout} also achieves the lowest overall relative RMSE, outperforming all three external baselines in Table~\ref{tab:parkinsons-regression-main}: \texttt{ARMUL} ($0.894$ / $0.850$), \texttt{Q-Agg} ($0.908$ / $0.881$), and \texttt{Screening} ($0.936$ / $0.899$), while providing the strongest tail-risk protection on Patient~14.} Patient-level errors and source-retention results appear in Appendix~\ref{subsec:parkinsons-domain}.

\section{Conclusions and Discussions}\label{sec:discussion}

{Selective latent graph fusion combines target protection with informative
  pooling by controlling how sources are connected and selected. The latent buffer
  routes source information through a single target edge, which bounds displacement
  from the fit based on target data alone. Paid dropout couples this protection
  with source selection: sources that fit well together can share a buffer inside
  a region determined by target data and avoid {dropout costs}. Under the stated
  alignment and separation conditions, every global minimizer recovers the
informative sources and returns their pooled fit with the target.}
Source agreement is especially useful when a small target sample gives a
misleading distance ordering. In our constructed comparison, the informative
sources form a larger group and provide much more precise estimates than the
target. Their agreement enables dropout to attain the informative pooling rate
even when harmful sources appear closer to the observed target. The specified
target-centered distance screens followed by pooling remain limited by target
noise in this regime.

A natural next step is to let the strength of borrowing vary across sources.
Fusion strengths or {dropout costs} could be chosen from each source's
distance to the target or a pooled center, so that source retention adapts to
these distances. {Beyond linear regression with fixed dimension $p$ and well-conditioned or ridge-regularized Gram matrices, extending global-minimizer recovery to high-dimensional sparse models, generalized linear models, and non-quadratic losses is an appealing direction. {Developing tuning-free procedures for $(\lambda,\tau)$ with theoretical guarantees that retain both target protection and good-source pooling is another important open problem.}}

\paragraph{Data and code availability.}
Both real-data applications use publicly available datasets: the Palmer Penguins dataset \citep{horst2020palmerpenguins} is available through the \texttt{palmerpenguins} {R package}, and the Parkinson's Telemonitoring dataset \citep{tsanas2009accurate} is available from the UCI Machine Learning Repository. Reproducible {Python} code for all simulations, real-data experiments, and global-optimality checks will be provided in the online supplementary material and a public repository upon publication.

\begingroup
\color{black}
\hypersetup{urlcolor=black,citecolor=black,linkcolor=black}
\bibliographystyle{apalike}
\bibliography{ref}
\endgroup

\newpage
\beginsupplement

\paragraph{Overview.}
The appendix has six sections. Section~\ref{app:prelim} proves the oracle benchmark and establishes concentration and scalar profiling. Section~\ref{app:protection-pooling} proves target-hub displacement, one-buffer protection and pooling, and the pooling-to-protection transition. Section~\ref{sec:edge_appendix} proves scalar dropout recovery and the screening comparison. Section~\ref{sec:appendix_regression} gives the regression proofs and the convexity lemma they use. Section~\ref{sec:computational-results} collects the exact scalar solver, dual regression profiles, and conic formulation. Finally, Section~\ref{sec:empirical_appendix} gives additional numerical results and real-data details supporting Section~\ref{sec:experiments}.

\paragraph{Guide to proofs of the main results.}
\begin{enumerate}[label=(\roman*),leftmargin=*,itemsep=5pt,topsep=3pt]
  \item \textbf{The Target-Specific Transfer Model (Section~\ref{sec:setup}).}
    Section~\ref{app:prelim} proves Proposition~\ref{prop:main-oracle-pooling}. Subsections~\ref{app:concentration} and~\ref{app:scalar-profile} establish concentration in \eqref{eq:mean-concentration-event} and the Huber profiling identities after \eqref{eq:main-Huber-envelope}, respectively. Subsection~\ref{app:hub} proves Lemma~\ref{lem:hub-bad-source-displacement} and Theorem~\ref{thm:main-star-bound}.
  \item \textbf{Protected Pooling and Paid Source Selection (Section~\ref{sec:topology}).}
    Subsubsections~\ref{app:clip}--\ref{app:response} prove Theorem~\ref{thm:main-buffer-bound}. Corollaries~\ref{cor:buffer-pooled} and~\ref{cor:buffer-explicit} follow in Subsubsections~\ref{app:response} and~\ref{app:explicit}, respectively. Subsection~\ref{app:transition} proves Proposition~\ref{prop:balance-overload}.

    {Theorem~\ref{thm:main-edge-oracle}, Corollary~\ref{cor:dropout_target_region}, and Proposition~\ref{prop:screening-separation} are proved in Subsections~\ref{sec:dropout_unified_proof}, \ref{sec:dropout_corollary_proof}, and~\ref{sec:screening-separation-proof}, respectively. Subsubsection~\ref{sec:dropout-deterministic-support} derives the profiled objective \eqref{eq:main-edge-profiled} and the deletion and refitting comparisons. Subsubsection~\ref{sec:dropout_radius_construction} proves Lemma~\ref{lem:dropout_buffer_localization} using the informative fitting budget; Subsubsection~\ref{sec:dropout-noise-bounds} supplies the noise bounds for the screening comparison.}
  \item \textbf{Graph Fusion for Regression Transfer (Section~\ref{sec:regression_extension_main}).}
    {Subsection~\ref{app:regression-general} proves Theorem~\ref{thm:regression_buffer} and Corollary~\ref{cor:regression_explicit}. Corollary~\ref{cor:regression_pooled} and Theorem~\ref{thm:regression_edge_oracle} are proved in Subsections~\ref{app:regression-pooled} and~\ref{app:regression-dropout-proof}, respectively. The latter also derives the profiled objective \eqref{eq:reg_target_constrained_dropout}, proves the localization bound \eqref{eq:regression_dropout_localization}, and verifies explicit sufficient recovery conditions. Subsubsections~\ref{app:regression-score-bounds} and~\ref{app:preliminary-lemmas} give the supporting projection, score, and convexity bounds.}
  \item \textbf{Computational Results (Section~\ref{sec:computational-results}).}
    {Subsection~\ref{sec:scalar-sweep-sketch} proves Proposition~\ref{prop:main-sweep} on the $O(m\log m)$ scalar solver by sorting breakpoints and scanning the quadratic pieces. Subsection~\ref{subsec:regression_computation_appendix} uses convex duality to establish the regression profile representation in Proposition~\ref{prop:dual_trust_region_lr} and explicit variable bounds to prove the exact conic formulation in Proposition~\ref{prop:exact_misocp_lr}.}
\end{enumerate}

\supplementtableofcontents

\vspace{10pt}

\section{Preliminaries and Oracle Pooling}\label{sec:app-lower-bound}\label{app:prelim}

{We prove Proposition~\ref{prop:main-oracle-pooling} using a bias--variance decomposition and a sub-Gaussian tail bound.} The proposition shows that if we {know} which source is close, pooling can be beneficial.

\begin{proof}[Proof of Proposition~\ref{prop:main-oracle-pooling}]
  Decompose
  \[
    \widehat\theta_0^{\rm oracle}-\theta_0^*
    =
    \theta_{\cS}^*-\theta_0^*
    +\frac{1}{N_{\cS}}\sum_{t\in\cS}n_t(\bar x_t-\theta_t^*).
  \]
  The first term is the deterministic pooled-center bias. The second term is centered and sub-Gaussian with variance
  proxy
  \[
    \sum_{t\in\cS}\Big(\frac{n_t}{N_{\cS}}\Big)^2\frac{1}{n_t}
    =
    \frac{1}{N_{\cS}}.
  \]
  A standard sub-Gaussian tail bound gives, with probability at least $1-\delta$,
  \[
    \left|
    \frac{1}{N_{\cS}}\sum_{t\in\cS}n_t(\bar x_t-\theta_t^*)
    \right|
    \le
    \sqrt{\frac{2\log(2/\delta)}{N_{\cS}}}.
  \]
  The triangle inequality completes the proof.
\end{proof}

\subsection{Uniform Concentration for the Mean Model}\label{sec:mean-concentration}\label{app:concentration}

{We verify the probability guarantee for the sampling-error event \(\mathcal E(\xi)\) in \eqref{eq:mean-concentration-event}, defined for the fixed population good-source set \(\cG\). Under Assumption~\ref{ass:canonical_concentration},}
\begin{equation}\label{eq:mean-concentration-probability}
  \PP\{\mathcal E(\xi)\}\ge1-\delta.
\end{equation}

\begin{proof}[Proof of \eqref{eq:mean-concentration-probability}]
  {Each centered, standardized task mean is sub-Gaussian with variance proxy {\color{black}$1$}. The same holds for {\color{black}$\sqrt{N_{\cS}}(\bar x_{\cS}-\theta_{\cS}^*)$}, by independence and the pooled-mean weights. A union bound over these {\color{black}$m+2$} variables gives}
  \[
    \PP\{\mathcal E(\xi)^c\}\le2(m+2)e^{-\xi^2/2}=\delta,
  \]
  {which proves the claim.}
  {On \(\mathcal E(\xi)\), alignment also gives}
  \begin{equation}\label{eq:scalar_shared_center_deviation}
    \sqrt{n_t}|\bar x_t-\bar x_{\cS}|\le
    \xi+\delta_{\rm in}+\xi\sqrt{n_t/N_{\cS}}\le\Delta,\qquad t\in\cS.
  \end{equation}
\end{proof}

\subsection{Huber Profiling for Target-Hub Fusion}\label{app:scalar-profile}
{For \(\lambda>0\), let \(\Phi_t\) and \(h_t\) be defined by \eqref{eq:main-Huber-envelope}. Lemma~\ref{lem:main-star-profile} records the standard profiling identity that gives the one-dimensional target objective and the source profiles \citep[Lemma~2.1]{duan2023adaptive}.}

\begin{lemma}[Huber profiling for the target-hub estimator]\label{lem:main-star-profile}
  {The target-hub target estimate is the unique minimizer}
  \begin{equation}\label{eq:main-star-profiled}
    \thub=\argmin_{\theta_0\in\mathbb R}H(\theta_0),\qquad
    H(\theta_0):=\frac{n_0}{2}(\bar x_0-\theta_0)^2+\sum_{t=1}^m\Phi_t(\theta_0).
  \end{equation}
  {Each profiled source cost is the Huber envelope}
  \[
    \Phi_t(\theta_0)=
    \begin{cases}
      \frac{n_t}{2}(\bar x_t-\theta_0)^2,&|\bar x_t-\theta_0|\le h_t,\\[1mm]
      \lambda\sqrt{n_t}|\bar x_t-\theta_0|-\lambda^2/2,&|\bar x_t-\theta_0|>h_t,
    \end{cases}
  \]
  which is convex and differentiable, with derivative bounded in absolute value by \(\lambda\sqrt{n_t}\).
\end{lemma}

\begin{proof}[Proof of Lemma~\ref{lem:main-star-profile}]
  {For fixed \(\theta_0\), the source objective is strictly convex in \(\theta_t\). Its first-order condition is}
  \[
    0\in n_t(\theta_t-\bar x_t)+\lambda\sqrt{n_t}\,\partial|\theta_t-\theta_0|.
  \]
  {On the two sides of \(\theta_0\), this gives \(\theta_t=\bar x_t-h_t\) and \(\theta_t=\bar x_t+h_t\), respectively. At \(\theta_t=\theta_0\), it holds precisely when \(|\bar x_t-\theta_0|\le h_t\). Therefore the minimizing coordinate is}
  \begin{equation}\label{eq:shared_scalar_profile_update}
    \theta_t(\theta_0)=\Pi_{[\bar x_t-h_t,\bar x_t+h_t]}(\theta_0).
  \end{equation}
  {Substitution gives the Huber envelope and its derivative}
  \begin{equation}\label{eq:Phi_derivative_clip}
    \Phi_t'(\theta_0)=\operatorname{clip}_{[-\lambda\sqrt{n_t},\lambda\sqrt{n_t}]}\{n_t(\theta_0-\bar x_t)\}.
  \end{equation}
  {The derivative is continuous, nondecreasing, and bounded in absolute value by \(\lambda\sqrt{n_t}\). The source coordinates separate at fixed \(\theta_0\); summing their minimized costs and retaining the target quadratic gives \eqref{eq:main-star-profiled}. That target quadratic makes \(H\) \(n_0\)-strongly convex, hence its minimizer is unique. The same coordinate calculation applies at fixed buffer \(z\), including task \(t=0\).}
\end{proof}

\section{Target Protection and Pooling}\label{app:protection-pooling}
\subsection{\texorpdfstring{Proofs of Theorem~\ref*{thm:main-star-bound} and Lemma~\ref*{lem:hub-bad-source-displacement}}{Proofs of Theorem~\ref*{thm:main-star-bound} and Lemma~\ref*{lem:hub-bad-source-displacement}}}\label{app:hub}\label{sec:app-star-fusion}
\begin{proof}[Proof of Theorem~\ref{thm:main-star-bound}]
  On \(\mathcal E(\xi)\), Lemma~\ref{lem:hub-bad-source-displacement} gives \eqref{eq:hub-center-response-bound}. The triangle inequality yields
  \[
    |\thub-\theta_0^*|
    \le |\thub-\bar x_{\cS}|+|\bar x_{\cS}-\theta_{\cS}^*|+|\theta_{\cS}^*-\theta_0^*|
    \le r_\Delta+\frac{\xi}{\sqrt{N_{\cS}}}+|\theta_{\cS}^*-\theta_0^*|,
  \]
  which proves \eqref{eq:hub-response-bound}. The event has probability at least \(1-\delta\) by \eqref{eq:mean-concentration-probability}. Finally, \(L_\Delta(r)\ge n_0r\) gives \(r_\Delta\le\lambda S_{\rm out}/n_0\), yielding \eqref{eq:main_star_bound_display}.
\end{proof}

\begin{proof}[Proof of Lemma~\ref{lem:hub-bad-source-displacement}]
  {Work on \(\mathcal E(\xi)\). Split \(H=Q+R\), where}
  \[
    Q(\theta_0)=\frac{n_0}{2}(\theta_0-\bar x_0)^2+\sum_{t\in\cG}\Phi_t(\theta_0),\qquad
    R(\theta_0)=\sum_{t\in\cB}\Phi_t(\theta_0).
  \]
  {By \eqref{eq:scalar_shared_center_deviation} and \(\lambda\ge\Delta\), every informative-source score equals its unsaturated linear value at \(\bar x_{\cS}\), so}
  \[
    Q'(\bar x_{\cS})=\sum_{t\in\cS}n_t(\bar x_{\cS}-\bar x_t)=0,\qquad |R'(\theta_0)|\le\lambda S_{\rm out}.
  \]
  {The target quadratic makes \(Q\) strictly convex, so its unique minimizer is \(\bar x_{\cS}\). This is the fitted target when bad sources are omitted.}
  {For each informative source, \eqref{eq:scalar_shared_center_deviation} leaves at least \((\lambda-\Delta)\sqrt{n_t}\) of unused score range in either direction at \(\bar x_{\cS}\). The clipped derivative in \eqref{eq:Phi_derivative_clip} therefore gives, for \(r\ge0\),}
  \begin{align*}
    \Phi_t'(\bar x_{\cS}+r)-\Phi_t'(\bar x_{\cS})&\ge\min\{n_tr,(\lambda-\Delta)\sqrt{n_t}\},\\
    \Phi_t'(\bar x_{\cS})-\Phi_t'(\bar x_{\cS}-r)&\ge\min\{n_tr,(\lambda-\Delta)\sqrt{n_t}\}.
  \end{align*}
  {Combining these source increments with the target increment \(n_0r\), define}
  \begin{equation}\label{eq:pooled-response}
    L_\Delta(r):=n_0r+\sum_{t\in\cG}\min\{n_tr,(\lambda-\Delta)\sqrt{n_t}\},\qquad r\ge0.
  \end{equation}
  {Since \(L_\Delta\) is continuous, strictly increasing, and unbounded, with \(L_\Delta(0)=0\), the solution \(r_\Delta\) in \eqref{eq:response-radius} exists and is unique. Summing the informative-score increments and using the harmful-score bound gives}
  \[
    H'(\bar x_{\cS}+r_\Delta)\ge L_\Delta(r_\Delta)-\lambda S_{\rm out}=0,\qquad
    H'(\bar x_{\cS}-r_\Delta)\le0.
  \]
  {The unique target-hub minimizer lies between these two points, proving \eqref{eq:hub-center-response-bound}. This argument includes \(\lambda=\Delta\), when the guaranteed source increments vanish, and \(S_{\rm out}=0\), when \(r_\Delta=0\).}
\end{proof}

\subsection{\texorpdfstring{Proofs of Theorem~\ref*{thm:main-buffer-bound} and Corollaries~\ref*{cor:buffer-pooled}--\ref*{cor:buffer-explicit}}{Proofs of Theorem~\ref*{thm:main-buffer-bound} and Corollaries~\ref*{cor:buffer-pooled}--\ref*{cor:buffer-explicit}}}\label{sec:star_modification}
\subsubsection{The exact clipping relation}\label{app:clip}
\begin{proof}[Proof of Theorem~\ref{thm:main-buffer-bound}(i)]
  {At fixed \(z\), scalar profiling gives the unique target coordinate \(\theta_0(z)=\Pi_{I_0}(z)\). The profiled buffer objective is \(B(z)=\sum_{t=0}^m\Phi_t(z)\). It is convex, differentiable, and coercive because \(\lambda>0\). On \(I_0\), its target term has derivative \(n_0(z-\bar x_0)\), so \(B'=H'\) there.}

  {Let \(z_b\) be any minimizing buffer. If \(z_b\in I_0\), then \(H'(z_b)=B'(z_b)=0\), so \(z_b=\thub\). If \(z_b\) is above the upper endpoint \(u\) of \(I_0\), monotonicity gives \(H'(u)=B'(u)\le B'(z_b)=0\), hence \(\thub\ge u\). Both \(z_b\) and \(\thub\) project to \(u\). The lower-endpoint argument is identical with inequalities reversed. This proves the clipping identity for every minimizing buffer, and uniqueness of \(\thub\) gives uniqueness of the fitted target.}

  {Membership in \(I_0\) gives the displacement bound and, on target concentration, the target-error bound \((\lambda+\xi)/\sqrt{n_0}\). If \(\lambda\ge\xi\), the interval contains \(\theta_0^*\), so projection cannot increase its distance to the true target. If \(\thub\notin I_0\), projection moves it strictly toward every point in \(I_0\), proving the strict-improvement interpretation in the main text.}

  {The identity also yields a useful target-specific representation:}
  \begin{equation}\label{eq:target-constrained-representation}
    \tbuf=\argmin_{\theta_0\in I_0}H(\theta_0).
  \end{equation}
  {Indeed, a convex function on the real line is minimized over an interval by projecting its unconstrained minimizer. This representation constrains the fitted target coordinate; the actual buffer in \eqref{eq:main-buffer} remains unconstrained.}
\end{proof}

\subsubsection{Target error bounds with protection}\label{app:response}
\begin{proof}[Proof of Theorem~\ref{thm:main-buffer-bound}(ii)]
  {Work on \(\mathcal E(\xi)\). Lemma~\ref{lem:hub-bad-source-displacement} gives \(|\thub-\bar x_{\cS}|\le r_\Delta\). Also, \eqref{eq:scalar_shared_center_deviation} for \(t=0\) and \(\lambda\ge\Delta\) imply \(\bar x_{\cS}\in I_0\). Projection onto \(I_0\) cannot increase distance to this pooled mean, so part (i) gives}
  \[
    |\tbuf-\bar x_{\cS}|=|\Pi_{I_0}(\thub)-\bar x_{\cS}|\le|\thub-\bar x_{\cS}|\le r_\Delta.
  \]
  {Pooled concentration and the triangle inequality give the first branch in \eqref{eq:buffer-response-bound}. The target concentration event and part (i) give its target-only branch. Both hold on \(\mathcal E(\xi)\), whose probability is at least \(1-\delta\).}
\end{proof}

\begin{proof}[Proof of Corollary~\ref{cor:buffer-pooled}]
  {Under \eqref{eq:main_buffer_eta_lambda_condition}, put \(r=\lambda S_{\rm out}/N_{\cS}\). For every informative source,}
  \[
    \sqrt{n_t}r\le\lambda\eta\le\lambda-\Delta.
  \]
  {Each source minimum in \eqref{eq:pooled-response} therefore selects \(n_tr\), so \(L_\Delta(r)=N_{\cS}r=\lambda S_{\rm out}\). Uniqueness gives \(r_\Delta=r\). Substituting this identity in \eqref{eq:buffer-response-bound} proves the stated bound. The same substitution gives the pooled branch for the target-hub estimator as well.}
\end{proof}

\subsubsection{The explicit alternative}\label{app:explicit}
\begin{proof}[Proof of Corollary~\ref{cor:buffer-explicit}]
  {Work on \(\mathcal E(\xi)\), and set \(r=|\tbuf-\bar x_{\cS}|\). Since \(\tbuf\in I_0\),}
  \[
    r\le q:=\frac{\lambda+\Delta}{\sqrt{n_0}}.
  \]
  {By \eqref{eq:target-constrained-representation}, the constrained optimality condition gives \(L_\Delta(r)\le\lambda S_{\rm out}\). To check the sign, if \(\tbuf>\bar x_{\cS}\), then the fitted target is interior or the upper endpoint of \(I_0\), giving \(H'(\tbuf)\le0\). Since \(R'\ge-\lambda S_{\rm out}\), this implies \(Q'(\tbuf)\le\lambda S_{\rm out}\). The response increment gives the claim; the negative direction is the same. If \(r=0\), the claim is immediate.}

  {For \(0\le r\le q\), each source term satisfies}
  \[
    \min\{n_tr,(\lambda-\Delta)\sqrt{n_t}\}
    \ge r\min\{n_t,(\lambda-\Delta)\sqrt{n_t}/q\}.
  \]
  {Therefore \(N_{\rm eff}r\le L_\Delta(r)\le\lambda S_{\rm out}\). This bounds the informative score increment divided by the displacement, rather than its pointwise derivative. The triangle inequality and target safeguard give \eqref{eq:buffer-effective-bound}. If \(\lambda\ge3\Delta\), then \(\alpha\ge1/2\); if also \(n_t\le n_0\), each source contribution to \(N_{\rm eff}\) is at least \(n_t/2\), hence \(N_{\rm eff}\ge N_{\cS}/2\).}
\end{proof}

\subsection{\texorpdfstring{Proof of Proposition~\ref*{prop:balance-overload}}{Proof of Proposition~\ref*{prop:balance-overload}}}\label{app:transition}
We first calculate the noiseless target estimates in Proposition~\ref{prop:balance-overload}. We then bound how sampling noise changes these estimates in Corollary~\ref{cor:transition-noisy}.

\subsubsection{The exact noiseless estimates}
\begin{proof}[{Proof of Proposition~\ref{prop:balance-overload}}]
  {For brevity in this proof only, write \(a=\lambda/\sqrt n\). The normalized target-hub score is}
  \[
    H'(\theta_0)/n=\theta_0+g\operatorname{clip}_{[-a,a]}(\theta_0)
    +b\operatorname{clip}_{[-a,a]}(\theta_0-\mu).
  \]
  {If \(b\le g+1\), the candidate zero is \(ab/(g+1)\le a\). The separation condition gives \(\mu-ab/(g+1)>a\), so bad-source scores are negatively saturated and the displayed score vanishes. If \(b>g+1\), the candidate is \(a(b-g)>a\). Again separation gives \(\mu-a(b-g)>a\), and the score vanishes with informative-source scores positively saturated. Strict convexity identifies both target-hub branches. The clipping identity gives the one-buffer target formula.}

  {The latent buffer can behave differently. Its normalized score is}
  \[
    B'(z)/n=(g+1)\operatorname{clip}_{[-a,a]}(z)+b\operatorname{clip}_{[-a,a]}(z-\mu).
  \]
  {Its minimizing buffers are \(\{ab/(g+1)\}\) for \(b<g+1\), the interval \([a,\mu-a]\) for \(b=g+1\), and \(\{\mu-a(g+1)/b\}\) for \(b>g+1\). These follow by setting the score to zero on its linear pieces. All informative fitted task coordinates still equal \(\Pi_{[-a,a]}(z)=\tbuf\). In particular, uniqueness of the fitted target does not require uniqueness of the buffer.}
\end{proof}

\subsubsection{Stability under sampling noise}
{The next result extends both formulas in Proposition~\ref{prop:balance-overload} to noisy task means. Changing every task mean by at most \(\varepsilon\) changes either target estimate by at most \(\varepsilon\). This stability property holds for every fixed \(\lambda>0\), without the tuning condition in Theorem~\ref{thm:main-buffer-bound}(ii).}

\begin{corollary}[{Target estimates under sampling noise}]\label{cor:transition-noisy}
  {Under the population configuration and separation condition of Proposition~\ref{prop:balance-overload}, suppose \(\max_{0\le t\le m}|\bar x_t-\theta_t^*|\le\varepsilon\). Then}
  \begin{align}
    \left|\thub-\frac{\lambda}{\sqrt n}
    \begin{cases}
      b/(g+1),&b\le g+1,\\
      b-g,&b>g+1
    \end{cases}
    \right|&\le\varepsilon,\label{eq:noisy-hub-transition}\\
    \left|\tbuf-\frac{\lambda}{\sqrt n}\min\left\{\frac b{g+1},1\right\}\right|&\le\varepsilon.\label{eq:noisy-buffer-transition}
  \end{align}
  {Under Assumption~\ref{ass:canonical_concentration}, both inequalities hold simultaneously with \(\varepsilon=\xi/\sqrt n\) and probability at least \(1-\delta\). On this event, if \(b>g+1\), then}
  \begin{equation}\label{eq:noisy-strict-improvement}
    |\thub|-|\tbuf|\ge\frac{\lambda(b-g-1)-2\xi}{\sqrt n}.
  \end{equation}
  {Thus the one-buffer estimator has strictly smaller target error whenever \(\lambda(b-g-1)>2\xi\).}
\end{corollary}

\begin{proof}[Proof of Corollary~\ref*{cor:transition-noisy}]
  {For an arbitrary task-mean vector \(a=(a_0,\ldots,a_m)\), let \(u(a)\) and \(v(a)\) denote the fitted target-hub and one-buffer target coordinates at the same fixed \(\lambda\). The target-hub score is}
  \[
    F_a(x)=n_0(x-a_0)+\sum_{t=1}^m\operatorname{clip}_{[-\lambda\sqrt{n_t},\lambda\sqrt{n_t}]}\{n_t(x-a_t)\}.
  \]
  {If \(a\le a'\) coordinatewise, then \(F_a(x)\ge F_{a'}(x)\), so their unique roots obey \(u(a)\le u(a')\). Also \(u(a+c\mathbf1)=u(a)+c\). By clipping,}
  \[
    v(a)=\min\left\{a_0+\frac{\lambda}{\sqrt{n_0}},\max\left\{a_0-\frac{\lambda}{\sqrt{n_0}},u(a)\right\}\right\}.
  \]
  {This is coordinatewise monotone and translation equivariant as well. Consequently,}
  \begin{equation}\label{eq:target-stability}
    \|a-a^*\|_\infty\le\varepsilon\quad\Longrightarrow\quad
    |u(a)-u(a^*)|\le\varepsilon,\qquad |v(a)-v(a^*)|\le\varepsilon.
  \end{equation}
  {Indeed, bound \(a\) between \(a^*-\varepsilon\mathbf1\) and \(a^*+\varepsilon\mathbf1\), and apply monotonicity and translation. Use the population mean vector as \(a^*\) and the observed mean vector as \(a\). The noiseless formulas identify \(u(a^*)\) and \(v(a^*)\). On \(\mathcal E(\xi)\), equal sample sizes give \(\|a-a^*\|_\infty\le\xi/\sqrt n\), proving the noisy conclusion.}

  {For \(b>g+1\), the triangle inequality applied to \eqref{eq:noisy-hub-transition} and \eqref{eq:noisy-buffer-transition} gives \eqref{eq:noisy-strict-improvement}, proving the strict-improvement condition.}
\end{proof}

\section{Dropout and Source Agreement}\label{sec:edge_appendix}

{The recovery proof uses informative-source agreement to localize the buffer, then compares retention and dropout costs to identify the informative pool. We first prove Theorem~\ref{thm:main-edge-oracle}, Corollary~\ref{cor:dropout_target_region}, and Proposition~\ref{prop:screening-separation}. Subsection~\ref{sec:dropout_support} collects the supporting arguments.}

\paragraph{Notation for the proofs.}
{Write \(A=\xi+\delta_{\rm in}\), \(R_0=(A+\lambda)/\sqrt{n_0}\), and \((u)_+=\max\{u,0\}\). We use the standardized scalar profile}
\begin{equation}\label{eq:dropout_standard_profile}
  h_\lambda(u)=
  \begin{cases}
    u^2/2,&|u|\le\lambda,\\
    \lambda|u|-\lambda^2/2,&|u|>\lambda.
  \end{cases}
  \qquad \Phi_t(z)=h_\lambda\!\left(\sqrt{n_t}(z-\bar x_t)\right).
\end{equation}
{and the agreement curve and radius}
\begin{equation}\label{eq:dropout_agreement_curve}
  \begin{aligned}
    C_{\cG}(r)&=\frac12(\sqrt{n_0}r-A)_+^2+
    \sum_{t\in\cG}\min\{h_\lambda((\sqrt{n_t}r-A)_+),\tau\},\\
    R_{\cG}&=\max\{r\in[0,R_0]:C_{\cG}(r)\le V+b\tau\}.
  \end{aligned}
\end{equation}
{The radius uses the cost \(V+b\tau\) of retaining the informative pool and dropping all bad sources. Subsubsection~\ref{sec:dropout_radius_construction} derives the localization bounds used below.}

\subsection{\texorpdfstring{Proof of Theorem~\ref*{thm:main-edge-oracle}}{Proof of Theorem~\ref*{thm:main-edge-oracle}}}\label{sec:dropout_unified_proof}
\begin{proof}[{\color{black}Proof of Theorem~\ref{thm:main-edge-oracle}}]
  Work on \(\mathcal E(\xi)\). Write \(a_t=\bar x_t\), \(a=\bar x_{\cS}\), and \(\vartheta=\theta_{\cS}^*\). For \(t\in\cS\),
  \[
    \sqrt{n_t}|a-a_t|
    \le\delta_{\rm in}+\xi+\xi\sqrt{n_t/N_{\cS}}
    \le\delta_{\rm in}+2\xi\le\lambda.
  \]
  Thus the oracle satisfies the core condition in Lemma~\ref{lem:dropout_agreement_recovery}. Alignment and task concentration give \(\sqrt{n_t}|a_t-\vartheta|\le A\) for informative tasks and the required \(\xi\) sampling bound for bad sources. Equation~\eqref{eq:dropout_count_radius} shows that Assumption~\ref{ass:dropout_separability} implies the finer separation condition in Lemma~\ref{lem:dropout_agreement_recovery}. That lemma therefore gives unique recovery from the stated deletion and separation conditions. The informative fitting value is given by \eqref{eq:dropout_quadratic_value}. Pooled concentration yields
  \[
    |a-\theta_0^*|\le\xi/\sqrt{N_{\cS}}+|\theta_{\cS}^*-\theta_0^*|.
  \]
  For every feasible \(z\in I_0\), target concentration gives
  \(|z-\theta_0^*|\le(\lambda+\xi)/\sqrt{n_0}\).
  These are the two bounds in \eqref{eq:main_edge_min_form}. Assumption~\ref{ass:canonical_concentration} and the union bound in \eqref{eq:mean-concentration-event} give \(\PP\{\mathcal E(\xi)\}\ge1-\delta\). No further probability loss is used in this theorem.
\end{proof}

\subsection{\texorpdfstring{Proof of Corollary~\ref*{cor:dropout_target_region}}{Proof of Corollary~\ref*{cor:dropout_target_region}}}\label{sec:dropout_corollary_proof}
The proof verifies the deletion and separation conditions of Theorem~\ref{thm:main-edge-oracle} at the stated \(\lambda,\tau\).
\begin{proof}[{\color{black}Proof of Corollary~\ref{cor:dropout_target_region}}]
  Work on \(\mathcal E(\xi)\). Write \(A=\xi+\delta_{\rm in}\), \(a_t=\bar x_t\), and \(a=\bar x_{\cS}\). The overlap bound \eqref{eq:scalar_inlier_overlap} implies \(\lambda\ge2A\ge2\xi+\delta_{\rm in}\) and, for informative \(s,t\),
  \[
    \sqrt{n_s}|a_s-a_t|\le A(1+\sqrt{n_s/n_t})\le\lambda.
  \]
  Hence the informative hull \(I=[\min_{t\in\cS}a_t,\max_{t\in\cS}a_t]\) lies in \(I_0\), and all informative profiles are quadratic and at most \(\lambda^2/2\) on \(I\). The capped informative objective equals the full quadratic there. Projecting a point outside \(I\) onto \(I\) strictly decreases the target cost and does not increase any capped source cost. Its unique minimizer on \(I_0\) is therefore \(a\).

  Each task's own positive pooled weight gives
  \[
    \sqrt{n_s}|a-a_s|\le(1-n_s/N_{\cS})\lambda<\lambda,
  \]
  so every good cost at \(a\) is strictly below \(\tau\). If a nonempty deleted set \(D\) had \(V_{\cS\setminus D}^{I_0}+|D|\tau\le V\), its retained minimizer would also minimize the capped informative objective, hence equal \(a\). At that point its value plus dropout costs is
  \[
    V+\sum_{t\in D}\{\tau-\Phi_t(a)\}>V,
  \]
  a contradiction. Thus \(\tau>\Delta_{I_0}\), including at the boundary \(\tau=\lambda^2/2\).

  For the dropout costs in the corollary, \eqref{eq:dropout_cap_radius} gives \(c_{\lambda,\tau}=(\tau+\lambda^2/2)/\lambda\). The minimum in \eqref{eq:dropout_agreement_separation} is at most \((A+\lambda)/\sqrt{n_0}\), so \eqref{eq:scalar_target_constrained_separation} implies Assumption~\ref{ass:dropout_separability}. All conditions of Theorem~\ref{thm:main-edge-oracle} now hold on \(\mathcal E(\xi)\), which has probability at least \(1-\delta\). Applying the theorem proves the corollary.
\end{proof}

\subsection{\texorpdfstring{Proof of Proposition~\ref*{prop:screening-separation} and Related Results}{Proof of Proposition~\ref*{prop:screening-separation} and Related Results}}\label{sec:screening-separation-proof}\label{sec:screening-oracle-proof}

{We first prove Proposition~\ref{prop:screening-separation}, then give an additional screening guarantee under stronger separation. The proposition's recovery step uses task concentration and a bound on the full informative fitting cost to verify {the conditions of Lemma~\ref{lem:dropout_agreement_recovery}}.}
\begin{proof}[{\color{black}Proof of Proposition~\ref{prop:screening-separation}}]
  Write \(\vartheta=0\), \(y=\bar x_0\), {\(\mu=1/\sqrt{n_0}\)}, \(n_{\cG,\min}=\min_{t\in\cG}n_t\), and
  \[
    N_G=\sum_{t\in\cG}n_t,\qquad N_B=\sum_{t\in\cB}n_t,\qquad
    \pi_{\cB}=\frac{N_B}{N_G+N_B}\ge\pi_*:=\frac{b}{\kappa g+b}>0.
  \]
  The sample-size assumptions imply \(R\asymp n/n_0\), \(\xi^2=O(\log R)\), and \(\tau=O(\log R)\).

  \emph{Source recovery.}
  Let \(\mathcal E_{\rm task}\) require all \(m+1\) task scores to be at most \(\xi\). Its failure probability is at most \((m+1)\delta/(m+2)\). Intersect it with the event of Lemma~\ref{lem:dropout_noise_budget}, whose additional failure probability is at most \(\delta/\{2(m+2)\}\). The intersection has probability at least \(1-\delta=1-R^{-4}\). The full informative quadratic fitting value \(V_Q=\min_z\tfrac12\sum_{t\in\cS}n_t(z-\bar x_t)^2\) obeys
  \begin{equation}\label{eq:screening_mechanism_budget}
    V_Q\le U:=\frac12\left\{\sqrt{2(g+\xi^2)}+\sqrt{g+1}\,\delta_{\rm in}\right\}^{\!2}.
  \end{equation}
  The source count and alignment radius are fixed, so \(U/\tau\to1/2\). Eventually \(V_Q\le U<\tau=\lambda^2/2\). Each informative squared residual at the pooled mean is at most \(2V_Q<\lambda^2\). Thus the pooled mean is in the target interval and in every informative quadratic core. Lemma~\ref{lem:dropout_full_retention} gives \(V=V_Q\), and nonnegative retained costs give \(\Delta_{I_0}\le V<\tau\).

  {Since \(V<\tau\) and \(g>b\), we have \(k=b+1\le g\) and \(n_{(k)}\ge n_{\cG,\min}\). Applying \eqref{eq:dropout_count_radius} with \(c_{\lambda,\tau}=\lambda\), the separation allowance \(R_{\cG}+(\xi+c_{\lambda,\tau})/\sqrt{n_t}\) in Lemma~\ref{lem:dropout_agreement_recovery} is at most}
  \[
    \frac{A+\lambda}{\sqrt{n_{\cG,\min}}}+\frac{\xi+\lambda}{\sqrt{n_t}}
    =O(\sqrt{\log R/n})=o(n_0^{-1/2}).
  \]
  {The gap \(\mu=1/\sqrt{n_0}\) therefore satisfies both Assumption~\ref{ass:dropout_separability} and the finer separation condition in Lemma~\ref{lem:dropout_agreement_recovery}. That lemma gives exact recovery using the taskwise concentration and fitting-budget events specified above.} On \(\mathcal E_{\rm task}\),
  \[
    \sqrt{n_0}|\bar x_t-y|\le1+\xi+\xi\sqrt{n_0/n_t}<\lambda,
    \qquad t\in\cB,
  \]
  eventually. Omitting the source-error term gives the same membership statement for the bad population means.

  \emph{Dropout risk.}
  {Let \(\mathcal A\) be the recovery event above, with \(\PP(\mathcal A^c)\le R^{-4}\). On \(\mathcal A\), the target equals \(\bar x_{\cS}\), whose second moment is exactly \(1/N_{\cS}\). For every data realization, target feasibility gives}
  \[
    |\widehat\theta_0^{\rm dropout}|\le(|Z_0|+\lambda)/\sqrt{n_0},\qquad
    Z_0=\sqrt{n_0}\bar x_0.
  \]
  {Sub-Gaussianity gives \(\EE Z_0^4\le16\), so Minkowski's inequality yields \(\{\EE(|Z_0|+\lambda)^4\}^{1/4}\le\lambda+2\). Cauchy--Schwarz on \(\mathcal A^c\) therefore gives}
  \[
    \begin{aligned}
      \EE|\widehat\theta_0^{\rm dropout}|^2
      &\le\frac1{N_{\cS}}+
      \frac{(\lambda+2)^2}{n_0R^2}
      \le\frac{1+(\lambda+2)^2/R}{N_{\cS}},
    \end{aligned}
  \]
  {where the last step uses \(N_{\cS}\le n_0R\). Since \(\lambda^2=O(\log R)\), eventually \((\lambda+2)^2\le R\), proving the bound with the universal constant \(C=2\). The sample size needed for this inequality and for recovery may depend on \(g,b,\kappa,\delta_{\rm in}\), but the leading constant does not.}

  \emph{Screening risk.}
  {Let \(\epsilon=(\xi+\delta_{\rm in})/\sqrt n\), \(d_n=\sqrt{n_0}\epsilon\), and \(K_s=s_{\max}/s_{\min}\). The sum calibration has \(K_s\le1+\sqrt{n_0/n}\to1\). Eventually \(n_t\ge n_0\) and \(n_t>1\), so the logarithmic calibration has \(K_s\le\sqrt{\log(\kappa n)/\log n}\to1\). Set \(\eta_n=2(d_n+K_s-1)\to0\). Let \(\mathcal H\) be the intersection of \(1/2+\eta_n\le Z_0\le4\) with the source-score event. On \(\mathcal H\),}
  \[
    \bar x_t\in[-\epsilon,\epsilon]\ (t\in\cG),\qquad
    \bar x_t\in[\mu-\epsilon,\mu+\epsilon]\ (t\in\cB).
  \]
  {In target-noise units, \(Z_0-|Z_0-1|\ge\min\{2\eta_n,1\}\). Allowing for the calibration scales and source noise reduces this gap by at most \(3(K_s-1)+(K_s+1)d_n\). The definition of \(\eta_n\) therefore gives, for sufficiently large \(n/n_0\),}
  \begin{equation}\label{eq:screening-standardized-order}
    \max_{t\in\cB}\frac{|\bar x_t-y|}{s_t}
    \le\frac{|y-\mu|+\epsilon}{s_{\min}}
    <\frac{y-\epsilon}{s_{\max}}
    \le\min_{t\in\cG}\frac{|\bar x_t-y|}{s_t}.
  \end{equation}
  {Thus every common threshold retaining any good source retains all bad sources. If no good source is retained, the pooled values, in target-noise units, are at least \(\min\{Z_0,1\}-d_n\). If good sources of total sample size \(N_A\) are retained, the retained sources have bad-source fraction \(N_B/(N_B+N_A)\ge\pi_{\cB}\). Pooling these sources with the target gives, in both cases and simultaneously for every \(c\ge0\),}
  \[
    \sqrt{n_0}\,\widehat\theta_0^{\rm screen}(c)
    \ge\pi_{\cB}\min\{Z_0,1\}-d_n\qquad\text{on }\mathcal H.
  \]
  {This pointwise bound also holds for every full-data measurable \(\widehat c\). Lemma~\ref{lem:screening-positive-noise}, and the source-event failure probability at most \(R^{-4}\), imply}
  \[
    \begin{aligned}
      \EE\!\left[\min\{Z_0^2,1\}\mathbf1_{\mathcal H}\right]
      &\ge\frac7{208}-\frac{175\eta_n}{416}-R^{-4},\\
      \inf_{\widehat c}\EE|\widehat\theta_0^{\rm screen}(\widehat c)|^2
      &\ge\frac{\pi_{\cB}^2}{n_0}
      \left\{\frac7{208}-\frac{175\eta_n}{416}-R^{-4}
      -\frac{2d_n}{\pi_{\cB}}\right\}.
    \end{aligned}
  \]
  {Since \(7/208-1/32=1/416\) and \(\pi_{\cB}\ge\pi_*\), the stated lower bound follows whenever \(175\eta_n+416R^{-4}+832d_n/\pi_*\le1\), which eventually holds. The first inequality also gives \(\PP(\mathcal H)\ge1/32\) in this regime.}

\end{proof}

\paragraph{Screening under stronger separation.}
{Under the stronger separation conditions of Corollary~\ref{cor:dropout_target_region}, the sum-calibrated screen also recovers the informative sources. Lemma~\ref{lem:screening_target_region} verifies this guarantee.}
\begin{lemma}[Screening under separation throughout the target interval]\label{lem:screening_target_region}
  Under the conditions of Corollary~\ref{cor:dropout_target_region}, on \(\mathcal E(\xi)\), screening with \(s_t=s_t^{\rm sum}\) and either \(c=\xi+\delta_{\rm in}\) or \(c=\lambda\) recovers \(\cG\) and returns \(\bar x_{\cS}\).
\end{lemma}
\begin{proof}[{\color{black}Proof of Lemma~\ref{lem:screening_target_region}}]
  Write \(A=\xi+\delta_{\rm in}\) and \(a_t=\bar x_t\). Good sources satisfy \(|a_t-a_0|\le A s_t^{\rm sum}\). For a bad source, subtract its sampling error and the target's distance from \(\theta_{\cS}^*\) in \eqref{eq:scalar_target_constrained_separation}. This gives
  \[
    |a_t-a_0|>\lambda/\sqrt{n_0}+
    \frac{\tau+\lambda^2/2}{\lambda\sqrt{n_t}}
    \ge\lambda s_t^{\rm sum}.
  \]
  Equation~\eqref{eq:scalar_inlier_overlap} gives \(A\le\lambda\), so both stated thresholds recover the informative set and its weighted pool.
\end{proof}

\subsection{Supporting Lemmas}\label{sec:dropout_support}\label{sec:dropout_global_repair}
{The first group gives the profiling, deletion, and refitting arguments. The second proves buffer localization and its explicit bounds. The final group supplies the noise bounds used in the screening comparison.}

\subsubsection{Profiling and Deterministic Recovery}\label{sec:dropout-deterministic-support}
{The profiling, deletion-stability, and full-retention lemmas also apply to regression. The final lemma combines these arguments with scalar buffer localization to establish recovery.}

\begingroup\color{black}\tcbset{coltext=black}
\begin{lemma}[Shared profiling for scalar and regression dropout]\label{lem:main-edge-profile}\label{lem:optimal_G_given_z_lr}
  Let \(d\ge1\), \(n_t>0\), \(a_t\in\RR^d\), \(H_t\succ0\), \(\lambda>0\), and \(\tau\ge0\). Write \(\ell_t(v)=\tfrac12(v-a_t)^\top H_t(v-a_t)\), and define
  \begin{equation}\label{eq:dropout_generic_profile}
    P_t(z)=\min_{v\in\RR^d}\{\ell_t(v)+\lambda\sqrt{n_t}\|v-z\|_2\}.
  \end{equation}
  Denote its unique coordinate optimizer by \(T_t(z)\). Let \(C\subseteq\RR^d\) be a nonempty closed buffer region. With the target edge retained, define
  \[
    Q_\tau(v,z,G)=\sum_{t=0}^m\ell_t(v_t)+\lambda\sqrt{n_0}\|v_0-z\|_2
    +\lambda\sum_{t\in G}\sqrt{n_t}\|v_t-z\|_2+\tau(m-|G|).
  \]
  Profiling at fixed \(z\in C\) gives \(\min_{v,G}Q_\tau=P_0(z)+\sum_{t=1}^m\min\{P_t(z),\tau\}\). Every joint optimum has a minimizing profiled buffer and
  \[
    \{t:P_t(\widehat z)<\tau\}\subseteq\widehat G\subseteq\{t:P_t(\widehat z)\le\tau\},\qquad
    \widehat v_0=T_0(\widehat z),\qquad
    \widehat v_t=
    \begin{cases}T_t(\widehat z),&t\in\widehat G,\\a_t,&t\notin\widehat G.
    \end{cases}
  \]
  Conversely, these choices give every joint optimum. Both choices are allowed at each tie, including \(\tau=0\).
\end{lemma}
\begin{proof}[Proof of Lemma~\ref{lem:main-edge-profile}]
  Each coordinate objective is strongly convex and coercive. At a fixed buffer the target contributes its unique profiled value. For each source, retaining its edge costs \(P_t(z)\), whereas deleting it costs \(\tau\), uniquely at \(v_t=a_t\). Sources separate, so the cheaper decision gives the profiled sum and its strict comparisons; equality permits either optimizer. A joint optimum must realize these fixed-buffer minima and minimize their sum over \(C\), or replacing its coordinates or buffer would improve the value. Conversely, the stated choices attain that minimum. For scalar means, \eqref{eq:shared_scalar_profile_update} gives \(T_0(z)=z\) on \(I_0\). Taking \(d=1\), \(H_t=n_t\), and \(C=I_0\) gives the joint criterion \eqref{eq:main-edge-select}. Optimizing its task coordinates and then its source decisions yields \eqref{eq:main-edge-profiled}.
\end{proof}

\begin{lemma}[Deletion stability on a fixed buffer region]\label{lem:dropout_deletion_stability}
  Let \(P_t:\RR^d\to[0,\infty)\), \(t\in\cS=\{0\}\cup\cG\), be continuous, with \(P_0\) coercive. Fix a nonempty closed set \(C\). Define
  \[
    V_T^C=\min_{z\in C}\sum_{t\in T}P_t(z),\qquad
    \Delta_C=\max_{\varnothing\ne D\subseteq\cG}
    \frac{V_{\cS}^C-V_{\cS\setminus D}^C}{|D|},
  \]
  with \(\Delta_C=0\) if \(g=0\). Then \(0\le\Delta_C\le V_{\cS}^C\). If \(\tau>\Delta_C\), the capped informative objective
  \(J_\tau(z)=P_0(z)+\sum_{t\in\cG}\min\{P_t(z),\tau\}\)
  has exactly the same minimizers on \(C\) as the uncapped informative sum. At all of them, every good-source cost is strictly below \(\tau\). The unrestricted version is the special case \(C=\RR^d\).
\end{lemma}
\begin{proof}[{\color{black}Proof of Lemma~\ref{lem:dropout_deletion_stability}}]
  All retained sums attain their minima because they are continuous and coercive on a nonempty closed set. Nonnegativity gives \(0\le\Delta_C\le V_{\cS}^C\). Pointwise expansion over the finite collection of deleted sets yields
  \begin{equation}\label{eq:dropout_deletion_value_identity}
    \min_{z\in C}J_\tau(z)
    =\min_{D\subseteq\cG}\{V_{\cS\setminus D}^C+|D|\tau\}.
  \end{equation}
  Every nonempty \(D\) has value strictly above \(V_{\cS}^C\). Thus a capped optimum has an empty deleted set and minimizes the uncapped sum. Conversely, at an uncapped minimizer \(z_*\),
  \[
    P_t(z_*)\le V_{\cS}^C-V_{\cS\setminus\{t\}}^C\le\Delta_C<\tau,\qquad t\in\cG.
  \]
  It therefore attains the capped minimum as well, and the strict inequalities exclude all good-source selection ties.
\end{proof}

\begingroup\color{black}\tcbset{coltext=black}
\begin{lemma}[Centered profiles and the full-retention fit]\label{lem:dropout_full_retention}
  The profiles in \eqref{eq:dropout_generic_profile} are nonnegative, continuous, convex, and coercive. If \(H_t\succeq\rho n_tI_d\), then
  \begin{equation}\label{eq:dropout_profile_bounds}
    \lambda\sqrt{n_t}\|z-a_t\|_2-\frac{\lambda^2}{2\rho}
    \le P_t(z)\le\tfrac12(z-a_t)^\top H_t(z-a_t).
  \end{equation}
  Let \(z^\circ=(\sum_{t\in\cS}H_t)^{-1}\sum_{t\in\cS}H_ta_t\). If
  \begin{equation}\label{eq:dropout_full_retention_core}
    \|H_t(z^\circ-a_t)\|_2\le\lambda\sqrt{n_t},\qquad t\in\cS,
  \end{equation}
  then the full informative profile sum has unique minimizer \(z^\circ\), all retained coordinates equal \(z^\circ\), and its value is
  \begin{equation}\label{eq:dropout_full_retention_value}
    V_{\cS}=\tfrac12\sum_{t\in\cS}(z^\circ-a_t)^\top H_t(z^\circ-a_t).
  \end{equation}
\end{lemma}
\endgroup
\begin{proof}[{\color{black}Proof of Lemma~\ref{lem:dropout_full_retention}}]
  The upper bound follows by taking \(v=z\). For the lower bound, set \(r=\|v-a_t\|_2\) and use the triangle inequality:
  \[
    \ell_t(v)+\lambda\sqrt{n_t}\|v-z\|_2
    \ge\lambda\sqrt{n_t}\|z-a_t\|_2+\rho n_tr^2/2-\lambda\sqrt{n_t}r
    \ge\lambda\sqrt{n_t}\|z-a_t\|_2-\lambda^2/(2\rho).
  \]
  This also proves coercivity. Joint convexity gives convexity after profiling; the triangle inequality gives a Lipschitz constant \(\lambda\sqrt{n_t}\), hence continuity.

  Under \eqref{eq:dropout_full_retention_core}, choose the fusion subgradients to balance each coordinate score at \(v_t=z=z^\circ\). Their buffer subgradients sum to \(\sum_tH_t(z^\circ-a_t)=0\). Convexity makes this a joint optimum. Strict convexity in the collection of coordinates forces every joint optimum to have the same coordinates \(v_t=z^\circ\): otherwise their midpoint would have lower quadratic loss. With those coordinates fixed, the fusion penalty is \(\lambda(\sum_{t\in\cS}\sqrt{n_t})\|z-z^\circ\|_2\), uniquely minimized at \(z^\circ\). Evaluating the loss gives \eqref{eq:dropout_full_retention_value}.
\end{proof}

On \(\mathcal E(\xi)\), if \(\lambda\ge2\xi+\delta_{\rm in}\), alignment and pooled concentration give
\(\sqrt{n_t}|\bar x_t-\bar x_{\cS}|\le\delta_{\rm in}+2\xi\le\lambda\) for every \(t\in\cS\). The informative pooled mean therefore lies in \(I_0\) and in every informative quadratic core. Lemma~\ref{lem:dropout_full_retention} gives
\begin{equation}\label{eq:dropout_quadratic_value}
  V=\frac12\sum_{t\in\cS}n_t(\bar x_t-\bar x_{\cS})^2.
\end{equation}

\begin{lemma}[Recovery from the oracle core and one agreement budget]\label{lem:dropout_agreement_recovery}
  In the scalar model, write \(a_t=\bar x_t\), \(a=\bar x_{\cS}\), and \(\vartheta=\theta_{\cS}^*\). Suppose
  \[
    \sqrt{n_t}|a_t-\vartheta|\le A\ (t\in\cS),\qquad
    \sqrt{n_t}|a_t-\theta_t^*|\le\xi\ (t\in\cB),\qquad
    \sqrt{n_t}|a-a_t|\le\lambda\ (t\in\cS).
  \]
  Use \(V,\Delta_{I_0}\) from \eqref{eq:scalar_deletion_budget} and \(R_{\cG}\) from \eqref{eq:dropout_agreement_curve}. If \(\tau>\Delta_{I_0}\) and
  \begin{equation}\label{eq:dropout_fine_separation}
    |\theta_t^*-\vartheta|>R_{\cG}+\frac{\xi+c_{\lambda,\tau}}{\sqrt{n_t}},
    \qquad t\in\cB,
  \end{equation}
  the dropout buffer and selected set uniquely equal \(a\) and \(\cG\). In particular, Assumption~\ref{ass:dropout_separability} is sufficient by \eqref{eq:dropout_count_radius}.
\end{lemma}
\begin{proof}[{\color{black}Proof of Lemma~\ref{lem:dropout_agreement_recovery}}]
  The core condition puts \(a\) in \(I_0\) and makes every informative profile there quadratic. Lemma~\ref{lem:dropout_full_retention} gives its unique full-retention fit. Lemma~\ref{lem:dropout_deletion_stability}, applied with the same \(C=I_0\) for all retained sets, therefore gives a unique informative capped minimum at \(a\), of value \(V\), with all good costs strictly below \(\tau\).

  For every feasible \(z\), \(|z-\vartheta|\le R_0\). The target is quadratic on \(I_0\), and each informative sample mean is within \(A/\sqrt{n_t}\) of \(\vartheta\), so
  \[
    C_{\cG}(|z-\vartheta|)\le J_\tau(z)\le F_\tau(z),\qquad
    J_\tau(z)=\Phi_0(z)+\sum_{t\in\cG}\min\{\Phi_t(z),\tau\}.
  \]
  Also \(F_\tau(a)\le V+b\tau\), without presuming correct bad-source deletion. Thus both the oracle and every global optimum lie within \(R_{\cG}\) of \(\vartheta\). At all these locations, every bad source satisfies
  \[
    \sqrt{n_t}|z-a_t|
    \ge\sqrt{n_t}|\theta_t^*-\vartheta|-\xi-\sqrt{n_t}R_{\cG}
    >c_{\lambda,\tau}.
  \]
  Its profile is strictly above \(\tau\). Hence the objective equals \(J_\tau+b\tau\) at the oracle and every optimum. Informative uniqueness forces \(z=a\); strict good and bad comparisons give the unique selected set. Lemma~\ref{lem:main-edge-profile} recovers every joint optimum and its target coordinate.
\end{proof}

\subsubsection{Buffer Localization}\label{sec:dropout_radius_construction}
{The threshold in \eqref{eq:dropout_cap_radius} satisfies $h_\lambda(c_{\lambda,\tau})=\tau$. We bound the agreement radius in \eqref{eq:dropout_agreement_curve} by counting the informative profiles that reach this cap. Using the ordered sample sizes from Definition~\ref{def:dropout_localization_quantities}, we obtain}
\begin{equation}\label{eq:dropout_count_radius}
  R_{\cG}\le
  \min\left\{R_0,\frac{A+c_{\lambda,\tau}}{\sqrt{n_{(k)}}}\right\},
  \qquad k=b+1+\lfloor V/\tau\rfloor.
\end{equation}
The convention $n_{(k)}=0$ for $k>g$, with $1/\sqrt0=+\infty$, applies throughout.
\begin{proof}[Proof of Lemma~\ref{lem:dropout_buffer_localization} and \eqref{eq:dropout_count_radius}]
  On \(\mathcal E(\xi)\), alignment gives \(\sqrt{n_t}|\bar x_t-\theta_{\cS}^*|\le A\) for every \(t\in\cS\). Thus every feasible \(z\) satisfies \(|z-\theta_{\cS}^*|\le R_0\) and \(C_{\cG}(|z-\theta_{\cS}^*|)\le F_\tau(z)\). Let \(z_I\) attain the informative fitting cost \(V\) in \eqref{eq:scalar_deletion_budget}. Since capping cannot increase any source contribution,
  \[
    F_\tau(\widehat z^{\rm dropout})\le F_\tau(z_I)\le V+b\tau.
  \]
  Consequently \(|\widehat z^{\rm dropout}-\theta_{\cS}^*|\le R_{\cG}\). It remains to bound \(R_{\cG}\).

  The target bound \(R_{\cG}\le R_0\) holds by definition. If \(k>g\), it is already the displayed minimum. Otherwise write \(r_k=(A+c_{\lambda,\tau})/\sqrt{n_{(k)}}\). At every \(r\ge r_k\), each of the \(k\) largest good-source samples satisfies
  \[
    \sqrt{n_{(j)}}\,r-A\ge c_{\lambda,\tau},\qquad j=1,\ldots,k.
  \]
  Each corresponding capped profile therefore contributes \(\tau\), giving
  \(C_{\cG}(r)\ge k\tau>V+b\tau\).
  {The remaining informative terms are nonnegative, so omitting them preserves this lower bound. Only the \(k\) largest samples are needed for this localization argument.}
  If \(r_k\le R_0\), no radius at least \(r_k\) meets the defining budget for \(R_{\cG}\); hence \(R_{\cG}<r_k\). If \(r_k>R_0\), the target bound suffices. This proves \eqref{eq:dropout_count_radius} without any extra condition on \(\lambda\) or \(\tau\).
\end{proof}

\subsubsection{Noise Bounds for the Screening Comparison}\label{sec:dropout-noise-bounds}
The first lemma controls the full informative fit without requiring a Gaussian observation law. The second supplies a misleading target sample mean with a probability bounded away from zero.
\begin{lemma}[An informative quadratic fitting budget]\label{lem:dropout_noise_budget}
  Under Assumptions~\ref{ass:canonical_concentration} and~\ref{ass:canonical_alignment}, for any task sample sizes, the complete informative quadratic fitting value satisfies \eqref{eq:screening_mechanism_budget} except on an event of probability at most \(\delta/\{2(m+2)\}\), with \(\xi\) as in {Definition~\ref{def:mean-concentration}}.
\end{lemma}
\begin{proof}[{\color{black}Proof of Lemma~\ref{lem:dropout_noise_budget}}]
  In informative standardized coordinates let
  \[
    v=(\sqrt{n_t})_{t\in\cS},\quad P=I-vv^\top/N_{\cS},\quad
    Z_t=\sqrt{n_t}(\bar x_t-\theta_t^*),\quad
    \mu_t=\sqrt{n_t}(\theta_t^*-\theta_{\cS}^*).
  \]
  Then \(P\) is an orthogonal projection of rank \(g\), \(P\mu=\mu\), and \(\|\mu\|\le\sqrt{g+1}\,\delta_{\rm in}\). For an independent standard Gaussian vector \(Y\), sub-Gaussianity of the independent coordinates of \(Z\) gives, for \(0<s<1\),
  \[
    \EE e^{sZ^\top PZ/2}
    =\EE_Y\EE_Z e^{\sqrt s\,Y^\top PZ}
    \le\EE_Ye^{sY^\top PY/2}=(1-s)^{-g/2}.
  \]
  Markov's inequality with \(s=1/2\) yields
  \[
    \PP\{Z^\top PZ/2>g+\xi^2\}
    \le e^{-g(1-\log2)/2-\xi^2/2}
    \le\frac{\delta}{2(m+2)}.
  \]
  Finally, the full quadratic cost is \(V_Q=\|PZ+\mu\|^2/2\). The triangle inequality gives \eqref{eq:screening_mechanism_budget} on the complementary event. The auxiliary Gaussian vector is an integration device, not an assumption on the observation noise.
\end{proof}

\begin{lemma}[A quantitative target-noise bound]\label{lem:screening-positive-noise}
  {Let \(\varepsilon_i\) be independent and identically distributed, mean zero, with variance 1 and sub-Gaussian variance proxy 1. For \(Z=k^{-1/2}\sum_{i=1}^k\varepsilon_i\), \(k\ge1\), and \(0\le\eta\le1/2\),}
  \[
    \EE\!\left[\min\{Z^2,1\}\mathbf1_{\{1/2+\eta\le Z\le4\}}\right]
    \ge\frac7{208}-\frac{175\eta}{416}.
  \]
\end{lemma}
\begin{proof}[Proof of Lemma~\ref{lem:screening-positive-noise}]
  {The variable \(Z\) has mean zero, variance 1, and \(\EE e^{sZ}\le e^{s^2/2}\) for every real \(s\). Comparing the Taylor expansions at zero, first from both signs at order three and then at order four, gives \(\EE Z^3=0\) and \(\EE Z^4\le3\). Set}
  \[
    q(z)=(z-1/2)(4-z)(z+3/2)^2.
  \]
  {Its expectation satisfies}
  \[
    \EE q(Z)=-\EE Z^4+\frac{37}{4}\EE Z^2-\frac92
    \ge\frac74.
  \]
  {The polynomial is nonpositive outside \([1/2,4]\). On \([1/2,1]\), it is at most \(175/16<13\le52z^2\). On \([1,4]\), its maximum occurs at \(z=(21+\sqrt{617})/16\) and is less than 52. Finally, on \([1/2,1/2+\eta]\), it is at most \(175\eta/8\). These bounds give, for every real \(z\),}
  \[
    q(z)\le52\min\{z^2,1\}\mathbf1_{\{1/2+\eta\le z\le4\}}
    +\frac{175\eta}{8}\mathbf1_{\{1/2\le z<1/2+\eta\}}.
  \]
  {Taking expectations and dividing by 52 proves the claim.}
\end{proof}
\endgroup

\section{Regression Transfer}\label{app:regression}\label{sec:appendix_regression}\label{sec:one_buffer_general_appendix}

{This section works on the score event in Assumption~\ref{ass:regression_port}. We first prove the general regression bound and its explicit form, then the fully pooled bound, and then dropout recovery. Supporting lemmas appear at the end. Write \(D=D_{\rm reg}\) and \(C=C_\kappa\) within the proofs.}

{For every task, {write \(q_t(v):=\|y_t-X_tv\|_2^2/2\) and} let}
\[
  E_t(z):=\min_{v\in\mathbb R^p}\{q_t(v)+\lambda\sqrt{n_t}\|v-z\|_2\},
  \qquad R(z):=\sum_{t\in\cB}E_t(z),\quad K:=\lambda S_{\rm out}.
\]
{Lemma~\ref{lem:F4} shows that \(R\) is convex and \(K\)-Lipschitz, since each profile is an infimal convolution of a convex quadratic loss with a norm penalty. This requires no invertibility of a bad-source Gram.}
{For informative tasks, define}
\begin{equation}\label{eq:regression_sample_pool}
  a_t:=H_t^{-1}X_t^\top y_t,\qquad
  c:=\left(\sum_{t\in\cS}H_t\right)^{-1}\sum_{t\in\cS}X_t^\top y_t.
\end{equation}
{For informative tasks, write \(g_t(z)=\nabla E_t(z)\). Lemma~\ref{lem:regression_response} establishes this differentiability and supplies the projection identity and score bounds used below.}

\subsection{\texorpdfstring{\textcolor{black}{Proofs of Theorem~\ref*{thm:regression_buffer} and Corollary~\ref*{cor:regression_explicit}}}{Proofs of Theorem~\ref*{thm:regression_buffer} and Corollary~\ref*{cor:regression_explicit}}}\label{app:regression-general}
\begin{proof}[Proof of Theorem~\ref{thm:regression_buffer}]
  \par\smallskip\noindent\textbf{Target projection and protection.}\quad
  {The target Gram is positive definite, and \(\lambda>0\), so sublevel sets of the full objective bound the target coefficient, then the buffer through its target edge, then all remaining coordinates through their edges. A global minimizer therefore exists. Strict convexity of the target quadratic makes its fitted coefficient the same at every global minimizer: otherwise averaging two minimizers would strictly lower the objective. Lemma~\ref{lem:regression_response}'s coordinate projection argument uses only the target Gram and applies to any minimizing buffer. Target-coordinate optimality gives}
  \[
    \|H_0(\widehat\beta_0^{\rm buf}-\widehat\beta_0)\|_2\le\lambda\sqrt{n_0},\qquad
    \|\widehat\beta_0-\beta_0^*\|_2\le\frac{\xi}{\rho\sqrt{n_0}},
  \]
  {which proves part (i).}

  \par\smallskip\noindent\textbf{Informative response and target error.}\quad
  {For part (ii), write \(z=\widehat z^{\rm buf}\), \(e=\|\widehat\beta_0^{\rm buf}-c\|_2\), and \(r_z=\|z-c\|_2\). Since \(c\in K_0\), the projection inequality gives \(e\le Cr_z\). The target score cap and \eqref{eq:regression_shared_score} also give}
  \[
    e\le q:=\frac{\lambda+D}{\rho\sqrt{n_0}}.
  \]
  {Let}
  \[
    \mathcal R(r):=\sum_{t\in\cS}\min\{\rho n_tr,(\lambda-D)\sqrt{n_t}/C\}.
  \]
  {At an optimal buffer, \(0\in\sum_{t\in\cS}g_t(z)+\partial R(z)\). Since every subgradient of \(R\) has norm at most \(K\), taking the inner product with \((z-c)/r_z\), and using \(\sum g_t(c)=0\) and \eqref{eq:regression_radial_response}, gives \(\mathcal R(r_z)\le K\) when \(r_z>0\). If \(r_z=0\), then \(e=0\) and the desired bound is immediate. Monotonicity and \(e\le Cr_z\) therefore imply}
  \[
    K\ge\mathcal R(e/C)
    =\frac1C\sum_{t\in\cS}\min\{\rho n_te,(\lambda-D)\sqrt{n_t}\}.
  \]
  {The final expression is \(\mathcal L_{\rm reg}(e)\). Hence \(e\) belongs to the set in \eqref{eq:regression_response_radius}, which is nonempty and compact because \(\mathcal L_{\rm reg}\) is continuous, nondecreasing, and zero at zero. Its largest element therefore bounds \(e\), {proving the displacement bound in Theorem~\ref{thm:regression_buffer}(ii)}. The pooled-score bound in \eqref{eq:regression_shared_score} and the triangle inequality give the first error branch; part (i) gives the other. {When \(\lambda>D\), the response is strictly increasing until all its summands saturate. Thus a budget below \(\mathcal L_{\rm reg}(q)\) gives a unique root; at or above that value, \(q\) itself is feasible and is the largest admissible radius.} For \(\lambda=D\), the response is identically zero, so the same largest-radius definition remains valid.}
\end{proof}

\begin{proof}[Proof of Corollary~\ref{cor:regression_explicit}]
  {Write \(q:=(\lambda+D_{\rm reg})/(\rho\sqrt{n_0})\). For \(0<r\le q\), the response satisfies}
  \[
    \begin{split}
      \mathcal L_{\rm reg}(r)
      &=\frac{\rho r}{C_\kappa}\sum_{t\in\cS}
      \min\left\{n_t,\frac{(\lambda-D_{\rm reg})\sqrt{n_t}}{\rho r}\right\}\\
      &\ge\frac{\rho r}{C_\kappa}\sum_{t\in\cS}
      \min\left\{n_t,\frac{(\lambda-D_{\rm reg})\sqrt{n_t}}{\rho q}\right\}\\
      &=\frac{\rho r}{C_\kappa}N_{\rm eff}^{\rm reg}.
    \end{split}
  \]
  {This also holds at \(r=0\). Apply it at the feasible radius \(r_{\rm reg}\), for which \(\mathcal L_{\rm reg}(r_{\rm reg})\le\lambda S_{\rm out}\), and use \(r_{\rm reg}\le q\) {to prove the radius bound in Corollary~\ref{cor:regression_explicit}}. Substitution into Theorem~\ref{thm:regression_buffer}(ii) gives the error bound.}
\end{proof}

\subsection{\texorpdfstring{\textcolor{black}{Proof of Corollary~\ref*{cor:regression_pooled}}}{Proof of Corollary~\ref*{cor:regression_pooled}}}\label{app:regression-pooled}
\begin{proof}[Proof of Corollary~\ref{cor:regression_pooled}]
  {Let \(Q(z)=\sum_{t\in\cS}q_t(z)\), which is \(\rho N_{\cS}\)-strongly convex and is minimized at \(c\). The function \(Q+R\) has a unique minimizer \(z_*\). With \(h_*\in\partial R(z_*)\), optimality gives \(\nabla Q(z_*)=-h_*\) and \(\|h_*\|_2\le K\). Strong monotonicity of \(\nabla Q\) then yields}
  \[
    \|z_*-c\|_2\le r_*:=\frac{K}{\rho N_{\cS}}.
  \]
  {For every informative task, {\eqref{eq:regression_shared_score} and \eqref{eq:regression_pooled_condition}} give}
  \[
    \frac{\|\nabla q_t(z_*)\|_2}{\sqrt{n_t}}
    \le D+L\sqrt{n_t}\,r_*
    \le D+\kappa\lambda\eta\le\lambda.
  \]
  {Put \(a_t^*=\nabla q_t(z_*)\). For arbitrary informative coordinates \(v_t\) and buffer \(z\), strong convexity, \(\|a_t^*\|_2\le\lambda\sqrt{n_t}\), and the subgradient inequality for \(R\) imply}
  \[
    \begin{split}
      \sum_{t\in\cS}\{q_t(v_t)+\lambda\sqrt{n_t}\|v_t-z\|_2\}+R(z)
      \ge Q(z_*)+R(z_*)+\frac\rho2\sum_{t\in\cS}n_t\|v_t-z_*\|_2^2.
    \end{split}
  \]
  {The linear terms cancel because \(\sum a_t^*+h_*=0\). Equality is attained by \(v_t=z=z_*\), so every minimizer has all informative fitted coefficients equal to \(z_*\). Moreover,}
  \[
    S_{\rm out}<\sum_{t\in\cS}\sqrt{n_t},
  \]
  {because \(\eta<1\) and \(N_{\cS}\le\sqrt{\max_{t\in\cS}n_t}\sum_{t\in\cS}\sqrt{n_t}\). With the informative coordinates fixed at \(z_*\), moving \(z\) away increases their fusion penalties by more than the maximal decrease \(K\|z-z_*\|_2\) in \(R\). Thus every buffer equals \(z_*\). The radius \(r_*\), pooled score bound, and triangle inequality give the pooled error branch with coefficient one. The target-protection branch follows from Theorem~\ref{thm:regression_buffer}(i). The argument includes equality in the tuning condition and \(S_{\rm out}=0\).}
\end{proof}

\subsection{\texorpdfstring{\textcolor{black}{Proof of Theorem~\ref*{thm:regression_edge_oracle}}}{Proof of Theorem~\ref*{thm:regression_edge_oracle}}}\label{app:regression-dropout-proof}

{Removing the constant \(\sum_{t=0}^m q_t(\widehat\beta_t)\) preserves the minimizers of \eqref{eq:reg-edge}. Lemma~\ref{lem:main-edge-profile} and target profiling on \(K_0\) then give}
\begin{equation}\label{eq:reg_target_constrained_dropout}
  \widehat z^{\rm dropout}\in\argmin_{z\in K_0}
  \left\{\Psi_0(z)+\sum_{t=1}^m\min\{\Psi_t(z),\tau\}\right\},
  \qquad \widehat\beta_0^{\rm dropout}=\widehat z^{\rm dropout}.
\end{equation}
{For the localization argument, write \(A_\rho:=\delta_{\rm in}+\xi/\rho\). Under Assumption~\ref{ass:regression_port}, every global minimizer satisfies}
\begin{equation}\label{eq:regression_dropout_localization}
  \|\widehat z^{\rm dropout}-\beta_{\cS}^*\|_2
  \le R_{\rm reg}:=\min\left\{
    \frac{A_\rho+\lambda/\rho}{\sqrt{n_0}},\;
    \frac{A_\rho+c_{\lambda,\rho\tau}/\rho}{\sqrt{n_{(k)}}}
  \right\},
\end{equation}
{with only the target term applying when \(k>g\). The proof below establishes this bound before using separation and the deletion gain to recover the informative pool.}

\begin{proof}[{Proof of Theorem~\ref{thm:regression_edge_oracle} and \eqref{eq:regression_dropout_localization}}]
  {Write \(a_t=\widehat\beta_t\) and let \(F_\tau^{\rm reg}\) denote the profiled objective in \eqref{eq:reg_target_constrained_dropout}. We use the same localization, deletion, and refitting comparisons as in the scalar proof.

    \emph{Buffer localization.}
    For each informative task, the Gram, score, and alignment bounds give
    \[
      \|a_t-\beta_t^*\|_2\le\frac{\xi}{\rho\sqrt{n_t}},\qquad
      \sqrt{n_t}\|a_t-\beta_{\cS}^*\|_2\le A_\rho.
    \]
    Every \(z\in K_0\) satisfies \(\|z-a_0\|_2\le\lambda/(\rho\sqrt{n_0})\), so
    \(\|z-\beta_{\cS}^*\|_2\le(A_\rho+\lambda/\rho)/\sqrt{n_0}\).
    Replacing \(H_t\) by its lower bound \(\rho n_tI_p\) and profiling this isotropic quadratic gives
    \begin{equation}\label{eq:regression_dropout_radial_lower}
      \Psi_t(z)\ge h_{\lambda,\rho}\big(\sqrt{n_t}\|z-a_t\|_2\big),\qquad
      h_{\lambda,\rho}(u):=
      \begin{cases}
        \rho u^2/2,&0\le u\le\lambda/\rho,\\
        \lambda u-\lambda^2/(2\rho),&u\ge\lambda/\rho.
      \end{cases}
    \end{equation}
    This lower bound applies to every task satisfying the lower Gram bound. Its value equals \(\tau\) at \(u=c_{\lambda,\rho\tau}/\rho\), by \eqref{eq:dropout_cap_radius}.

    Let \(z_I\in K_0\) attain \(V^{\rm reg}\). Keeping the informative sources and dropping all bad sources yields
    \[
      F_\tau^{\rm reg}(\widehat z^{\rm dropout})
      \le F_\tau^{\rm reg}(z_I)\le V^{\rm reg}+b\tau.
    \]
    If \(k\le g\) and
    \(\|z-\beta_{\cS}^*\|_2\ge(A_\rho+c_{\lambda,\rho\tau}/\rho)/\sqrt{n_{(k)}}\), each of the \(k\) largest good-source samples satisfies
    \[
      \sqrt{n_t}\|z-a_t\|_2
      \ge\sqrt{n_t}\|z-\beta_{\cS}^*\|_2-A_\rho
      \ge c_{\lambda,\rho\tau}/\rho.
    \]
    Each capped profile then contributes \(\tau\), so
    \(F_\tau^{\rm reg}(z)\ge k\tau>V^{\rm reg}+b\tau\).
    Such a point cannot minimize the objective. Together with the target bound, this proves \eqref{eq:regression_dropout_localization}; if \(k>g\), only the target bound is used. This localization argument requires neither bad-source Gram bounds nor the recovery tuning conditions.

    \emph{Deletion and oracle refitting.}
    For a bad source, the additional Gram bound gives \(\|a_t-\beta_t^*\|_2\le\xi/(\rho\sqrt{n_t})\). At every global optimum, Assumption~\ref{ass:regression_dropout_separability} and localization imply
    \[
      \|\widehat z^{\rm dropout}-a_t\|_2
      \ge\|\beta_t^*-\beta_{\cS}^*\|_2-R_{\rm reg}
      -\frac{\xi}{\rho\sqrt{n_t}}
      >\frac{c_{\lambda,\rho\tau}}{\rho\sqrt{n_t}}.
    \]
    Thus \eqref{eq:regression_dropout_radial_lower} gives \(\Psi_t(\widehat z^{\rm dropout})>\tau\), so every bad source is deleted.

    The pooled score bounds in \eqref{eq:regression_shared_score} give
    \[
      \|\widehat\beta_{\cS}-\beta_{\cS}^*\|_2
      \le\frac{\xi}{\rho\sqrt{N_{\cS}}},\qquad
      \|H_t(\widehat\beta_{\cS}-a_t)\|_2
      \le D_{\rm reg}\sqrt{n_t}\le\lambda\sqrt{n_t},\quad t\in\cS.
    \]
    In particular, \(\widehat\beta_{\cS}\in K_0\). Lemma~\ref{lem:dropout_full_retention} makes this the unique minimizer of the uncapped informative objective, with all informative coordinates equal to it. Lemma~\ref{lem:dropout_deletion_stability}, applied with \(C=K_0\) and \(\tau>\Delta_{K_0}^{\rm reg}\), gives the same unique minimizer for
    \[
      J_\tau^{\rm reg}(z):=\Psi_0(z)+\sum_{t\in\cG}\min\{\Psi_t(z),\tau\},
    \]
    whose minimum is \(V^{\rm reg}\). Every good-source profile is strictly below \(\tau\) there.
    Since all bad sources are deleted at a global optimum,
    \[
      F_\tau^{\rm reg}(\widehat z^{\rm dropout})
      =J_\tau^{\rm reg}(\widehat z^{\rm dropout})+b\tau
      \ge V^{\rm reg}+b\tau
      \ge F_\tau^{\rm reg}(\widehat\beta_{\cS}).
    \]
    Optimality forces equality, so \(\widehat z^{\rm dropout}=\widehat\beta_{\cS}\). The strict profile comparisons and Lemma~\ref{lem:main-edge-profile} give the unique selected set \(\cG\). Target profiling on \(K_0\) gives \(\widehat\beta_0^{\rm dropout}=\widehat z^{\rm dropout}\).

    Finally, the pooled score bound and the triangle inequality give the first branch of \eqref{eq:regression_edge_oracle_bound}. For every feasible buffer, using only the target Gram and score bounds,
    \[
      \|z-\beta_0^*\|_2
      \le\|z-a_0\|_2+\|a_0-\beta_0^*\|_2
      \le\frac{\lambda+\xi}{\rho\sqrt{n_0}},
    \]
  which proves the second branch.}
\end{proof}

\paragraph{Explicit sufficient conditions.}
{Under Assumption~\ref{ass:regression_port} and the bad-source Gram bounds in Assumption~\ref{ass:regression_dropout_separability}, keep \(\lambda>0\) and \(\lambda\ge D_{\rm reg}\). The following conditions imply the dropout cost and separation requirements of Theorem~\ref{thm:regression_edge_oracle}:}
\begin{equation}\label{eq:regression_dropout_explicit_cost}
  \tau>U_{\cS}^{\rm reg}:=\frac{g+1}{2}L A_\rho^2,
\end{equation}
\begin{equation}\label{eq:reg_target_constrained_separation}
  \|\beta_t^*-\beta_{\cS}^*\|_2
  >\frac{\xi}{\rho\sqrt{n_t}}+\frac{A_\rho+\lambda/\rho}{\sqrt{n_0}}
  +\frac{\tau+\lambda^2/(2\rho)}{\lambda\sqrt{n_t}},\qquad t\in\cB.
\end{equation}
{The first condition can use \(m+1\) in place of \(g+1\). The second makes every bad source cheaper to drop throughout \(K_0\), paralleling Corollary~\ref{cor:dropout_target_region}. Theorem~\ref{thm:regression_edge_oracle} instead uses the possibly smaller region in \eqref{eq:regression_dropout_localization}.}

\begin{proof}[{Proof that \eqref{eq:regression_dropout_explicit_cost} and \eqref{eq:reg_target_constrained_separation} imply the recovery conditions}]
  {The population pooled coefficient belongs to \(K_0\), since
    \[
      \|H_0(\beta_{\cS}^*-\widehat\beta_0)\|_2
      \le(L\delta_{\rm in}+\xi)\sqrt{n_0}
      \le D_{\rm reg}\sqrt{n_0}\le\lambda\sqrt{n_0}.
    \]
    Evaluating the informative objective at this feasible point gives
    \[
      \Delta_{K_0}^{\rm reg}\le V^{\rm reg}
      \le\sum_{t\in\cS}\Psi_t(\beta_{\cS}^*)
      \le\frac{L}{2}\sum_{t\in\cS}n_t\|\widehat\beta_t-\beta_{\cS}^*\|_2^2
      \le\frac{g+1}{2}L A_\rho^2=U_{\cS}^{\rm reg}.
    \]
    The first inequality is Lemma~\ref{lem:dropout_deletion_stability} with \(C=K_0\). Thus \eqref{eq:regression_dropout_explicit_cost} ensures \(\tau>\Delta_{K_0}^{\rm reg}\).
    Also,
    \[
      R_{\rm reg}\le\frac{A_\rho+\lambda/\rho}{\sqrt{n_0}},\qquad
      \frac{c_{\lambda,\rho\tau}}{\rho}
      \le\frac{\tau}{\lambda}+\frac{\lambda}{2\rho}.
    \]
    Consequently \eqref{eq:reg_target_constrained_separation} implies \eqref{eq:regression_dropout_agreement_separation}. In fact, for any \(z\in K_0\), it gives
  \(\lambda\sqrt{n_t}\|z-\widehat\beta_t\|_2-\lambda^2/(2\rho)>\tau\), so \eqref{eq:dropout_profile_bounds} makes \(\Psi_t(z)>\tau\) throughout the target region.}
\end{proof}

\subsection{\texorpdfstring{\textcolor{black}{Supporting Lemmas}}{Supporting Lemmas}}\label{app:regression-support}
\subsubsection{\texorpdfstring{\textcolor{black}{Target Projection and Informative Score Bounds}}{Target Projection and Informative Score Bounds}}\label{app:regression-score-bounds}

{The following lemma gives the metric projection, pooled-score bounds, and radial response used in the main regression proofs.}

\begin{lemma}[Metric projection and informative score response]\label{lem:regression_response}
  {Under Assumption~\ref{ass:regression_port}, the pooled fit and its informative scores satisfy}
  \begin{equation}\label{eq:regression_shared_score}
    \|c-\beta_{\cS}^*\|_2\le\frac{\xi}{\rho\sqrt{N_{\cS}}},\qquad
    \|H_t(c-a_t)\|_2\le D\sqrt{n_t}\quad(t\in\cS).
  \end{equation}
  {At fixed buffer \(z\), the informative coordinate minimizer \(T_t(z)\) is unique and equals \(\Pi_{K_t}^{H_t}(z)\), where}
  \[
    K_t:=\{v:\|H_t(v-a_t)\|_2\le\lambda\sqrt{n_t}\}.
  \]
  {For \(\lambda\ge D\), \(T_t(c)=c\), \(g_t(z):=\nabla E_t(z)=H_t(T_t(z)-a_t)\), and \(\sum_{t\in\cS}g_t(c)=0\). Every unit vector \(u\) and \(r\ge0\) satisfy}
  \begin{equation}\label{eq:regression_radial_response}
    u^\top\{g_t(c+ru)-g_t(c)\}\ge
    \min\{\rho n_tr,(\lambda-D)\sqrt{n_t}/C\}.
  \end{equation}
  {For any \(c_0\in K_t\), the projection also satisfies}
  \begin{equation}\label{eq:regression_projection_lipschitz}
    \|T_t(z)-c_0\|_2\le C\|z-c_0\|_2.
  \end{equation}
\end{lemma}

\begin{proof}[Proof of Lemma~\ref{lem:regression_response}]
  {The pooled-score bound and \(\sum_{\cS}H_t\succeq\rho N_{\cS}I_p\) give the first inequality in \eqref{eq:regression_shared_score}. Also,}
  \[
    \sqrt{n_t}\|a_t-c\|_2
    \le\xi/\rho+\delta_{\rm in}
    +\frac{\xi}{\rho}\sqrt{n_t/N_{\cS}}
    \le\delta_{\rm in}+2\xi/\rho.
  \]
  {Multiplication by the normalized Gram upper bound gives the second inequality.}

  {Fix an informative task, abbreviate \(H=H_t\), \(a=a_t\), and \(w=\lambda\sqrt{n_t}\), and let \(v=T_t(z)\). Coordinate optimality gives \(g=H(v-a)\), \(\|g\|_2\le w\), and \(z-v=s g\) for some \(s\ge0\); when \(s>0\), \(\|g\|_2=w\). The normal cone of \(K_t\) at a boundary point \(v\) is generated by \(Hg\). Thus \(H(z-v)\) belongs to that cone, which is exactly the optimality condition for \(v=\Pi_{K_t}^{H}(z)\). At an interior point \(v=z\). The profile has the dual representation}
  \[
    E_t(z)-q_t(a_t)=\max_{\|g\|_2\le w}
    \left\{g^\top(z-a_t)-\tfrac12g^\top H^{-1}g\right\}.
  \]
  {Its maximizer is unique by strict concavity and equals \(H(T_t(z)-a_t)\), so the profile is differentiable with this gradient. At \(c\), \eqref{eq:regression_shared_score} gives \(c\in K_t\), and pooled least-squares optimality makes the scores sum to zero.}

  {We use the following matrix angle bound for any positive definite \(H\) with condition number at most \(\kappa\):}
  \begin{equation}\label{eq:regression_angle_bound}
    x^\top Hx\ge C^{-1}\|x\|_2\|Hx\|_2.
  \end{equation}
  {To verify it, let \(\mu I\preceq H\preceq MI\). For a unit vector \(x\), put \(h=x^\top Hx\). The spectral inequality \(H^2\preceq(\mu+M)H-\mu MI\) gives}
  \[
    \frac{(x^\top Hx)^2}{\|Hx\|_2^2}
    \ge\frac{h^2}{(\mu+M)h-\mu M}
    \ge\frac{4\mu M}{(\mu+M)^2}\ge C^{-2}.
  \]
  {For projection \(v=\Pi_{K_t}^{H}(z)\) and \(c_0\in K_t\), the variational inequality gives}
  \[
    (v-c_0)^\top H(v-c_0)
    \le(z-c_0)^\top H(v-c_0)
    \le\|z-c_0\|_2\|H(v-c_0)\|_2.
  \]
  {Combining this with \eqref{eq:regression_angle_bound} proves \eqref{eq:regression_projection_lipschitz}, including \(v=c_0\).}

  {For the radial response with \(\lambda>D\), set \(d=(\lambda-D)\sqrt{n_t}\) and \(r_0=d/\|H_tu\|_2\). For \(0\le r\le r_0\), the bound \(\|g_t(c)+rH_tu\|_2\le\lambda\sqrt{n_t}\) places \(c+ru\) in \(K_t\). The profile is then quadratic and its radial derivative increment is \(r\,u^\top H_tu\ge\rho n_tr\). At \(r_0\), this increment is at least \(d/C\) by \eqref{eq:regression_angle_bound}. Convexity makes the radial derivative nondecreasing for larger \(r\), proving \eqref{eq:regression_radial_response}. When \(\lambda=D\), its right-hand side is zero and the inequality follows directly from convexity.}
\end{proof}

\subsubsection{\texorpdfstring{\textcolor{black}{Convexity and Lipschitz Continuity of Infimal Convolution}}{Convexity and Lipschitz Continuity of Infimal Convolution}}\label{app:preliminary-lemmas}

{The following lemma records the convexity and Lipschitz property used in the regression proofs. The infimal convolution of convex functions $f$ and $g$ is}
\[
  (f\square g)(x):=\inf_{y\in\RR^d}\{f(y)+g(x-y)\}.
\]
{The following lemma is a modified version of Supplement Lemma~F.4 of \citet{duan2023adaptive}. The norm penalties used here are nonnegative, so they satisfy the  additional bounded-below condition.}

\begin{lemma}[Convexity and Lipschitzness of infimal convolution]
  \label{lem:F4}
  If $f:\mathbb R^d\to\mathbb R$ is convex, $\inf_{x\in\mathbb R^d} f(x)>-\infty$,
  and $R:\mathbb R^d\to\mathbb R$ is convex, bounded below, and $L$-Lipschitz with respect to a norm
  $\|\cdot\|$ for some $L\ge 0$, then $f\square R$ is convex and $L$-Lipschitz with
  respect to $\|\cdot\|$.
\end{lemma}

\begin{proof}[Proof of Lemma~\ref{lem:F4}]
  For every $x$, we have $\inf f+\inf R\le(f\square R)(x)\le f(0)+R(x)<\infty$, so
  $f\square R$ is finite. The map $(x,y)\mapsto f(y)+R(x-y)$ is jointly convex, and
  partial minimization over $y$ preserves convexity. Finally, for each $y$ the map
  $x\mapsto f(y)+R(x-y)$ is $L$-Lipschitz, and an everywhere finite infimum of
  $L$-Lipschitz functions is $L$-Lipschitz.
\end{proof}

\section{Computational Results}\label{sec:computational-results}

{We give exact computational formulations for the dropout objective. Subsection~\ref{sec:scalar-sweep-sketch} computes a global scalar minimizer by scanning profile breakpoints. Subsection~\ref{subsec:regression_computation_appendix} derives the regression profile's dual representation and a mixed-integer conic formulation that includes the target constraint.}

\subsection{Exact Scalar Optimization}
\label{sec:scalar-sweep-sketch}

{The source selection comparison in Proposition~\ref{prop:screening-separation}
  requires global minimization. Although the keep/drop decisions make the objective
  nonconvex, profiling reduces the scalar problem to a one-dimensional,
  piecewise-quadratic objective. We apply the breakpoint method of
  \citet{liu2019minimizing} to the capped Huber source profiles and the uncapped target
profile. Proposition~\ref{prop:main-sweep} records this specialization.}

\begin{proposition}[Exact global solver]\label{prop:main-sweep}
  Consider the profiled dropout objective $F_\tau$ in \eqref{eq:main-edge-profiled}. {A globally optimal $\widehat z^{\rm dropout}\in\argmin_{z\in I_0}F_\tau(z)$ can be computed
    exactly in $O(m\log m)$ time. The target estimator is
  $\widehat\theta_0^{\rm dropout}=\widehat z^{\rm dropout}$.}
\end{proposition}

\begin{proof}[Proof Sketch of Proposition~\ref{prop:main-sweep}]
  We specialize the univariate breakpoint method of \citet{liu2019minimizing}, who obtain
  $O(m\log m)$ complexity for truncated quadratics. Here we also include the Huber transition points
  and keep the target term uncapped.

  A breakpoint is a location where a summand changes its quadratic, linear, or constant formula.
  Include the two endpoints $\bar x_0\pm\lambda/\sqrt{n_0}$ of $I_0$. Each capped source term has at most four formula breakpoints:
  the two solutions of $\Phi_t(z)=\tau$, and any Huber transition points $\bar x_t\pm\lambda/\sqrt{n_t}$
  lying between them. The explicit Huber formula in Lemma~\ref{lem:main-star-profile} gives all these
  locations in $O(m)$ time. Thus there are at most $4m+2$ breakpoints.

  Sort their distinct values as $b_1<\cdots<b_J$. Between consecutive breakpoints,
  \[
    F_\tau(z)=\tfrac12 A_jz^2+B_jz+C_j,\qquad A_j\ge0,
  \]
  because every summand has a fixed convex quadratic, linear, or constant formula there.
  By continuity, the minimum on $[b_j,b_{j+1}]$ occurs at an endpoint or at $-B_j/A_j$
  if $A_j>0$ and this point lies in the interval. Endpoints suffice when $A_j=0$, including for a flat interval.
  Restrict these intervals and candidates to $I_0$. Its endpoints were explicitly included in the sorted locations. These candidates therefore include a global minimizer over $I_0$.

  Initialize the three polynomial coefficients in $O(m)$ time, then scan the sorted breakpoints.
  Each change of a summand's formula updates the coefficients in constant time, and each candidate
  value is evaluated from those coefficients in constant time. Process all changes at a shared
  breakpoint together; there are still only $O(m)$ changes overall. The scan therefore costs $O(m)$,
  and sorting gives the total $O(m\log m)$ complexity. Finally, Lemma~\ref{lem:main-edge-profile}
  recovers the target estimate as the minimizing buffer itself, because target profiling equals $z$ on $I_0$.
\end{proof}

\subsection{Dual Profiles and Exact Conic Formulation}\label{subsec:regression_computation_appendix}\label{sec:regression_appendix}

{The shared profiling argument gives \eqref{eq:reg_target_constrained_dropout}.
  Proposition~\ref{prop:dual_trust_region_lr} gives the dual representation of the regression profiles, and Proposition~\ref{prop:exact_misocp_lr} gives an exact
  mixed-integer second-order cone {program (MISOCP)} that includes the target constraint $K_0$.
  \citet{barratt2019clipped} develop mixed-integer convex representations for clipped convex objectives,
  using a perspective formulation that is tighter than big-M constraints. Here the all-deleted
feasible fit supplies finite bounds for the big-M formulation.}

{Throughout this subsection, $\theta_t\in\RR^p$ denotes the regression optimization coordinate
written as $\beta_t$ in the main text; $\widehat\beta_t$ continues to denote the taskwise least-squares center.}
{For the conic formulation, write the fusion and dropout part of \eqref{eq:reg-edge} as}
\begin{equation}\label{eq:dropout-penalty}
  \mathcal P_{\lambda,\tau}(\theta,z,G)
  :=\lambda\sqrt{n_0}\|\theta_0-z\|_2
  +\lambda\sum_{t\in G}\sqrt{n_t}\|\theta_t-z\|_2
  +\tau(m-|G|).
\end{equation}
{When the taskwise Gram matrices are positive definite, we use $H_t$ and the least-squares
centers $\widehat\beta_t$ from Section~\ref{sec:regression_extension_main}, and write $\lambda_t:=\lambda\sqrt{n_t}$.}
{For any task with {\color{black}$H_t\succ0$}, write {$c_t:=\|y_t-X_t\widehat\beta_t\|_2^2/2$}. The least-squares normal equation gives the quadratic completion}
\begin{equation}\label{eq:regression_shared_quadratic_completion}
  {\frac12\|y_t-X_t\beta\|_2^2}=c_t+\frac12(\beta-\widehat\beta_t)^\top H_t(\beta-\widehat\beta_t).
\end{equation}
{Apply the quadratic completion \eqref{eq:regression_shared_quadratic_completion}
  with $\beta=\theta_t$ to each task. The residual constants
  $c_t=\|y_t-X_t\widehat\beta_t\|_2^2/2$ occur for every source selection,
  so subtracting $\sum_{t=0}^m c_t$ leaves the minimizers unchanged.
  {\color{black}Using the dropout penalty {\color{black}$\mathcal P_{\lambda,\tau}$} in \eqref{eq:dropout-penalty},}
the centered form of \eqref{eq:reg-edge} is}
\begingroup
\begin{equation}
  \label{eq:edge_select_star_lr}
  (\widehat\theta,\widehat z,\widehat G)
  \in\argmin_{\substack{\theta\in(\RR^p)^{m+1}\\z\in K_0,\ G\subseteq[m]}}
  \left\{
    \frac12\sum_{t=0}^m(\theta_t-\widehat\beta_t)^\top H_t(\theta_t-\widehat\beta_t)
    +\mathcal P_{\lambda,\tau}(\theta,z,G)
  \right\}.
\end{equation}
\par\endgroup
{Here {\color{black}\(z\)} is the buffer node and {\color{black}\(G\)} is the set of sources whose fusion edges to {\color{black}\(z\)} are retained.}

\begingroup
When $H_t\succ0$ for all $t=0,\ldots,m$, apply Lemma~\ref{lem:optimal_G_given_z_lr}
to \eqref{eq:edge_select_star_lr} with $d=p$,
$a_t=\widehat\beta_t$, $C=K_0$, and $\lambda\sqrt{n_t}=\lambda_t$.
{Its profiles are the $\Psi_t$ in \eqref{eq:reg_dropout_centered_profile_main},
  and its reduced objective is given in \eqref{eq:reg_target_constrained_dropout}.
  Denote that objective by $F_\tau(z)$ and its minimizer set by
$\cZ_\tau:=\argmin_{z\in K_0}F_\tau(z)$.}
The shared selector and coordinate rules recover every global minimizer: retain sources with
$\Psi_t(\widehat z)<\tau$, delete those with $\Psi_t(\widehat z)>\tau$, and choose either option at equality;
the target and retained coordinates minimize \eqref{eq:reg_dropout_centered_profile_main}, while a deleted coordinate is
$\widehat\beta_t$. Thus the strict profile inequalities in Theorem~\ref{thm:regression_edge_oracle}
give exact source recovery through the same lemma.
\endgroup

{We use the infimal convolution defined in Subsubsection~\ref{app:preliminary-lemmas} and standard conjugacy and biconjugacy identities for closed convex functions \citep[Secs.~12 and~16]{rockafellar1970convex}.}

\begin{proposition}[Dual trust-region representation of the profiled loss]
  \label{prop:dual_trust_region_lr}
  Fix \(t\in\{0,1,\dots,m\}\). Assume \(H_t\succ0\), and let \(\Psi_t\) be given by \eqref{eq:reg_dropout_centered_profile_main}. Then
  \(\Psi_t\) is convex, continuous, and \(\lambda_t\)-Lipschitz on \(\mathbb R^p\). In addition, it admits the dual
  representation
  \begin{equation}
    \label{eq:Psi_t_dual}
    \Psi_t(z)
    =
    \sup_{\|u\|_2\le \lambda_t}
    \left\{
      u^\top(z-\widehat\beta_t)-\frac12 u^\top H_t^{-1}u
    \right\}.
  \end{equation}
  Consequently:
  \begin{enumerate}
    \item if \(\|H_t(z-\widehat\beta_t)\|_2\le \lambda_t\), then the unconstrained maximizer in
      \eqref{eq:Psi_t_dual} is feasible and
      \begin{equation}
        \label{eq:Psi_t_quadratic_core}
        \Psi_t(z)=\frac12(z-\widehat\beta_t)^\top H_t(z-\widehat\beta_t);
      \end{equation}
    \item if \(\|H_t(z-\widehat\beta_t)\|_2>\lambda_t\), then the maximizer in \eqref{eq:Psi_t_dual} lies on
      the sphere \(\|u\|_2=\lambda_t\) and is characterized by
      \begin{equation}
        \label{eq:trust_region_multiplier}
        u=(H_t^{-1}+\mu I_p)^{-1}(z-\widehat\beta_t),
        \qquad
        \|u\|_2=\lambda_t,
      \end{equation}
      for a unique multiplier \(\mu>0\).
  \end{enumerate}
\end{proposition}

\begin{proof}[Proof of Proposition \ref{prop:dual_trust_region_lr}]
  Let
  \[
    q_t(\theta):=\frac12(\theta-\widehat\beta_t)^\top H_t(\theta-\widehat\beta_t).
  \]
  Then \(\Psi_t=q_t\square (\lambda_t\|\cdot\|_2)\), i.e., \(\Psi_t\) is the infimal convolution of a
  convex quadratic and a \(\lambda_t\)-Lipschitz norm penalty. Hence \(\Psi_t\) is convex and
  \(\lambda_t\)-Lipschitz.

  The conjugate of \(q_t\) is
  \[
    q_t^*(u)=u^\top\widehat\beta_t+\frac12 u^\top H_t^{-1}u,
  \]
  and the conjugate of \(r_t(v):=\lambda_t\|v\|_2\) is
  \[
    r_t^*(u)
    =
    \sup_{v\in\mathbb R^p}\{u^\top v-\lambda_t\|v\|_2\}
    =
    \iota_{\{\|u\|_2\le \lambda_t\}}(u),
  \]
  where \(\iota_C(u)=0\) if \(u\in C\) and \(\iota_C(u)=+\infty\) otherwise. Indeed, if
  \(\|u\|_2\le\lambda_t\), Cauchy's inequality gives
  \(u^\top v-\lambda_t\|v\|_2\le0\) for all \(v\), with equality at \(v=0\). If
  \(\|u\|_2>\lambda_t\), taking \(v=a u/\|u\|_2\) and letting \(a\to\infty\) makes the supremum infinite.
  Since the conjugate of an infimal convolution is the sum of the conjugates
  \citep[Sec.~16]{rockafellar1970convex},
  \[
    \Psi_t^*(u)=q_t^*(u)+\iota_{\{\|u\|_2\le \lambda_t\}}(u),
  \]
  Moreover, \(\Psi_t\) is finite-valued and convex on \(\mathbb R^p\), hence continuous and lower
  semicontinuous. Then \(\Psi_t\) is proper, lower semicontinuous, and convex, so the Fenchel--Moreau theorem
  \citep[Sec.~12]{rockafellar1970convex} gives \(\Psi_t=\Psi_t^{**}\). Therefore
  \[
    \Psi_t(z)
    =
    \sup_{u\in\mathbb R^p}
    \left\{
      u^\top z-\Psi_t^*(u)
    \right\}
    =
    \sup_{\|u\|_2\le \lambda_t}
    \left\{
      u^\top(z-\widehat\beta_t)-\frac12 u^\top H_t^{-1}u
    \right\},
  \]
  which proves \eqref{eq:Psi_t_dual}.

  The objective in \eqref{eq:Psi_t_dual} is strictly concave in \(u\). Its unconstrained maximizer is
  \(u=H_t(z-\widehat\beta_t)\), giving \eqref{eq:Psi_t_quadratic_core} whenever this vector lies in the
  dual ball. Otherwise, the norm constraint is active. The {Karush--Kuhn--Tucker (KKT) conditions} yield
  \[
    z-\widehat\beta_t = H_t^{-1}u+\mu u=(H_t^{-1}+\mu I_p)u
  \]
  for some \(\mu>0\), which is exactly \eqref{eq:trust_region_multiplier}.
  Since
  \(\mu\mapsto \|(H_t^{-1}+\mu I_p)^{-1}a\|_2\) is strictly decreasing, the equation
  \(\|(H_t^{-1}+\mu I_p)^{-1}a\|_2=\lambda_t\) has at most one solution, which finishes the proof.

\end{proof}

The reduction \eqref{eq:reg_target_constrained_dropout} is exact, but unlike the one-dimensional case, \(F_\tau\) is a capped sum of convex functions on \(\mathbb R^p\), so the scalar breakpoint sweep no longer applies.
The objective \eqref{eq:edge_select_star_lr} admits an exact mixed-integer second-order cone reformulation.
Let \(\mu_t:=\lambda_{\min}(H_t)>0\), choose \(R_t\in\mathbb R^{p\times p}\) such that \(H_t=R_t^\top R_t\), and define the rotated second-order cone
\[
  \mathcal Q_r^{k+2}
  :=
  \{(a,b,c)\in\mathbb R\times\mathbb R\times\mathbb R^k:
  a\ge 0,\ b\ge 0,\ 2ab\ge \|c\|_2^2\}.
\]

\begin{proposition}[Exact MISOCP reformulation]
  \label{prop:exact_misocp_lr}
  Assume \(H_t\succ0\) for \(t=0,1,\dots,m\), \(\lambda>0\), and \(\tau\ge0\), and let
  \[
    U_{\rm feas}:=m\tau,
  \]
  which is the objective value attained by the feasible point
  \[
    G=\varnothing,\qquad \theta_t=\widehat\beta_t\ \ (t=0,1,\dots,m),\qquad z=\widehat\beta_0.
  \]
  Define
  \[
    B_t:=\sqrt{\frac{2U_{\rm feas}}{\mu_t}}
    =\sqrt{\frac{2m\tau}{\mu_t}},
    \qquad t=0,1,\dots,m,
  \]
  \[
    B_z:=\|\widehat\beta_0\|_2+B_0+\frac{U_{\rm feas}}{\lambda_0}
    =
    \|\widehat\beta_0\|_2+\sqrt{\frac{2m\tau}{\mu_0}}+\frac{m\tau}{\lambda_0},
  \]
  and, for \(t\in[m]\),
  \[
    M_t:=\|\widehat\beta_t\|_2+B_t+B_z.
  \]
  Then every global minimizer of \eqref{eq:edge_select_star_lr} satisfies
  \[
    \|\theta_t-\widehat\beta_t\|_2\le B_t,\qquad t=0,1,\dots,m,
    \qquad
    \|z\|_2\le B_z,
    \qquad
    \|\theta_t-z\|_2\le M_t,\qquad t\in[m].
  \]
  Moreover, the global minimizers of \eqref{eq:edge_select_star_lr} coincide with those of the
  following mixed-integer second-order cone program:
  \begin{align}
    \label{eq:misocp_lr}
    \min_{\theta_0,\dots,\theta_m,z,\; s,u,\; g}\quad
    &
    s_0+\lambda_0 u_0+\sum_{t=1}^m\bigl(s_t+\lambda_t u_t+\tau(1-g_t)\bigr)
    \\
    \text{s.t.}\quad
    &
    (s_t,1,R_t(\theta_t-\widehat\beta_t))\in {\mathcal Q_r^{p+2}},
    \qquad t=0,1,\dots,m,
    \nonumber\\
    &
    \|\theta_0-z\|_2\le u_0,\qquad u_0\ge 0,
    \nonumber\\
    &
    {\|H_0(z-\widehat\beta_0)\|_2\le\lambda_0},
    \nonumber\\
    &
    \|\theta_t-z\|_2\le u_t+M_t(1-g_t),\qquad t\in[m],
    \nonumber\\
    &
    0\le u_t\le M_t g_t,\qquad g_t\in\{0,1\},\qquad t\in[m].
    \nonumber
  \end{align}
  Consequently, branch-and-bound applied to \eqref{eq:misocp_lr} supplies global lower--upper bound certificates to
  prescribed numerical tolerances for the linear-regression dropout program.
\end{proposition}

\begin{proof}[Proof of Proposition \ref{prop:exact_misocp_lr}]
  The feasible point above shows that the optimal value \(v^\star\) of
  \eqref{eq:edge_select_star_lr} satisfies \(v^\star\le U_{\rm feas}=m\tau\).
  Since every term in \eqref{eq:edge_select_star_lr} is nonnegative, any global minimizer obeys
  \[
    \frac12(\theta_t-\widehat\beta_t)^\top H_t(\theta_t-\widehat\beta_t)\le U_{\rm feas},
    \qquad t=0,1,\dots,m.
  \]
  Using {\(H_t\succeq \mu_t I_p\)}, we obtain
  \[
    \|\theta_t-\widehat\beta_t\|_2\le \sqrt{\frac{2U_{\rm feas}}{\mu_t}}=B_t.
  \]
  Also, the target edge penalty satisfies
  \[
    \lambda_0\|\theta_0-z\|_2\le U_{\rm feas},
  \]
  hence
  \[
    \|z\|_2\le \|\widehat\beta_0\|_2+\|\theta_0-\widehat\beta_0\|_2+\|z-\theta_0\|_2
    \le \|\widehat\beta_0\|_2+B_0+\frac{U_{\rm feas}}{\lambda_0}
    = B_z.
  \]
  Finally,
  \[
    \|\theta_t-z\|_2
    \le
    \|\theta_t-\widehat\beta_t\|_2+\|\widehat\beta_t\|_2+\|z\|_2
    \le B_t+\|\widehat\beta_t\|_2+B_z
    =M_t.
  \]

  We now prove equivalence with \eqref{eq:misocp_lr}. Given any global minimizer
  \((\theta,z,G)\) of \eqref{eq:edge_select_star_lr}, define
  \[
    g_t:=\mathbf 1\{t\in G\},\qquad
    u_0:=\|\theta_0-z\|_2,\qquad
    u_t:=g_t\|\theta_t-z\|_2,\qquad
    s_t:=\frac12\|R_t(\theta_t-\widehat\beta_t)\|_2^2.
  \]
  The bounds above {and $z\in K_0$} imply feasibility of \eqref{eq:misocp_lr}, and the objective values agree.

  Conversely, the feasible point used above is also feasible for \eqref{eq:misocp_lr}, so every optimal MISOCP
  solution has objective at most \(U_{\rm feas}\). Nonnegativity of all objective terms then gives
  \(\|\theta_0-\widehat\beta_0\|_2\le B_0\) and \(\lambda_0u_0\le U_{\rm feas}\). Since
  \(\|\theta_0-z\|_2\le u_0\), every optimal MISOCP solution therefore satisfies \(\|z\|_2\le B_z\).
  For any source with \(g_t=0\), replacing \((\theta_t,s_t)\) by \((\widehat\beta_t,0)\) preserves feasibility because
  \[
    \|\widehat\beta_t-z\|_2\le \|\widehat\beta_t\|_2+B_z\le M_t,
  \]
  and weakly decreases the objective; it decreases it strictly unless \(\theta_t=\widehat\beta_t\) and \(s_t=0\).
  Thus every optimal solution has \(\theta_t=\widehat\beta_t\) whenever \(g_t=0\).
  The conic constraints imply
  \[
    s_t\ge \frac12(\theta_t-\widehat\beta_t)^\top H_t(\theta_t-\widehat\beta_t),\qquad t=0,1,\dots,m.
  \]
  At optimality every \(s_t\) is tight, \(u_0=\|\theta_0-z\|_2\), and, when \(g_t=1\),
  \(u_t=\|\theta_t-z\|_2\), because all corresponding objective coefficients are positive. When \(g_t=0\),
  we have \(u_t=0\) and \(\theta_t=\widehat\beta_t\), so source \(t\) contributes exactly \(\tau\), matching the
  dropped case in \eqref{eq:edge_select_star_lr}. Therefore the MISOCP objective at optimum coincides with the
  original objective. {The target cone constraint also gives $z\in K_0$, proving equality of optimal values
  and global minimizers for the constrained problem.}
\end{proof}

\section{Additional Numerical Details and Studies}\label{sec:empirical_appendix}

{We give the settings and numerical checks for the synthetic ablation study in Subsection~\ref{subsec:synthetic-details}, define the external transfer-learning baselines in Subsection~\ref{subsec:external-baselines}, and present the source-agreement study details in Subsection~\ref{subsec:source-agreement-details}. Subsections~\ref{subsec:penguins-domain} and~\ref{subsec:parkinsons-domain} give real-data tuning details, domain-level errors, and source retention, and Subsection~\ref{subsec:ridge-regression-transfer} collects the statistical guarantees for the ridge-regularized regression objective used in the Parkinson's study.}

\subsection{Synthetic Ablation Details}\label{subsec:synthetic-details}

\paragraph{Parameter choices.}
{Both experiments use $\delta_{\rm in}=0$. At each grid point, $m=g+b$, and we use}
\[
  \begin{aligned}
    \text{Mean:}\quad &\xi=\sqrt{2\log\{2(m+2)/0.05\}},\qquad \lambda=2\xi,\\
    \text{Regression:}\quad &\xi=\sqrt2\left[\sqrt5+\sqrt{2\log\{(m+2)/0.05\}}\right],\qquad \lambda=4\xi.
  \end{aligned}
\]
{We set $\tau=\lambda^2/2$. The taskwise and informative pooled noise bounds hold jointly with probability at least $0.95$ per repetition.}

\paragraph{Controlled regression design.}
{Let $\Sigma_{ij}=0.65^{|i-j|}$ for $1\le i,j\le5$, and let $s_{\min},s_{\max}$ be its extreme eigenvalues. Set}
\[
  Q=I_5+\frac{\Sigma-s_{\min}I_5}{s_{\max}-s_{\min}},\qquad H_t=50Q.
\]
{Thus $\rho=1$, $L=2$, and $\kappa=2$. Under the stated model, the least-squares estimates are independent across tasks and satisfy $\widehat\beta_t\sim N(\beta_t^*,(50Q)^{-1})$. We generate them by drawing $s_t\sim N(0,Q)$ and setting $\widehat\beta_t=\beta_t^*+Q^{-1}s_t/\sqrt{50}$. The target and good-source coefficients are zero, while every bad-source coefficient is $12e_1$. This common shift makes the bad sources pull in the same direction.}

{By the quadratic completion in \eqref{eq:regression_shared_quadratic_completion}, all methods in this experiment use the observations only through $H_t$ and $\widehat\beta_t$. Direct simulation of $\widehat\beta_t$ therefore gives the same distribution of fitted coefficients as generating the full response vectors $y_t$.}

\paragraph{Computation and recovery checks.}
{{The choices of $\lambda$ satisfy the lower bounds in} \eqref{eq:dropout_unified_tuning} and \eqref{eq:reg_edge_lambda_condition}. Across all reported realizations, the informative fitting costs satisfy $V/\tau<0.586$ for means and $V^{\rm reg}/\tau<0.067$ for regression. Since $\Delta_{I_0}\le V$ and $\Delta_{K_0}^{\rm reg}\le V^{\rm reg}$, {the requirements on $\tau$ in \eqref{eq:dropout_unified_tuning} and \eqref{eq:reg_edge_lambda_condition} hold}. {Assumptions~\ref{ass:dropout_separability} and~\ref{ass:regression_dropout_separability}} reduce to $5>6\xi/\sqrt{20}$ for means when $b>0$ and $12>10\xi/\sqrt{50}$ for regression, with minimum margins $0.1544$ and $0.6991$, respectively.}

{Scalar \texttt{Dropout} uses the exact solver in Subsection~\ref{sec:scalar-sweep-sketch}. In every mean realization, informative profiles are quadratic {between the smallest and largest informative sample means}, and bad-source profiles exceed $\tau$ throughout $I_0$. Regression \texttt{Dropout} starts with all sources retained, {alternates minimizing \eqref{eq:reg-edge} at fixed $G$ (subject to $z\in K_0$) with updating $G=\{t:\Psi_t(z)\le\tau\}$ until $G$ no longer changes,} and stabilizes within three updates in all 1,100 runs. {Each pooled regression coefficient lies in $K_0$ and satisfies \eqref{eq:dropout_full_retention_core}}, while bad-source profiles exceed $\tau$ throughout $K_0$. {These checks certify the informative pooled fit as a global solution for each regression realization. The profiled objective in \eqref{eq:reg_target_constrained_dropout} has value $V^{\rm reg}+b\tau$. The iteration's value differs from this value by less than $10^{-12}$.} Source labels are used only for \texttt{Oracle} and checks.}

{All 1,100 mean and 1,100 regression runs recover the good-source set and match \texttt{Oracle} to within $3\times10^{-15}$. The joint noise event holds in 1,093 mean runs and all regression runs. The seven mean runs outside this event remain in the summaries and pass the direct recovery checks. The theoretical $95\%$ level concerns the noise event per repetition, whereas the plotted bands describe Monte Carlo uncertainty in mean errors. The \texttt{One-buffer} target lies in $K_0$ in all regression runs, whereas \texttt{Target-hub} lies outside it in 500.}

\subsection{External Transfer-Learning Baselines}\label{subsec:external-baselines}

\paragraph{Baseline definitions and tuning.}
We compare selective latent graph fusion against three external transfer-learning baselines in Sections~\ref{subsec:source-agreement-experiment}--\ref{subsec:parkinsons} under identical data splits, preprocessing, and ridge regularization ($\gamma=10^{-5}$ with unpenalized intercept on Parkinson's).
\begin{enumerate}[label=(\roman*),leftmargin=*,itemsep=3pt,topsep=3pt]
  \item \texttt{Screening}. For each source $t\in[m]$, compute the standardized distance
    \[
      d_t := \frac{\|\widehat\beta_t^{(\gamma)}-\widehat\beta_0^{(\gamma),\mathrm{fit}}\|_2}{1/\sqrt{n_0^{\mathrm{fit}}}+1/\sqrt{n_t}},
    \]
    {where the numerator reduces to $|\bar x_t-\bar x_0^{\mathrm{fit}}|$ in the mean model. In Section~\ref{subsec:source-agreement-experiment}, we apply the logarithmic-threshold rule of \citet[Section~4.3, Eq.~(4.8), and Section~5]{chakraborty2026statisticalcost} with unit sub-Gaussian scale and $\alpha=1$: we retain sources whose Euclidean distance from the target estimate is at most $\sqrt{d\log(n_0\vee n_t)/(n_0\wedge n_t)}$, where $d=1$ for means and $d=p=5$ for regression, and pool them with the target by sample size. For comparison with Proposition~\ref{prop:screening-separation}, we also record the oracle best common threshold in \eqref{eq:calibrated-screening-rule} minimizing realized squared error using the true target parameter. In Palmer Penguins and Parkinson's, we rank sources ascending by $d_t$, select the nested prefix count $k\in\{0,\ldots,m\}$ by cross-validation, and refit on the full target fitting pool.}
  \item \texttt{ARMUL}. Following \citet{duan2023adaptive}, we minimize the profiled $K$-cluster objective
    \[
      \min_{c_1,\ldots,c_K,\;z\in[K]^{m+1}}\sum_{t=0}^m \Psi_t(c_{z_t};\lambda)
    \]
    and return the projected target estimate $\beta_0(\widehat c_{\widehat z_0};\lambda)$, where $\Psi_t$ is the exact centered Huber profile (or ridge regression profile with $\gamma=10^{-5}$ on Parkinson's). Optimization uses three deterministic initializations (target-seeded farthest-point, quantile/extreme, and fixed-seed $k$-means++) and alternates exact assignment (re-seeding empty clusters at the highest-cost non-singleton task) with exact convex cluster-center updates (1D bisection for means; damped Newton with exact Hessian for regression) for up to 25 iterations. Section~\ref{subsec:source-agreement-experiment} uses the theory $\lambda$ and $K=2$. On Penguins and Parkinson's, we tune $\lambda$ over the same 7-point factor grid as our methods jointly with $K\in\{2,3,4\}$ by CV.
  \item \texttt{Q-Agg}. As a low-dimensional analogue of Trans-Lasso Algorithm~2 \citep{li2022transfer}, we construct a library of nested prefix pooled estimators $\widehat\beta^{(0)},\ldots,\widehat\beta^{(M-1)}$ ($M=15$ on Penguins for $k\in\{0,\ldots,14\}$; $M=15$ on Parkinson's for $k\in\{0,1,2,3,4,6,8,10,14,18,22,27,32,37,41\}$ ranked ascending by $d_t$) and learn simplex weights via the convex QP
    \[
      \widehat w \in \argmin_{w\in\Delta^{M-1}} \frac12\left\|\widehat Y_{\mathrm{oof}} w - y_{\mathrm{oof}}\right\|_2^2 + \frac12\sum_{j=0}^{M-1} w_j\left\|\widehat y^{(j)}_{\mathrm{oof}} - y_{\mathrm{oof}}\right\|_2^2,
    \]
    then return $\sum_j \widehat w_j \widehat\beta^{(j)}_{\mathrm{full}}$ refitted on the full target pool. In Section~\ref{subsec:source-agreement-experiment}, we apply exact Gaussian conditional halving of the target statistic ($\delta_0\sim N(0,1/n_0)$ for means; $\delta_0\sim N(0,(n_0Q)^{-1})$ with $Q^{1/2}$-weighted residual norm for regression) and average the Q-aggregation weights across both halves before applying them to the full-sample nested pools.
\end{enumerate}

\subsection{Source Agreement Experiment Details}\label{subsec:source-agreement-details}

\paragraph{Mean setting and recovery checks.}
{Using the setting in Section~\ref{subsec:source-agreement-experiment}, we take $r\in\{10^4,3\times10^4,10^5,3\times10^5,10^6\}$ and good-source means $(-1/2,-1/4,1/4,1/2)/\sqrt n$, so $\delta_{\rm in}=1/2$. We draw the sample means independently as $\bar x_t\sim N(\theta_t^*,1/n_t)$. With $R=1+6r$, we set $\xi=\sqrt{2\log(16R^4)}$, $\lambda=2\xi+1/2$, and $\tau=\lambda^2/2$. The two calibrations in \eqref{eq:screening-calibrations} give the same nested retained sets because all source samples have equal size. Every repetition satisfies $\mathcal E(\xi)$, $\tau>V\ge\Delta_{I_0}$, $k=3$, and Assumption~\ref{ass:dropout_separability}, so Theorem~\ref{thm:main-edge-oracle} applies. The stronger separation condition in Corollary~\ref{cor:dropout_target_region} does not hold.}

\paragraph{Regression setup and checks.}
In Section~\ref{subsec:source-agreement-experiment}, the regression study uses $p=5$, $n_0=50$, $g=4$, $b=2$, $r\in\{10^4,3\times10^4,10^5,3\times10^5,10^6\}$, and the correlated Gram matrix $Q$ from Subsection~\ref{subsec:synthetic-details} ($\rho=1$, $L=2$, $\kappa=2$), with 200 repetitions per ratio. We set $\beta_0^*=\beta_t^*=0$ ($t\in\cG$), $\beta_t^*=e_1/\sqrt{n_0}$ ($t\in\cB$), $\xi=\sqrt{2}[\sqrt{5}+\sqrt{2\log\{2(m+2)/0.01\}}]\approx8.63$, $\lambda=4\xi$, and $\tau=\lambda^2/2$. Across all 1,000 realizations, $\cE(\xi)$ holds and \texttt{Dropout} recovers $\{1,2,3,4\}$ in $100\%$ of runs (with the fitted buffer well inside $K_0$, $\max_t\|H_0(\widehat z-\widehat\beta_0)\|_2/(\lambda\sqrt{n_0})\le0.159$), and exhaustive 64-subset enumeration on the first draw of each ratio confirms global optimality within gap $2.3\times10^{-13}$.

\paragraph{External-baseline plateau summaries.}
Across $r\in[10^4,10^6]$, all three external baselines remain on the target-noise scale in both the mean (5,000 runs per ratio) and regression (200 runs per ratio) models:
\begin{itemize}[leftmargin=*,itemsep=2pt,topsep=2pt]
  \item \texttt{Screening}: the logarithmic-threshold rule retains all sources in nearly every draw ($0.0\%$--$0.6\%$ exact recovery), yielding normalized risk $0.111$--$0.116$ (mean) and $0.111$ (regression), matching the pooled-all limit $\pi_{\cB}^2=\{b/(g+b)\}^2=1/9$. Even the oracle best common threshold in \eqref{eq:calibrated-screening-rule} remains at $0.033$--$0.035$ (mean) and $0.026$--$0.038$ (regression).
  \item \texttt{ARMUL} ($K=2$): plateaus near its theoretical limit $\Phi(-1/2)\approx0.309$ (mean) and $0.25$--$0.35$ (regression).
  \item \texttt{Q-Agg}: plateaus at $0.49$--$0.53$ (mean) and $0.78$--$0.99$ (regression).
\end{itemize}

\subsection{Palmer Penguins Domain Results}\label{subsec:penguins-domain}

\paragraph{Data and tuning.}
{The 15 domains in Section~\ref{subsec:penguins} comprise Adelie, Chinstrap, and Gentoo penguins from Biscoe, Dream, and Torgersen Islands during 2007--2009. We standardize body mass by the mean and standard deviation of all nonmissing body-mass observations in the dataset.}

{\texttt{Target-hub} and \texttt{One-buffer} select the fusion parameter from}
\[
  \lambda\in\{0.8,1.2,1.6,2.0,2.4,2.8,3.2\}\sqrt{\log(m+1)},\qquad m=14.
\]
{\texttt{Dropout} uses the same fusion grid and additionally selects}
\[
  \tau/\lambda^2\in\{0.05,0.1,0.2,0.3,0.5,0.7,1.0\}.
\]
\paragraph{Domain-level errors.}

{Table~\ref{tab:penguins-domain} divides each domain's RMSE by its own \texttt{Target-only} RMSE. Domain names abbreviate species, island, and year. For example, A-B-07 denotes Adelie on Biscoe Island in 2007.}

\paragraph{Mutually exclusive source relationships.}
{We assign each source to the first applicable group: (i) same species; (ii) different species, same island; (iii) different species and island, same year; or (iv) different species, island, and year. For each CV procedure, the \(15\times25=375\) target fits give \(375\times14=5250\) source appearances, counting each available source once per target fit. Table~\ref{tab:penguins-selection-appendix} divides retained appearances by available appearances within each group. These relationships describe the data and are not supplied to the estimator as good-source labels.}

\begin{table}[htbp]
  \centering
  \caption{{Domain-level Penguins relative RMSE after eight-instance refits. Both cross-validation procedures use the same target samples and the same full-domain target mean as the evaluation reference. \texttt{Target-only} and \texttt{Pooled-all} are identical under both procedures.} {Shading marks the lowest displayed relative RMSE within each CV procedure, including ties.}}
  \label{tab:penguins-domain}
  \small
  \setlength{\tabcolsep}{3pt}
  \begin{tabular*}{\linewidth}{@{\extracolsep{\fill}}lcccccccc@{}}
    \toprule
    & & & \multicolumn{3}{c}{3-fold CV} & \multicolumn{3}{c}{Leave-one-out CV} \\
    \cmidrule(lr){4-6}\cmidrule(lr){7-9}
    Domain & Target-only & Pooled-all & Target-hub & One-buffer & Dropout & Target-hub & One-buffer & Dropout \\
    \midrule
    A-B-07 & \cellcolor{gray!12}$1.000$ & $12.465$ & $4.029$ & $4.029$ & $1.622$ & $4.029$ & $4.029$ & $1.628$ \\
    A-B-08 & $1.000$ & $5.307$ & $1.697$ & $1.697$ & \cellcolor{gray!12}$0.756$ & $1.697$ & $1.697$ & \cellcolor{gray!12}$0.780$ \\
    A-B-09 & $1.000$ & $2.560$ & \cellcolor{gray!12}$0.748$ & \cellcolor{gray!12}$0.748$ & $1.062$ & \cellcolor{gray!12}$0.748$ & \cellcolor{gray!12}$0.748$ & $1.051$ \\
    A-D-07 & $1.000$ & $3.950$ & $1.146$ & $1.134$ & \cellcolor{gray!12}$0.392$ & $1.146$ & $1.134$ & \cellcolor{gray!12}$0.506$ \\
    A-D-08 & $1.000$ & $3.622$ & $0.727$ & $0.727$ & \cellcolor{gray!12}$0.460$ & $0.715$ & $0.715$ & \cellcolor{gray!12}$0.419$ \\
    A-D-09 & $1.000$ & $4.514$ & $1.366$ & $1.366$ & \cellcolor{gray!12}$0.571$ & $1.366$ & $1.366$ & \cellcolor{gray!12}$0.614$ \\
    A-T-07 & $1.000$ & $4.114$ & $0.821$ & $0.821$ & \cellcolor{gray!12}$0.508$ & $0.821$ & $0.821$ & \cellcolor{gray!12}$0.466$ \\
    A-T-08 & $1.000$ & $2.945$ & \cellcolor{gray!12}$0.722$ & \cellcolor{gray!12}$0.722$ & $1.140$ & \cellcolor{gray!12}$0.722$ & \cellcolor{gray!12}$0.722$ & $1.169$ \\
    A-T-09 & \cellcolor{gray!12}$1.000$ & $6.039$ & $2.696$ & $2.517$ & $1.574$ & $2.696$ & $2.517$ & $1.639$ \\
    C-D-07 & $1.000$ & $5.527$ & $1.327$ & $1.327$ & \cellcolor{gray!12}$0.499$ & $1.327$ & $1.327$ & \cellcolor{gray!12}$0.452$ \\
    C-D-08 & $1.000$ & $3.638$ & \cellcolor{gray!12}$0.627$ & \cellcolor{gray!12}$0.627$ & $0.890$ & \cellcolor{gray!12}$0.627$ & \cellcolor{gray!12}$0.627$ & $0.754$ \\
    C-D-09 & $1.000$ & $5.178$ & $1.039$ & $1.039$ & \cellcolor{gray!12}$0.376$ & $1.060$ & $1.060$ & \cellcolor{gray!12}$0.421$ \\
    G-B-07 & $1.000$ & $5.794$ & $6.553$ & $1.999$ & \cellcolor{gray!12}$0.253$ & $6.553$ & $1.999$ & \cellcolor{gray!12}$0.153$ \\
    G-B-08 & $1.000$ & $6.428$ & $7.215$ & $2.866$ & \cellcolor{gray!12} {$0.804$} & $7.215$ & $2.866$ & \cellcolor{gray!12}$0.897$ \\
    G-B-09 & $1.000$ & $6.634$ & $7.266$ & $2.846$ & \cellcolor{gray!12}$0.892$ & $7.266$ & $2.846$ & \cellcolor{gray!12}$0.894$ \\
    \bottomrule
  \end{tabular*}
\end{table}

\begin{table}[htbp]
  \centering
  \caption{{Penguins source retention after eight-instance refits. Categories (i)--(iv), defined in the text, partition the 5250 source appearances across the 375 target fits for each CV procedure.}}
  \label{tab:penguins-selection-appendix}
  \small
  \setlength{\tabcolsep}{3pt}
  \begin{tabular*}{\linewidth}{@{\extracolsep{\fill}}lccc@{}}
    \toprule
    & & \multicolumn{2}{c}{Fraction retained} \\
    \cmidrule(lr){3-4}
    Category & Eligible & 3-fold CV & Leave-one-out CV \\
    \midrule
    (i) Same species & $2100$ & $0.736$ & $0.771$ \\
    (ii) Other species, same island & $900$ & $0.444$ & $0.454$ \\
    (iii) Other species/island, same year & $750$ & $0.300$ & $0.327$ \\
    (iv) Other species/island/year & $1500$ & $0.296$ & $0.309$ \\
    \bottomrule
  \end{tabular*}
\end{table}

\subsection{Parkinson's Telemonitoring Domain Results}\label{subsec:parkinsons-domain}

\paragraph{Data and fitting pools.}
{The 42 patients have 101--168 recordings each. Following the protocol in Section~\ref{subsec:parkinsons}, a patient with \(N_{0,\mathrm{all}}\) recordings has a non-test fitting pool of}
\[
  n_{0,\mathrm{pool}}=10+\min\{50,\lfloor(N_{0,\mathrm{all}}-10)/2\rfloor\}
\]
{instances: 58 for patient 12, 55 for patient 32, and 60 otherwise. The remaining recordings form the test set.}

\paragraph{Common ridge loss and tuning.}
{All methods use the same fixed ridge strength $\gamma=10^{-5}$, with the intercept unpenalized. For a local fit with $n_t$ instances, the loss is}
\[
  L_t^{(\gamma)}(\beta)
  =\frac12\|y_t-X_t\beta\|_2^2+\frac{n_t\gamma}{2}\beta^\top P\beta,
  \qquad P=\operatorname{diag}(0,1,\ldots,1),
\]
{\texttt{Target-only} minimizes this loss on the target alone, whereas \texttt{Pooled-all} fits a common coefficient to all tasks. Write $H_t^{(\gamma)}=X_t^\top X_t+n_t\gamma P$ and $\widehat\beta_t^{(\gamma)}=(H_t^{(\gamma)})^{-1}X_t^\top y_t$. \texttt{Dropout} uses the corresponding target region}
\[
  K_0^{(\gamma)}
  =\{z:\|H_0^{(\gamma)}(z-\widehat\beta_0^{(\gamma)})\|_2\le\lambda\sqrt{n_0}\}.
\]
{Subsection~\ref{subsec:ridge-regression-transfer} (Corollary~\ref{cor:ridge_regression}) extends the regression optimization and statistical guarantees to this ridge-regularized objective, separating the unconditional optimization properties from the deterministic ridge shrinkage bias terms in the statistical bounds.}

{Each CV fold and final refit constructs this region using its own target sample size and ridge loss. \texttt{Target-hub} and \texttt{One-buffer} select the fusion parameter, while \texttt{Dropout} additionally selects the dropout cost, from}
\[
  \begin{aligned}
    \lambda&\in\{0.8,1.2,1.6,2.0,2.4,2.8,3.2\}\sqrt{p+\log(m+1)},\quad
    \tau/\lambda^2&\in\{0.05,0.1,0.2,0.3,0.5,0.7,1.0\},
  \end{aligned}
\]
{with $p=17$ and $m=41$, under the CV/refit protocol in Section~\ref{subsec:parkinsons}.}

\paragraph{Absolute and patient-level errors.}
{\texttt{Target-only} has absolute test RMSE $3.669\pm6.083$. {\texttt{Dropout} gives $2.912\pm1.470$ after 3-fold CV and $2.941\pm1.456$ after leave-one-out CV.} Values are in total-UPDRS score points and report the mean and sample standard deviation across 42 patient averages, each based on ten repetitions.}

{Patient 14's fixed-ridge RMSE is $40.800$, compared with \texttt{Dropout} RMSEs of $7.067$ and $7.057$ under the two CV procedures. This patient accounts for $106.1\%$ and $110.4\%$ of the net reduction in mean RMSE. Higher average error across the remaining patients partly offsets this gain. Across all 42 patients, \texttt{Dropout} has lower, numerically equal, or higher RMSE than fixed ridge in $18/0/24$ cases after 3-fold CV and $16/0/26$ after leave-one-out CV, using an absolute numerical tolerance of $10^{-8}$ only to identify rounding-level ties.} {All 42 patients are included in the reported averages.}

\paragraph{Computation and numerical checks.}
{
  For each CV-selected candidate \((\lambda,\tau)\), we solve each refit by branch-and-bound over source subsets. Feasible fits give upper bounds \(U\), and dual bounds for the convex subproblems {(using the profile dual representation \eqref{eq:Psi_t_dual} in Proposition~\ref{prop:dual_trust_region_lr})} give a global lower bound \(L\). These bounds use the centered ridge profile objective {(the ridge analogue of \eqref{eq:reg_target_constrained_dropout}, with profiles \eqref{eq:reg_dropout_centered_profile_main} using \(H_t^{(\gamma)}\) and \(\widehat\beta_t^{(\gamma)}\), and buffer constrained to \(K_0^{(\gamma)}\))}, obtained by subtracting each task's minimum ridge loss. All \(840=42\times10\times2\) final refits pass independent objective and target-feasibility checks, with \(U-L\le10^{-6}+10^{-6}\max\{1,|U|\}\) and \(\|H_0^{(\gamma)}(z-\widehat\beta_0^{(\gamma)})\|_2/(\lambda\sqrt{n_0})\le1+10^{-9}\).
}

\paragraph{Source retention.}
{\texttt{Dropout} retains an average of $6.395$ source patients per target fit after 3-fold CV and $5.988$ after leave-one-out CV. The respective $44$ and $51$ refits retaining no sources equal the fixed-ridge \texttt{Target-only} baseline.}

\subsection{Ridge-Regularized Regression Transfer}\label{subsec:ridge-regression-transfer}

Fix \(\gamma\ge0\) and a symmetric positive semidefinite penalty matrix \(P\in\mathbb R^{p\times p}\). For example, in Subsection~\ref{subsec:parkinsons-domain}, \(\gamma=10^{-5}\) and \(P=\operatorname{diag}(0,1,\ldots,1)\). Under the regression model \(y_t=X_t\beta_t^*+\varepsilon_t\) of Section~\ref{sec:regression_extension_main}, replace each least-squares loss \(\|y_t-X_t\beta\|_2^2/2\) by the local ridge loss and regularized Gram matrix
\[
  L_t^{(\gamma)}(\beta)
  :=\frac12\|y_t-X_t\beta\|_2^2+\frac{n_t\gamma}{2}\beta^\top P\beta,
  \qquad
  H_t^{(\gamma)}:=X_t^\top X_t+n_t\gamma P.
\]
Whenever \(H_t^{(\gamma)}\succ0\), define the local and pooled ridge fits, their noiseless targets, and the protected target region by
\begin{equation}\label{eq:ridge-population-targets}
  \begin{gathered}
    \widehat\beta_t^{(\gamma)}:=\bigl(H_t^{(\gamma)}\bigr)^{-1}X_t^\top y_t,
    \qquad
    \widehat\beta_{\cS}^{(\gamma)}:=\Bigl(\sum_{t\in\cS}H_t^{(\gamma)}\Bigr)^{-1}\sum_{t\in\cS}X_t^\top y_t,
    \\[4pt]
    \beta_t^{*(\gamma)}:=\bigl(H_t^{(\gamma)}\bigr)^{-1}X_t^\top X_t\beta_t^*,
    \qquad
    \beta_{\cS}^{*(\gamma)}:=\Bigl(\sum_{t\in\cS}H_t^{(\gamma)}\Bigr)^{-1}\sum_{t\in\cS}X_t^\top X_t\beta_t^*,
    \\[4pt]
    K_0^{(\gamma)}:=\bigl\{z\in\mathbb R^p:\|H_0^{(\gamma)}(z-\widehat\beta_0^{(\gamma)})\|_2\le\lambda\sqrt{n_0}\bigr\}.
  \end{gathered}
\end{equation}
When \(X_t\) has an intercept column \(\mathbf 1_{n_t}\) (\(n_t\ge1\)), \(P=\operatorname{diag}(0,1,\ldots,1)\), and \(\gamma>0\), we automatically have \(H_t^{(\gamma)}\succ0\) even if \(X_t^\top X_t\) is singular, since \(v^\top H_t^{(\gamma)}v=\|X_tv\|_2^2+n_t\gamma\|v_{-0}\|_2^2\) vanishes only at \(v=0\). Moreover, whenever \(H_t^{(\gamma)}\succ0\), the exact quadratic completion
\[
  L_t^{(\gamma)}(\beta)
  =L_t^{(\gamma)}\bigl(\widehat\beta_t^{(\gamma)}\bigr)
  +\frac12\bigl(\beta-\widehat\beta_t^{(\gamma)}\bigr)^\top H_t^{(\gamma)}\bigl(\beta-\widehat\beta_t^{(\gamma)}\bigr)
\]
directly carries over the target projection, the centered ridge profile reduction \eqref{eq:reg_target_constrained_dropout}, and Propositions~\ref{prop:dual_trust_region_lr}--\ref{prop:exact_misocp_lr} with \((H_t,\widehat\beta_t,K_0)\) replaced by \((H_t^{(\gamma)},\widehat\beta_t^{(\gamma)},K_0^{(\gamma)})\).

Let \((\widehat\beta^{{\rm buf},(\gamma)},\widehat z^{{\rm buf},(\gamma)})\) and \((\widehat\beta^{{\rm dropout},(\gamma)},\widehat z^{{\rm dropout},(\gamma)},\widehat G^{(\gamma)})\) denote the ridge global minimizers of \eqref{eq:reg-buffer} and \eqref{eq:reg-edge} (with \(K_0^{(\gamma)}\) in place of \(K_0\)), and let \(D_{\rm reg}^{(\gamma)}\), \(r_{\rm reg}^{(\gamma)}\), \(\Delta_{\rm reg}^{(\gamma)}\), and \(k^{(\gamma)}\) denote the counterparts of \(D_{\rm reg}\), \(r_{\rm reg}\), \(\Delta_{K_0}^{\rm reg}\), and \(k\) in Definitions~\ref{def:regression-bad-source-radius} and~\ref{def:regression_dropout_quantities} formed from \((H_t^{(\gamma)},\widehat\beta_t^{(\gamma)},K_0^{(\gamma)})\) and \((\rho_\gamma,L_\gamma,\kappa_\gamma,\delta_{\rm in}^{(\gamma)})\).

\begin{corollary}[Ridge-regularized regression transfer]\label{cor:ridge_regression}
  Suppose there exist \(\delta_{\rm in}^{(\gamma)}\ge0\), \(\xi\ge0\), and \(0<\rho_\gamma\le L_\gamma<\infty\) such that Assumption~\ref{ass:regression_port}(3) holds with radius \(\xi\) and
  \[
    \rho_\gamma I_p\preceq n_t^{-1}H_t^{(\gamma)}\preceq L_\gamma I_p,
    \qquad
    \sqrt{n_t}\,\bigl\|\beta_t^{*(\gamma)}-\beta_{\cS}^{*(\gamma)}\bigr\|_2\le\delta_{\rm in}^{(\gamma)}
    \qquad (t\in\cS).
  \]
  Write \(\kappa_\gamma:=L_\gamma/\rho_\gamma\).

  \smallskip\textbf{(i) One-buffer protection and pooling.}
  If \(\lambda\ge D_{\rm reg}^{(\gamma)}\), every ridge one-buffer global minimizer satisfies
  \begin{equation}\label{eq:ridge-buffer-bound}
    \|\widehat\beta_0^{{\rm buf},(\gamma)}-\beta_0^*\|_2
    \le\min\left\{
      \frac{\xi}{\rho_\gamma\sqrt{N_{\cS}}}+\|\beta_0^*-\beta_{\cS}^{*(\gamma)}\|_2+r_{\rm reg}^{(\gamma)},\;
      \frac{\lambda+\xi}{\rho_\gamma\sqrt{n_0}}+\frac{\gamma}{\rho_\gamma}\|P\beta_0^*\|_2
    \right\},
  \end{equation}
  and Corollaries~\ref{cor:regression_explicit}--\ref{cor:regression_pooled} extend with the same ridge bias terms.

  \smallskip\noindent
  \begin{minipage}{\linewidth}
    \textbf{(ii) Dropout recovery and pooled bound.}
    If \(\lambda\ge D_{\rm reg}^{(\gamma)}\), \(\tau>\Delta_{\rm reg}^{(\gamma)}\), \(\rho_\gamma I_p\preceq n_t^{-1}H_t^{(\gamma)}\preceq L_\gamma I_p\) (\(t\in\cB\)), and \eqref{eq:regression_dropout_agreement_separation} holds with \((\beta_t^{*(\gamma)},\beta_{\cS}^{*(\gamma)},\rho_\gamma,\delta_{\rm in}^{(\gamma)},k^{(\gamma)})\), then every ridge dropout global minimizer satisfies \(\widehat G^{(\gamma)}=\cG\), \(\widehat\beta_0^{{\rm dropout},(\gamma)}=\widehat\beta_{\cS}^{(\gamma)}\), and
    \begin{equation}\label{eq:ridge-dropout-bound}
      \|\widehat\beta_0^{{\rm dropout},(\gamma)}-\beta_0^*\|_2
      \le\min\left\{
        \frac{\xi}{\rho_\gamma\sqrt{N_{\cS}}}+\|\beta_0^*-\beta_{\cS}^{*(\gamma)}\|_2,\;
        \frac{\lambda+\xi}{\rho_\gamma\sqrt{n_0}}+\frac{\gamma}{\rho_\gamma}\|P\beta_0^*\|_2
      \right\}.
    \end{equation}
  \end{minipage}
\end{corollary}

\begin{proof}[Proof of Corollary~\ref{cor:ridge_regression}]

  Since \(\sum_{t\in\cS}H_t^{(\gamma)}\beta_t^{*(\gamma)}=\sum_{t\in\cS}X_t^\top X_t\beta_t^*\), \eqref{eq:ridge-population-targets} yields
  \[
    H_t^{(\gamma)}\bigl(\widehat\beta_t^{(\gamma)}-\beta_t^{*(\gamma)}\bigr)
    =X_t^\top\varepsilon_t,
    \qquad
    \Bigl(\sum_{t\in\cS}H_t^{(\gamma)}\Bigr)\bigl(\widehat\beta_{\cS}^{(\gamma)}-\beta_{\cS}^{*(\gamma)}\bigr)
    =\sum_{t\in\cS}X_t^\top\varepsilon_t,
  \]
  together with \(\sum_{t\in\cS}H_t^{(\gamma)}(\widehat\beta_{\cS}^{(\gamma)}-\widehat\beta_t^{(\gamma)})=0\). Every step in the proofs of Lemma~\ref{lem:regression_response}, Theorem~\ref{thm:regression_buffer}, Corollaries~\ref{cor:regression_explicit}--\ref{cor:regression_pooled}, and Theorem~\ref{thm:regression_edge_oracle} in Section~\ref{sec:appendix_regression} uses the data only through these identities, the quadratic completion, the convexity and nonnegativity of \(L_t^{(\gamma)}\) (for Lemma~\ref{lem:F4}), and the Gram, alignment, and separation bounds (never the row count of \(X_t\)). Hence those conclusions carry over with \((H_t^{(\gamma)},\allowbreak\widehat\beta_t^{(\gamma)},\allowbreak K_0^{(\gamma)},\allowbreak\widehat\beta_{\cS}^{(\gamma)},\allowbreak\beta_t^{*(\gamma)},\allowbreak\beta_{\cS}^{*(\gamma)},\allowbreak\rho_\gamma,\allowbreak L_\gamma,\allowbreak\kappa_\gamma,\allowbreak\delta_{\rm in}^{(\gamma)})\) and score radius \(\xi\).

  Meanwhile, \(H_0^{(\gamma)}(\beta_0^{*(\gamma)}-\beta_0^*)=-n_0\gamma P\beta_0^*\) and \(n_0^{-1}H_0^{(\gamma)}\succeq\rho_\gamma I_p\) give \(\|\beta_0^*-\beta_0^{*(\gamma)}\|_2\le(\gamma/\rho_\gamma)\|P\beta_0^*\|_2\), so for every \(z\in K_0^{(\gamma)}\),
  \[
    \|z-\beta_0^*\|_2
    \le\|z-\widehat\beta_0^{(\gamma)}\|_2
    +\|\widehat\beta_0^{(\gamma)}-\beta_0^{*(\gamma)}\|_2
    +\|\beta_0^{*(\gamma)}-\beta_0^*\|_2
    \le\frac{\lambda+\xi}{\rho_\gamma\sqrt{n_0}}+\frac{\gamma}{\rho_\gamma}\|P\beta_0^*\|_2.
  \]

  For part~(i), the transferred results yield \(\widehat\beta_0^{{\rm buf},(\gamma)}\in K_0^{(\gamma)}\) and
  \[
    \|\widehat\beta_{\cS}^{(\gamma)}-\beta_{\cS}^{*(\gamma)}\|_2
    \le\frac{\xi}{\rho_\gamma\sqrt{N_{\cS}}},
    \qquad
    \|\widehat\beta_0^{{\rm buf},(\gamma)}-\widehat\beta_{\cS}^{(\gamma)}\|_2
    \le r_{\rm reg}^{(\gamma)}.
  \]
  The triangle inequality relative to \(\beta_{\cS}^{*(\gamma)}\) gives the first branch of \eqref{eq:ridge-buffer-bound} (and its counterparts in Corollaries~\ref{cor:regression_explicit}--\ref{cor:regression_pooled}), while the target-region bound above gives the second branch. For part~(ii), the transferred dropout theorem yields \(\widehat G^{(\gamma)}=\cG\) and \(\widehat\beta_0^{{\rm dropout},(\gamma)}=\widehat\beta_{\cS}^{(\gamma)}\in K_0^{(\gamma)}\). The same triangle inequality and target-region bound give \eqref{eq:ridge-dropout-bound}.
\end{proof}

When the unregularized Gram matrices are well-conditioned (\(\rho I_p\preceq n_t^{-1}X_t^\top X_t\preceq LI_p\)) and \(0\preceq P\preceq I_p\), we have \(\rho_\gamma\ge\rho\) and \(L_\gamma\le L+\gamma\). With \(H_{\cS}^{(\gamma)}:=\sum_{t\in\cS}H_t^{(\gamma)}\), the identities \(H_t^{(\gamma)}(\beta_t^{*(\gamma)}-\beta_t^*)=-n_t\gamma P\beta_t^*\) and \(H_{\cS}^{(\gamma)}(\beta_{\cS}^{*(\gamma)}-\beta_{\cS}^*)=-N_{\cS}\gamma P\beta_{\cS}^*\) give
\[
  \|\beta_t^{*(\gamma)}-\beta_t^*\|_2\le\frac{\gamma}{\rho_\gamma}\|P\beta_t^*\|_2,
  \qquad
  \|\beta_0^*-\beta_{\cS}^{*(\gamma)}\|_2
  \le\|\beta_0^*-\beta_{\cS}^*\|_2+\frac{\gamma}{\rho_\gamma}\|P\beta_{\cS}^*\|_2.
\]
Hence the deterministic ridge bias terms in Corollary~\ref{cor:ridge_regression} (and the shifts between \(\beta_t^{*(\gamma)}-\beta_{\cS}^{*(\gamma)}\) and \(\beta_t^*-\beta_{\cS}^*\)) are controlled by \((\gamma/\rho)\|P\beta_t^*\|_2\) and \((\gamma/\rho)\|P\beta_{\cS}^*\|_2\), depending explicitly on both \(\gamma\) and the coefficient norms, and vanish as \(\gamma\to0\) to recover Section~\ref{sec:regression_extension_main}. When an unregularized local design \(X_t^\top X_t\) is singular or nearly singular along a penalized direction, as occurs for some patients in Section~\ref{subsec:parkinsons}, the optimization and conic properties noted above still hold unconditionally because \(H_t^{(\gamma)}\succ0\) whenever an intercept is included, justifying the target-region projection, centered ridge profiles, dual lower bounds, and branch-and-bound certificates in Subsection~\ref{subsec:parkinsons-domain}.

\end{document}